\documentclass{article}

\usepackage{arxiv}

\usepackage[utf8]{inputenc} 
\usepackage[T1]{fontenc}    
\usepackage{hyperref}       
\usepackage{url}            
\usepackage{booktabs}       
\usepackage{amsfonts}       
\usepackage{amsmath}
\usepackage{nicefrac}       
\usepackage{microtype}      
\usepackage{graphicx}
\usepackage{natbib}
\usepackage{doi}
\usepackage{enumitem}
\usepackage{adjustbox}
\usepackage{tabularx}
\usepackage{pdflscape}
\usepackage{multirow}
\usepackage{longtable}
\usepackage{float}
\usepackage{placeins}

\title{Bielik 11B v3.2: Multilingual Continual Pre-training and Post-training for European Languages}

\author{
 \textbf{Krzysztof Ociepa\textsuperscript{1,4}},
 \textbf{Łukasz Flis\textsuperscript{1,2}},
 \textbf{Krzysztof Wróbel\textsuperscript{1,3,5}},
 \textbf{Adrian Gwoździej\textsuperscript{1,2}},
 \\
 \textbf{Karol Jezierski\textsuperscript{1}},
 \textbf{Igor Ciuciura\textsuperscript{1}}
\\
\\
 \textsuperscript{1}SpeakLeash,
 \textsuperscript{2}ACK Cyfronet AGH,
 \textsuperscript{3}Jagiellonian University,
 \textsuperscript{4}Azurro,
 \textsuperscript{5}Enelpol
}

\date{}

\renewcommand{\undertitle}{\includegraphics[height=40pt]{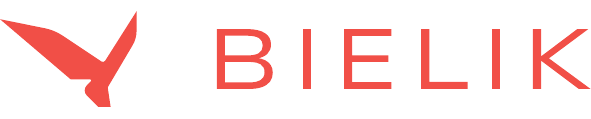}}
\renewcommand{\shorttitle}{\includegraphics[height=15pt]{./logo/bielik-logo.pdf}}

\hypersetup{
pdftitle={Bielik 11B v3.2: Multilingual Continual Pre-training and Post-training for European Languages},
pdfsubject={cs.CL},
pdfauthor={Krzysztof Ociepa, Łukasz Flis, Krzysztof Wróbel, Adrian Gwoździej, Karol Jezierski, Igor Ciuciura},
}

\begin{document}
\maketitle

\begin{abstract}
We present Bielik 11B v3.2, a multilingual post-training iteration of the Bielik 11B v3 series. It delivers improvements in language understanding, reasoning, instruction following, tool use, and agentic capabilities without increasing the model size. It is built on the depth-upscaled 11B architecture and a multilingual continual pre-training stage shared with v3.1. We describe the training pipeline and evaluate base, supervised fine-tuned, and final instruction-tuned checkpoints across a diverse suite of benchmarks.

On a multilingual competency-map benchmark comprising 1,800 tasks, v3.2 improves the overall judge-based score from 7.35 to 8.43, outperforming v3.1 in 13 of 14 competency groups, with the largest gains in tool use (+2.69 points) and agentic capabilities (+2.63 points). The model achieves the highest reported scores within the Bielik series on the Open PL LLM Leaderboard (68.39 for Instruct and 68.47 for SFT), the Polish Medical Leaderboard (52.18\%), INCLUDE, and Belebele, reaching 86.31\% accuracy in reading comprehension in the case of European languages.

Under matched serving conditions, v3.2 passes all 100 framework integration checks and all 64 strict-response probes. A separate controlled BFCL evaluation demonstrates improved single-turn function calling. With dedicated reasoning disabled, v3.2 achieves 88.7\% accuracy on five-language MGSM, exceeding both evaluated reasoning configurations of v3.1.

These results highlight the potential of post-training to substantially improve multilingual and agentic capabilities while keeping the model size unchanged. They also identify remaining challenges in long-horizon task completion and reasoning-budget calibration.
\end{abstract}

\section{Introduction}
The rapid advancement in natural language processing (NLP) has led to the development of increasingly sophisticated language models that can understand and generate human-like text. These models have shown remarkable success in various linguistic tasks across multiple languages. However, the development of high-performing models for less-resourced languages remains a significant challenge due to the scarcity of large and diverse datasets and computational resources.

Several notable efforts have advanced Polish language modeling in recent years. TRURL 2 \citep{trurl}, a collection of fine-tuned Llama 2 models with 7 billion and 13 billion parameters, was trained on approximately 1 million conversational samples. Qra \citep{qra} models, comprising continuously pretrained architectures with 1, 7, and 13 billion parameters, leveraged 90 billion tokens of Polish data. More recently, PLLuM \citep{kocon2025pllumfamilypolishlarge}, developed by a consortium of Polish academic institutions, introduced models ranging from 8 billion to 70 billion parameters, created through continued pretraining of Llama and Mistral models on Polish corpora.

Building on our previous work with Bielik 7B v0.1 \citep{ociepa2024bielik7bv01polish} and Bielik 11B v2 \citep{ociepa2025bielik11bv2technical}, we introduce Bielik 11B v3.2, continuing the Bielik v3 series with updated post-training on the multilingual base shared with v3.1. Smaller Bielik v3 models are not in the scope of this report. A report on the compressed Bielik-Minitron-7B derived from Bielik-11B-v3.0 is in preparation \citep{kinas2026bielikminitron}. Here, we focus on the 11B checkpoints and evaluate the final instruction-tuned model with reasoning either disabled or enabled.

Bielik 11B v3.2 inherits the Mistral-based, depth up-scaled architecture of Bielik 11B v3.0 \citep{ociepa2025bielik11bv3multilingual}. The shared v3.1/v3.2 continual-pre-training stage processed approximately 500 billion additional tokens. This stage is counted once in the training history; v3.2 does not add a second 500-billion-token stage beyond v3.1. The releases are compared through their subsequent SFT and instruction-tuned checkpoints.

Our evaluation focuses on Bielik 11B v3.2 across Polish-specific and multilingual benchmarks, including tool use (BFCL) and multi-turn agentic tasks ($\tau^2$-bench). The tables also list previous Bielik releases and other open models as reference points. Historical v3.1 evaluations and controlled v3.1--v3.2 serving studies are retained as separate evidence; their templates, scoring and generation budgets do not always match. The report distinguishes their shared continual pre-training from the post-training checkpoint comparisons.

In the following sections, we describe the model architecture, data preparation, pre-training and post-training, and evaluate performance across multiple benchmarks. The results show improved scores on selected multilingual and tool-calling tasks, alongside lower v3.2 raw-prompt MBPP accuracy than v3.0 and domain-dependent multi-turn customer-service results: in the matched rerun, v3.2 scores below v3.1 on airline but higher on telecom. We also discuss limitations and potential biases.

\section{Model Architecture}

Bielik 11B v3.2 is built on the Transformer architecture \citep{Vaswani2017AttentionIA}, extending its fundamental design principles with a number of architectural and implementation optimizations. These modifications are intended to improve computational efficiency and training stability while preserving strong performance across a broad spectrum of tasks.

An important architectural component is Grouped-Query Attention (GQA) \citep{ainslie-etal-2023-gqa}. By sharing key-value projections among multiple query heads, GQA decreases the number of key-value heads and consequently reduces both memory bandwidth requirements and computational costs during inference. This design achieves these efficiency gains while maintaining model quality and has become a widely adopted approach in modern large-scale language models, especially in scenarios involving long context windows.

For efficient processing of extended sequences, the model uses Rotary Positional Embeddings (RoPE) \citep{SU2024127063}. Compared with conventional positional embedding techniques, RoPE provides an effective representation of positional relationships and supports better generalization across sequence positions. The checkpoint configuration permits sequences of up to 32,768 tokens; this configuration limit is distinct from an evaluation of long-context accuracy.

Bielik 11B v3.2 inherits the 50-layer architecture of Bielik 11B v3.0 \citep{ociepa2025bielik11bv3multilingual}. The earlier model was constructed from a 32-layer Mistral-based backbone using Depth Up-Scaling (DUS) \citep{kim2024solar107bscalinglarge}: the layers were duplicated, followed by structured pruning of the selected layers from the lower and upper sections of the network. This architecture provides increased model capacity while remaining compatible with deployment on GPUs equipped with 24~GB of memory under suitable quantization. The v3.2 update continues training this architecture rather than applying another depth up-scaling step.

\section{Pre-training}

The primary objective of the shared v3.1/v3.2 pre-training phase was to expand the range of supported languages from the 32 languages covered by Bielik 11B v3.0 to 56 languages. The expansion primarily introduced some of the world's most widely spoken languages, while maintaining a particular emphasis on European languages, including all official languages of the European Union. To achieve this goal, we assembled a diverse collection of high-quality textual data. The collected materials underwent rigorous preprocessing and comprehensive quality assessment to ensure that the resulting training corpus met the required quality standards, as summarized in Tables~\ref{tab:classification-validation}, \ref{tab:classification-test}, and \ref{tab:shap}.

\subsection{Pre-training Data}\label{Pre-training-Data}
Releases v3.1 and v3.2 share the base model obtained by continuing pre-training from Bielik v3, followed by their post-training stages. The base model had previously processed approximately 1.1 trillion tokens. The additional pre-training stage processed 500 billion tokens, bringing the cumulative training exposure to approximately 1.6 trillion tokens. These figures describe tokens processed during training, rather than the size of a unique, non-repeated corpus.

This shared additional stage covered 56 languages, compared with 32 in v3. For the previously represented languages, the new source material was drawn from FinePDF. For the 24 newly introduced languages, we combined selected FineWeb or HPLT-3 resources with FinePDF. Source selection and sampling were guided by quality filtering and the available per-language token budget. The preparation of the Polish data continued to build on the SpeakLeash project's data-curation infrastructure \citep{speakleashorg}.

All 56 languages were represented throughout continual pre-training to limit catastrophic forgetting while expanding the model's linguistic coverage. Polish and English received larger budgets to preserve their leading role in the model's profile. For other languages, the preparation process generally targeted up to approximately 10--12 billion tokens per language. Where fewer suitable documents were available, we retained the available quality-filtered resources rather than meeting the target volume with lower-quality material. These were approximate curation targets, not strictly defined limits.

High-quality instruction--response pairs were also included in continual pre-training as preparation for subsequent supervised fine-tuning (SFT). Their tokens are included in the 500-billion-token training budget.

\subsubsection{Prepared Corpus and Training Exposure}\label{Corpus-Composition}
Table~\ref{tab:stats_v3_1} describes the prepared corpus for the shared additional training stage, not the full 1.6-trillion-token training history. The supplied corpus records sum to 516.32 billion tokens. These corpus statistics include the instruction data and the recycled Polish documents. Multiple records for a language have been aggregated; the share column reports the language's proportion of the prepared token pool.

The 24 newly introduced languages were Arabic, Armenian, Azerbaijani, Basque, Catalan, Chinese, Faroese, Galician, Hebrew, Hindi, Indonesian, Irish, Japanese, Kazakh, Korean, Latin, Luxembourgish, Macedonian, Maltese, Montenegrin, Persian, Scottish Gaelic, Vietnamese, and Welsh. The 56-language figure identifies the languages represented in pre-training and SFT; evidence of model capabilities is presented in the benchmark sections.

The \textit{Other} group includes additional FineWiki and FineWeb material in lower-resource languages, such as Venetian, Romansh, and Breton. These resources provided additional linguistic exposure, but their inclusion is not a claim that the model supports or reliably operates in these languages.

\begingroup
\small
\setlength{\tabcolsep}{7pt}
\setlength{\LTcapwidth}{\linewidth}
\begin{longtable}{lrrr}
\toprule
Language & Documents (M) & Tokens (B) & Token share (\%)\\
\midrule
\endfirsthead
\multicolumn{4}{c}{Table~\ref{tab:stats_v3_1} continued}\\
\toprule
Language & Documents (M) & Tokens (B) & Token share (\%)\\
\midrule
\endhead
\midrule
\multicolumn{4}{r}{Continued on next page}\\
\endfoot
\bottomrule
\caption{Approximate prepared corpus for the shared additional pre-training stage of Bielik v3.1 and v3.2. M denotes millions of documents and B billions of tokens. Token shares refer to the prepared pool, not measured training exposure per language.}\label{tab:stats_v3_1}\\
\endlastfoot
English & 26.202 & 71.401 & 13.83 \\
Polish & 8.613 & 59.974 & 11.62 \\
French & 3.016 & 12.957 & 2.51 \\
Catalan & 7.317 & 12.853 & 2.49 \\
German & 7.115 & 11.965 & 2.32 \\
Hebrew & 2.738 & 11.734 & 2.27 \\
Russian & 0.852 & 11.732 & 2.27 \\
Spanish & 1.020 & 10.956 & 2.12 \\
Czech & 1.180 & 10.915 & 2.11 \\
Ukrainian & 0.622 & 10.623 & 2.06 \\
Arabic & 2.770 & 10.523 & 2.04 \\
Persian & 3.327 & 10.452 & 2.02 \\
Swedish & 1.157 & 10.370 & 2.01 \\
Vietnamese & 4.172 & 10.250 & 1.99 \\
Japanese & 3.645 & 10.200 & 1.98 \\
Korean & 5.538 & 10.183 & 1.97 \\
Slovenian & 0.575 & 10.136 & 1.96 \\
Romanian & 1.062 & 10.124 & 1.96 \\
Italian & 1.355 & 10.035 & 1.94 \\
Dutch & 1.340 & 9.887 & 1.91 \\
Chinese & 2.286 & 9.785 & 1.90 \\
Indonesian & 5.171 & 9.541 & 1.85 \\
Danish & 1.223 & 9.501 & 1.84 \\
Norwegian & 1.178 & 9.436 & 1.83 \\
Slovak & 0.927 & 9.140 & 1.77 \\
Georgian & 2.985 & 8.902 & 1.72 \\
Turkish & 0.522 & 8.853 & 1.71 \\
Armenian & 1.657 & 8.771 & 1.70 \\
Greek & 0.429 & 8.658 & 1.68 \\
Croatian & 0.806 & 8.480 & 1.64 \\
Portuguese & 0.762 & 8.139 & 1.58 \\
Finnish & 0.628 & 8.119 & 1.57 \\
Latin & 0.463 & 7.783 & 1.51 \\
Serbian & 0.482 & 7.214 & 1.40 \\
Bulgarian & 0.594 & 6.866 & 1.33 \\
Hungarian & 1.320 & 6.767 & 1.31 \\
Lithuanian & 0.511 & 5.715 & 1.11 \\
Bosnian & 0.403 & 5.591 & 1.08 \\
Basque & 1.994 & 4.778 & 0.93 \\
Kazakh & 1.319 & 4.027 & 0.78 \\
Latvian & 0.381 & 3.995 & 0.77 \\
Galician & 2.113 & 3.644 & 0.71 \\
Estonian & 0.370 & 3.592 & 0.70 \\
Azerbaijani & 2.625 & 3.206 & 0.62 \\
Hindi & 1.327 & 3.046 & 0.59 \\
Icelandic & 0.243 & 2.921 & 0.57 \\
Macedonian & 1.538 & 2.413 & 0.47 \\
Albanian & 0.123 & 2.290 & 0.44 \\
Welsh & 0.997 & 2.005 & 0.39 \\
Other & 1.783 & 1.870 & 0.36 \\
Maltese & 0.304 & 1.336 & 0.26 \\
Irish & 0.312 & 0.769 & 0.15 \\
Belarusian & 0.021 & 0.761 & 0.15 \\
Montenegrin & 0.614 & 0.644 & 0.12 \\
Luxembourgish & 0.204 & 0.239 & 0.05 \\
Faroese & 0.142 & 0.189 & 0.04 \\
Scottish Gaelic & 0.046 & 0.068 & 0.01 \\
\textbf{Total} & \textbf{122.419} & \textbf{516.324} & \textbf{100.00} \\
\end{longtable}
\endgroup

\subsubsection{Data Cleaning}\label{Data-Cleanup}
To enhance the quality of the documents, we applied a series of heuristics designed to remove corrupted or irrelevant content, anonymize personal data, and resolve encoding or formatting issues. These steps produced cleaner, higher-quality texts that were subsequently subjected to further evaluation.

Additionally, we excluded documents where scraping was technically permitted (i.e., not blocked by robots.txt) but where the terms and conditions explicitly prohibited the use for training language models. Only documents meeting our quality requirements were retained for corpus construction.

\FloatBarrier
\subsection{Stylometric Quality Assessment}\label{Quality-Evaluation}
The first quality-control component evaluates document form using engineered text features and predicts three classes: \textbf{HIGH}, \textbf{MEDIUM}, and \textbf{LOW}. The Polish classifier was reused without changes from v3. For other languages, we used a shared multilingual classifier trained further on FineWeb2 and FinePDF documents spanning more than 100 languages.

The features were implemented in our own pipeline, drawing inspiration from StyloMetrix \citep{okulska2023stylometrixopensourcemultilingualtool}. The Polish feature set includes spaCy-based descriptors. In the shared multilingual variant, all spaCy-dependent features were omitted to keep large-scale processing computationally practical. Language-specific content assessment complements this structural filter, as described in Section~\ref{Content-Quality}.

Human annotators assigned the HIGH, MEDIUM, and LOW labels used to train the stylometric classifiers. The annotation assessed visible structure, formatting, and signs of textual corruption. For languages unfamiliar to an annotator, it relied on these observable properties rather than a semantic reading of the text. Consequently, a HIGH stylometric label should not be treated as confirmation of factual correctness or substantive value.

\subsubsection{Polish Classifier: Data and Synthetic Examples}
The unchanged Polish classifier used 44\,344 training documents, 1\,000 validation documents and 3\,000 test documents. HIGH denotes clearly well-formed text, LOW denotes clearly degraded text, and MEDIUM captures intermediate or ambiguous cases. Synthetic examples supplemented real-world documents to expose the classifier to different forms of degradation:

\begin{description}[leftmargin=0.55cm,style=nextline]
\item[\textbf{HIGH-quality synthetic data}] Well-structured, fluent Polish Markdown documents generated under controlled settings, representing positive examples of coherent and consistently formatted text.
\item[\textbf{MEDIUM-quality synthetic data}] Locally fluent passages with moderate defects, including inconsistent tense, mild repetition, or topic drift.
\item[\textbf{LOW-quality synthetic data}] Incoherent or disorganized outputs, including outputs generated at high-temperature, looping, and severely degraded machine translations. These examples also include superficially clean formatting coupled with poor content, exposing limits of surface-based assessment. Repetition and looping descriptors were designed in part to identify failures encountered when generating or editing text with earlier Bielik models.
\end{description}

These examples broaden the range of failure patterns represented in training. They do not treat stylometric assessment as a substitute for the separate evaluation of content value.

\subsubsection{Polish Feature Set}
The Polish classifier uses 200 engineered features. The retained feature groups include:
\begin{description}[leftmargin=0.55cm,style=nextline]
\item[\textbf{Lexical richness and repetition}] Unique-word counts, hapax-legomena ratios, and repetition or looping indicators.
\item[\textbf{Diacritics and encoding}] Polish-diacritic counts, replacement-character ratios, and indicators of character-conversion problems.
\item[\textbf{Sentence and line structure}] Sentence-type proportions, single-word lines, and paragraph- or line-length descriptors.
\item[\textbf{Readability}] LIX and RIX descriptors of text structure and length.
\item[\textbf{Named-entity distributions}] Entity-type statistics used as descriptive indicators of unusual text patterns, rather than direct evidence of hallucination.
\item[\textbf{Morphosyntactic diversity}] Variation in case, tense, mood, and other linguistic features.
\item[\textbf{Part-of-speech-weighted top-word ratios}] Distributions of nouns, verbs, and adjectives among frequent words.
\end{description}

\subsubsection{Polish Classifier Results}
XGBoost achieved the highest validation macro-F1 among the evaluated configurations (Table~\ref{tab:model-comparison}). The selected model achieved validation accuracy of 0.946 and macro-F1 of approximately 0.85. The rounded per-class report gives an F1 of 0.97 for both HIGH and LOW; MEDIUM recall was 0.51 and its F1 was 0.62. The weaker MEDIUM result reflects the difficulty of separating intermediate cases. The corresponding test macro-F1 was approximately 0.83. Feature-importance summaries are reported in Table~\ref{tab:shap}.

\paragraph{Best model configuration.}
The retained configuration, \texttt{XGB\_RegL1L2\_d8\_n250\_lr008\_a02\_l05}, uses \texttt{n\_estimators = 250}, \texttt{max\_depth = 8}, \texttt{learning\_rate = 0.08}, \texttt{subsample = 0.75}, \texttt{colsample\_bytree = 0.8}, \texttt{reg\_alpha = 0.2}, and \texttt{reg\_lambda = 0.5}. The objective is \texttt{multi:softprob}, the evaluation metric is \texttt{mlogloss}, and \texttt{random\_state = 42}. The original training configuration disabled label encoding with \texttt{use\_label\_encoder = False}.

\FloatBarrier
\begin{landscape}
\begin{table}[H]
\centering
\footnotesize
\begin{tabular}{lccc}
\toprule
\textbf{Model} & \textbf{Val F1 (macro)} & \textbf{Val F1 (weighted)} & \textbf{Val Accuracy} \\
\midrule
XGB\_RegL1L2\_d8\_n250\_lr008\_a02\_l05 & 0.852303 & 0.941526 & 0.946 \\
XGB\_AggressiveSubsample\_d8\_n300\_lr007 & 0.841951 & 0.938001 & 0.943 \\
XGB\_RegL1\_d7\_n200\_lr01\_a05 & 0.841951 & 0.938001 & 0.943 \\
CatBoost & 0.841948 & 0.937998 & 0.943 \\
XGB\_RegL2\_d6\_n300\_lr005\_l1 & 0.838424 & 0.937647 & 0.943 \\
XGBoost\_nEstimators500\_maxDepth6\_lr007\_gamma15 & 0.836765 & 0.936393 & 0.941 \\
XGB\_StrongRegCombo\_d7\_n400\_lr003\_g2\_mcw4\_a01\_l01 & 0.834315 & 0.933820 & 0.939 \\
XGBoost\_nEstimators400\_maxDepth3\_lr025\_gamma05 & 0.832164 & 0.934450 & 0.938 \\
XGB\_VeryDeep\_LowLR\_d15\_n200\_lr005\_reg & 0.830983 & 0.934794 & 0.941 \\
HistGradientBoosting & 0.828799 & 0.933364 & 0.938 \\
XGBoost\_nEstimators180\_maxDepth12\_lr004\_minChild5 & 0.828858 & 0.931842 & 0.938 \\
XGBoost\_nEstimators100\_maxDepth6\_lr01 & 0.823295 & 0.931375 & 0.937 \\
XGBoost\_nEstimators200\_maxDepth8\_lr005 & 0.825671 & 0.931104 & 0.937 \\
LightGBM & 0.825986 & 0.930186 & 0.934 \\
XGBoost & 0.817084 & 0.927873 & 0.933 \\
MLP\_hidden100\_relu\_adam & 0.806844 & 0.913972 & 0.915 \\
EBM & 0.799630 & 0.914568 & 0.921 \\
MLP\_hidden100\_50\_relu\_lbfgs & 0.794733 & 0.915277 & 0.919 \\
TabNet & 0.793772 & 0.917838 & 0.920 \\
MLP\_hidden50\_50\_tanh\_sgd & 0.796052 & 0.912717 & 0.917 \\
RandomForest\_nEstimators300\_maxDepth20\_minSamples5 & 0.777787 & 0.914178 & 0.926 \\
\bottomrule
\end{tabular}
\caption{Comparison of model performance on the validation set}
\label{tab:model-comparison}
\end{table}
\end{landscape}

\FloatBarrier
\begin{table}[H]
\centering
\begin{tabular}{lcccc}
\toprule
Class & Precision & Recall & F1-score & Support \\
\midrule
LOW & 0.95 & 0.98 & 0.97 & 461 \\
MEDIUM & 0.79 & 0.51 & 0.62 & 74 \\
HIGH & 0.95 & 0.98 & 0.97 & 465 \\
\midrule
\textbf{Accuracy} & \multicolumn{3}{c}{0.95} & 1000 \\
\textbf{Macro avg} & 0.90 & 0.82 & 0.85 & 1000 \\
\textbf{Weighted avg} & 0.94 & 0.95 & 0.94 & 1000 \\
\bottomrule
\end{tabular}
\vspace{6pt}
\caption{Classification Report (Validation) -- Best Quality Classifier Model}
\label{tab:classification-validation}
\end{table}
\begin{table}[H]
\centering
\begin{tabular}{lcccc}
\toprule
Class & Precision & Recall & F1-score & Support \\
\midrule
LOW & 0.94 & 0.97 & 0.96 & 1384 \\
MEDIUM & 0.77 & 0.47 & 0.58 & 225 \\
HIGH & 0.95 & 0.98 & 0.97 & 1391 \\
\midrule
\textbf{Accuracy} & \multicolumn{3}{c}{0.94} & 3000 \\
\textbf{Macro avg} & 0.89 & 0.81 & 0.83 & 3000 \\
\textbf{Weighted avg} & 0.93 & 0.94 & 0.93 & 3000 \\
\bottomrule
\end{tabular}
\vspace{6pt}
\caption{Classification Report (Test) -- Best Quality Classifier Model}
\label{tab:classification-test}
\end{table}
\begin{figure}[htbp]
\centering
\IfFileExists{charts/v3-confusion_matrix.png}{\includegraphics[width=0.9\linewidth]{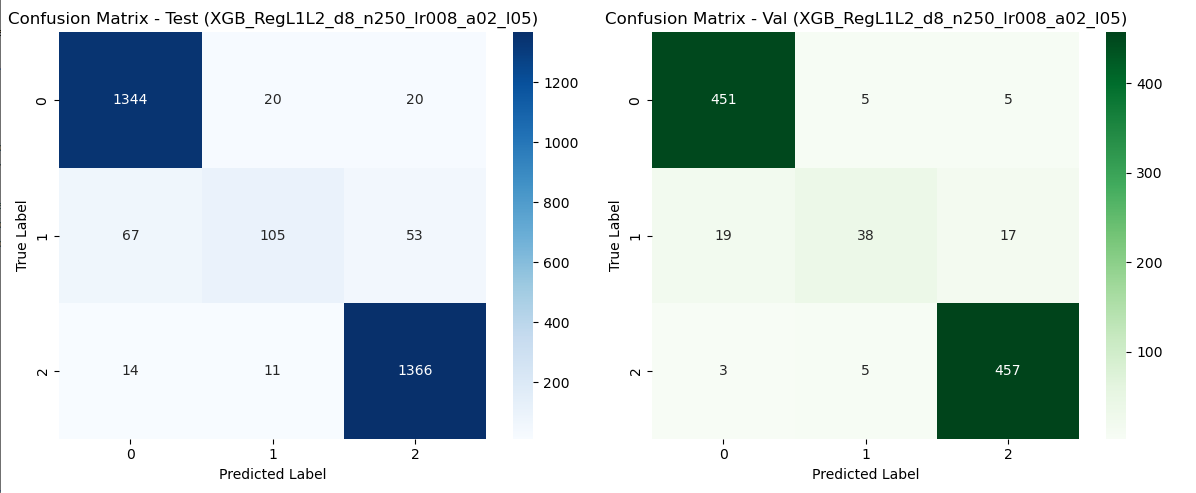}}%
{\fbox{\parbox[c][3cm][c]{0.85\linewidth}{\centering Figure asset: \texttt{\detokenize{charts/v3-confusion_matrix.png}}\\[4pt]Insert the original figure when integrating these sections.}}}
\caption{Test and validation confusion matrices for the unchanged Polish stylometric quality classifier inherited from v3.}
\label{fig:XGBoost-validation}
\end{figure}
\begingroup
\small
\setlength{\LTcapwidth}{\linewidth}
\begin{longtable}{lc}
\toprule
\textbf{Feature} & \textbf{Mean Abs SHAP} \\
\midrule
\endfirsthead
\multicolumn{2}{c}{Table~\ref{tab:shap} continued}\\
\toprule
\textbf{Feature} & \textbf{Mean Abs SHAP} \\
\midrule
\endhead
\midrule
\multicolumn{2}{r}{Continued on next page}\\
\endfoot
\bottomrule
\caption{Top Features by Mean Absolute SHAP Value for quality classification}\label{tab:shap}\\
\endlastfoot
oovs & 0.5726 \\
average\_lines & 0.2524 \\
stop\_word\_ratio & 0.2089 \\
polish\_diacritics\_per\_word & 0.1851 \\
non\_alpha\_word\_fractions & 0.1617 \\
rix & 0.1576 \\
short\_line\_ratio\_20 & 0.1524 \\
avg\_paragraph\_length & 0.1481 \\
lowercase\_ratio\_md & 0.1468 \\
single\_word\_line\_ratio & 0.1449 \\
colons\_per\_sentence & 0.1321 \\
not\_allowed\_chars\_ratio & 0.1122 \\
special\_chars\_ratio\_md & 0.1003 \\
symbol\_to\_word\_ratio & 0.0873 \\
duplicate\_line\_ratio & 0.0860 \\
commas\_per\_sentence & 0.0828 \\
blank\_lines\_ratio & 0.0801 \\
polish\_diacritics\_ratio & 0.0799 \\
char\_ratio\_\_ & 0.0776 \\
emoticons & 0.0759 \\
diacritics\_std\_dev & 0.0739 \\

\end{longtable}
\endgroup

\FloatBarrier
\subsection{Semantic and Content-Based Quality Assessment}\label{Content-Quality}
For the shared continual-pre-training corpus, we used a second quality-control component: a dedicated content-quality classifier for each of the 56 languages. These classifiers complement the stylometric assessment by identifying low-value or undesirable material, including SEO-oriented spam, incoherent text, harmful content, and inconsistent mixtures of topics. They were applied to FineWeb2/HPLT3 resources and to FinePDF, where document-like presentation does not itself guarantee valuable or intact content.

\subsubsection{LLM-Based Annotation}
Bielik v3 had been developed with efficient text-quality assessment as an important intended use. It was therefore used extensively to annotate data in languages already represented in its training. For newly introduced languages, annotation relied on larger open models from the DeepSeek and Qwen families, selected with regard to their capabilities and licenses. Annotation models were updated as suitable new releases became available.

The annotation prompt evaluated multiple aspects of text quality and assigned a score from 1 to 6. Scores of 1--2 formed the \textbf{LQ} class, scores of 5--6 formed the \textbf{HQ} class, and scores of 3--4 were excluded from classifier training. The principal curation priority was to prevent low-quality documents from entering the high-quality pool; rejecting some valuable documents was considered an acceptable trade-off rather than retaining clearly poor material.

\subsubsection{Model Selection and Verification}
For each language, we ran 200 classifier-training configurations and deployed the best-performing individual model.

The typical split was 90\% training, 5\% validation, and 5\% test. These proportions were adjusted for smaller annotation pools. Selection used
\begin{equation}
\mathrm{avg\_f1\_macro}=\frac{\mathrm{F1}_{\mathrm{macro,val}}+\mathrm{F1}_{\mathrm{macro,test}}}{2}.
\end{equation}
Since both evaluation splits contributed to the selection, the reported test score is a selection-stage result rather than an independent final evaluation. The minimum accepted average macro-F1 was above 0.80. When a language fell below this level, we expanded its LLM-labeled pool and repeated classifier training; in practice, additional examples generally made the low-quality patterns easier to distinguish.

Manual spot checks were performed for every language, both on the LLM annotations used for training and on documents rejected during final filter construction. These checks supported qualitative verification of the annotations and inspection of rejection patterns. The reported F1 scores measure agreement with the model-generated labels; they do not directly give the rate at which low-quality documents pass the final corpus filters.

\FloatBarrier
\subsection{Ablation Studies and Filter Selection}\label{Ablations}
We evaluated combinations of stylometric and content-quality criteria to balance document quality, diversity, and the available token budget. Instead of requiring uniformly high confidence from both components, the selected approach allowed strong content value to compensate for some structural imperfections. Documents with lower stylometric quality could therefore be retained when their estimated substantive value was particularly high.

\subsubsection{Experimental Setup and Generalization}
The ablations used GPT-2 small with budgets of 100M, 250M, and 500M tokens. These short proxy experiments were trained on Polish web data and evaluated on validation resources including FineWeb2 and FinePDF. FinePDF was particularly informative for generalization because this document type was absent from the proxy training data.

\begin{figure}[htbp]
\centering
\IfFileExists{charts/ablacje.png}{\includegraphics[width=0.83\linewidth]{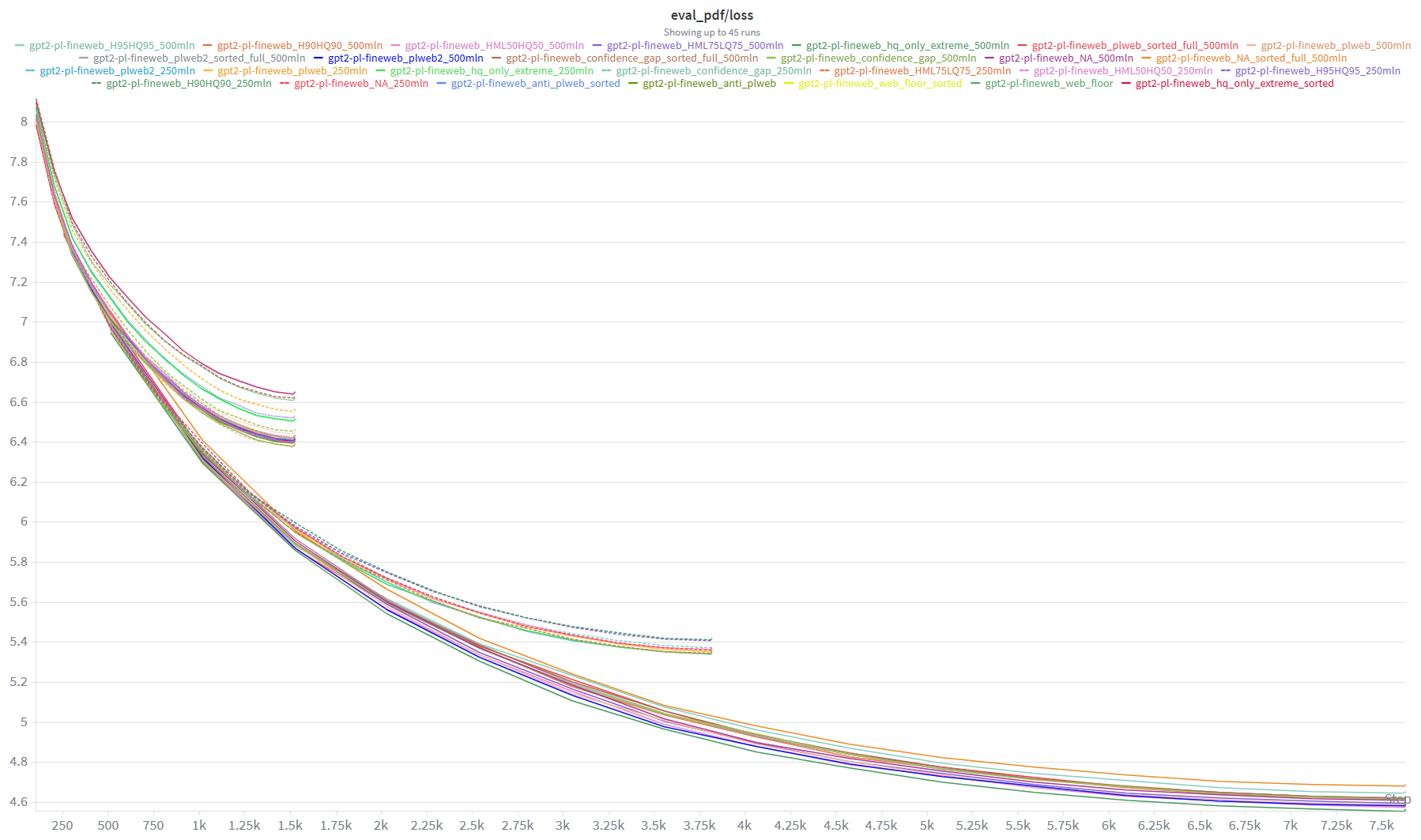}}%
{\fbox{\parbox[c][3cm][c]{0.85\linewidth}{\centering Figure asset: \texttt{\detokenize{charts/ablacje.png}}\\[4pt]Insert the original figure when integrating these sections.}}}
\caption{Validation loss on the PDF-derived evaluation set for GPT-2 small proxy runs with 100M, 250M, and 500M token budgets. The runs used Polish web training data; PDF-derived documents were not included in these training subsets. Variant identifiers retain the notation of the original experiments.}
\label{fig:ablation-curves}
\end{figure}

Figure~\ref{fig:ablation-curves} shows variation in validation loss across filtering variants on the PDF-derived evaluation set. These Polish proxy experiments informed corpus preparation, but the plotted run identifiers do not specify the final multilingual filtering policy. The figure therefore does not quantify the advantage of that policy over a matched baseline or measure the final model's gains across languages.

\subsubsection{Application Across Languages and Sources}
The general strategy was applied across the multilingual corpus, with adjustments where the stylometric classifier rejected too much usable material. Chinese and Japanese were examples where less restrictive criteria were needed. FinePDF also used somewhat milder filtering to accommodate its document-specific characteristics, while retaining content-quality assessment as a separate requirement.

During spot checks, documents rejected by the final FinePDF filters were generally found to be severely degraded or of very low value. The selection strategy combined structural quality and substantive content assessment, adapted to the source and language.

\FloatBarrier
\subsection{Cross-Lingual Filtering at Source-Corpus Scale}\label{Cross-Lingual-Filtering}
Table~\ref{tab:quality_classifiers} summarizes the selected content classifiers and the outcome of applying both quality filters to large source collections. The retention figures describe filtering experiments on these collections. They should not be read as the quantities actually used in the approximately 500-billion token training stage: for some languages, especially English, the quality-filtered source pool greatly exceeded the training budget.

The table reports annotation-model families, labeled sample counts, and classifier scores. Validation and test macro-F1 are expressed as percentages; their average was used for selection.

\FloatBarrier
\begin{landscape}
\begingroup

\scriptsize
\fontsize{0.95em}{0.95\baselineskip}\selectfont
\renewcommand{\arraystretch}{0.94}
\setlength{\tabcolsep}{6pt}
\setlength{\LTcapwidth}{\linewidth}
\setlength{\LTpre}{0pt}
\setlength{\LTpost}{0pt}

\begin{longtable}{lllrrrrrrr}

\toprule
\textbf{Code} &
\textbf{Language} &
\textbf{Annotator} &
\textbf{Samples} &
\textbf{Val F1} &
\textbf{Test F1} &
\textbf{Avg F1} &
\textbf{Source docs} &
\textbf{Retained docs} &
\textbf{Retained (\%)} \\
\midrule
\endfirsthead

\multicolumn{10}{c}{Table~\thetable\ continued}\\
\toprule
\textbf{Code} &
\textbf{Language} &
\textbf{Annotator} &
\textbf{Samples} &
\textbf{Val F1} &
\textbf{Test F1} &
\textbf{Avg F1} &
\textbf{Source docs} &
\textbf{Retained docs} &
\textbf{Retained (\%)} \\
\midrule
\endhead

\midrule
\multicolumn{10}{r}{Continued on next page}\\
\endfoot

\bottomrule
\addlinespace[4pt]
\caption{Content-classifier selection metrics and joint-filter
retention on source collections. F1-score columns are macro-F1
percentages. Source and retained document counts describe
filtering experiments, not the training mixture.}
\label{tab:quality_classifiers}\\
\endlastfoot
sk & Slovak & Bielik v3 & 200{,}000 & 98.32 & 98.40 & 98.36 & 36{,}370{,}746 & 18{,}020{,}638 & 49.55\% \\
la & Latin & DeepSeek & 32{,}620 & 97.50 & 98.50 & 98.00 & 960{,}150 & 237{,}746 & 24.76\% \\
sl & Slovenian & Bielik v3 & 200{,}000 & 97.72 & 97.28 & 97.50 & 16{,}811{,}963 & 10{,}457{,}700 & 62.20\% \\
fi & Finnish & Bielik v3 & 200{,}000 & 97.64 & 97.24 & 97.44 & 36{,}710{,}816 & 23{,}020{,}197 & 62.71\% \\
pl & Polish & Bielik v3 & 200{,}000 & 96.96 & 97.72 & 97.34 & 481{,}917{,}709 & 248{,}137{,}366 & 51.49\% \\
gd & Scottish Gaelic & Qwen & 7{,}800 & 96.50 & 97.50 & 97.00 & 204{,}011 & 38{,}856 & 19.05\% \\
hr & Croatian & Bielik v3 & 115{,}800 & 96.96 & 96.96 & 96.96 & 31{,}156{,}248 & 19{,}306{,}220 & 61.97\% \\
fr & French & Bielik v3 & 200{,}000 & 96.44 & 97.20 & 96.82 & 360{,}058{,}973 & 149{,}641{,}585 & 41.56\% \\
lt & Lithuanian & Bielik v3 & 200{,}000 & 96.72 & 96.88 & 96.80 & 20{,}406{,}689 & 12{,}369{,}207 & 60.61\% \\
sq & Albanian & Bielik v3 & 128{,}200 & 96.64 & 96.96 & 96.80 & 11{,}184{,}649 & 7{,}199{,}162 & 64.37\% \\
et & Estonian & Bielik v3 & 200{,}000 & 96.44 & 96.92 & 96.68 & 13{,}735{,}897 & 9{,}203{,}475 & 67.00\% \\
sr & Serbian & Bielik v3 & 200{,}000 & 96.52 & 96.60 & 96.56 & 7{,}081{,}694 & 4{,}924{,}333 & 69.54\% \\
bg & Bulgarian & Bielik v3 & 200{,}000 & 96.76 & 96.12 & 96.44 & 25{,}994{,}731 & 15{,}661{,}162 & 60.25\% \\
de & German & Bielik v3 & 200{,}000 & 95.96 & 96.80 & 96.38 & 495{,}964{,}485 & 253{,}330{,}118 & 51.08\% \\
it & Italian & Bielik v3 & 200{,}000 & 96.08 & 96.60 & 96.34 & 238{,}984{,}437 & 127{,}392{,}112 & 53.31\% \\
tr & Turkish & Bielik v3 & 200{,}000 & 96.28 & 96.20 & 96.24 & 95{,}129{,}129 & 61{,}306{,}157 & 64.45\% \\
bs & Bosnian & Bielik v3 & 120{,}200 & 96.24 & 96.20 & 96.22 & 37{,}077{,}634 & 22{,}840{,}300 & 61.60\% \\
no & Norwegian & Bielik v3 & 200{,}000 & 96.56 & 95.88 & 96.22 & 38{,}144{,}343 & 18{,}240{,}029 & 47.82\% \\
cs & Czech & Bielik v3 & 200{,}000 & 95.84 & 96.48 & 96.16 & 107{,}801{,}780 & 53{,}590{,}700 & 49.71\% \\
hu & Hungarian & Bielik v3 & 200{,}000 & 96.24 & 96.04 & 96.14 & 75{,}122{,}358 & 47{,}184{,}673 & 62.81\% \\
is & Icelandic & Bielik v3 & 113{,}000 & 96.08 & 96.16 & 96.12 & 4{,}295{,}902 & 2{,}835{,}356 & 66.00\% \\
ru & Russian & Bielik v3 & 200{,}000 & 96.16 & 95.40 & 95.78 & 699{,}083{,}579 & 414{,}642{,}779 & 59.31\% \\
es & Spanish & Bielik v3 & 200{,}000 & 96.04 & 95.48 & 95.76 & 441{,}287{,}261 & 278{,}724{,}087 & 63.16\% \\
pt & Portuguese & Bielik v3 & 200{,}000 & 95.80 & 95.36 & 95.58 & 199{,}737{,}979 & 103{,}059{,}894 & 51.60\% \\
da & Danish & Bielik v3 & 200{,}000 & 95.72 & 95.32 & 95.52 & 45{,}391{,}655 & 24{,}732{,}333 & 54.49\% \\
nl & Dutch & Bielik v3 & 200{,}000 & 95.56 & 95.20 & 95.38 & 147{,}301{,}270 & 113{,}516{,}725 & 77.06\% \\
az & Azerbaijani & DeepSeek & 5{,}900 & 94.50 & 96.00 & 95.25 & 11{,}068{,}886 & 6{,}184{,}719 & 55.87\% \\
en & English & Bielik v3 & 200{,}000 & 94.84 & 95.44 & 95.14 & 25{,}886{,}364{,}489 & 16{,}897{,}411{,}393 & 65.28\% \\
uk & Ukrainian & Bielik v3 & 200{,}000 & 95.12 & 95.12 & 95.12 & 53{,}101{,}726 & 35{,}462{,}080 & 66.78\% \\
lv & Latvian & Bielik v3 & 200{,}000 & 94.36 & 95.04 & 94.70 & 11{,}323{,}357 & 7{,}101{,}673 & 62.72\% \\
hy & Armenian & DeepSeek & 6{,}400 & 94.00 & 95.00 & 94.50 & 6{,}120{,}708 & 911{,}143 & 14.89\% \\
sv & Swedish & Bielik v3 & 200{,}000 & 94.28 & 94.44 & 94.36 & 59{,}485{,}306 & 34{,}076{,}722 & 57.29\% \\
el & Greek & Bielik v3 & 40{,}000 & 93.24 & 93.56 & 93.40 & 47{,}421{,}073 & 30{,}662{,}925 & 64.66\% \\
ro & Romanian & Bielik v3 & 200{,}000 & 92.44 & 92.88 & 92.66 & 58{,}303{,}671 & 27{,}962{,}519 & 47.96\% \\
ka & Georgian & DeepSeek & 4{,}080 & 91.20 & 93.59 & 92.39 & 6{,}129{,}277 & 4{,}564{,}191 & 74.47\% \\
zh & Chinese & DeepSeek & 22{,}870 & 93.50 & 91.16 & 92.33 & 636{,}058{,}984 & 181{,}866{,}526 & 28.59\% \\
cy & Welsh & DeepSeek & 9{,}470 & 91.20 & 93.20 & 92.20 & 1{,}081{,}964 & 615{,}424 & 56.88\% \\
fo & Faroese & DeepSeek & 6{,}170 & 89.50 & 93.50 & 91.50 & 323{,}744 & 196{,}139 & 60.58\% \\
ga & Irish & DeepSeek & 10{,}940 & 94.00 & 88.80 & 91.40 & 786{,}682 & 232{,}747 & 29.59\% \\
kk & Kazakh & DeepSeek & 10{,}550 & 90.80 & 90.80 & 90.80 & 5{,}119{,}534 & 2{,}955{,}927 & 57.74\% \\
mk & Macedonian & DeepSeek & 5{,}300 & 90.46 & 90.43 & 90.45 & 6{,}791{,}449 & 3{,}212{,}156 & 47.30\% \\
ko & Korean & DeepSeek & 10{,}280 & 90.99 & 89.49 & 90.24 & 60{,}874{,}355 & 14{,}875{,}150 & 24.44\% \\
mt & Maltese & DeepSeek & 5{,}600 & 89.00 & 90.49 & 89.74 & 752{,}732 & 174{,}213 & 23.14\% \\
vi & Vietnamese & DeepSeek & 10{,}140 & 89.49 & 89.74 & 89.62 & 61{,}064{,}199 & 16{,}112{,}802 & 26.39\% \\
he & Hebrew & DeepSeek & 13{,}210 & 88.33 & 90.00 & 89.16 & 14{,}491{,}748 & 7{,}933{,}537 & 54.75\% \\
lb & Luxembourgish & Qwen & 10{,}810 & 88.99 & 88.99 & 88.99 & 407{,}476 & 147{,}995 & 36.32\% \\
be & Belarusian & DeepSeek & 7{,}200 & 90.97 & 86.97 & 88.97 & 2{,}999{,}605 & 2{,}011{,}994 & 67.08\% \\
ca & Catalan & DeepSeek & 6{,}100 & 87.00 & 89.50 & 88.25 & 26{,}411{,}666 & 13{,}585{,}058 & 51.44\% \\
gl & Galician & DeepSeek & 10{,}220 & 84.20 & 87.00 & 85.60 & 4{,}033{,}255 & 2{,}060{,}646 & 51.09\% \\
cnr & Montenegrin & Qwen & 25{,}750 & 88.38 & 81.43 & 84.90 & 786{,}429 & 616{,}837 & 78.44\% \\
ar & Arabic & DeepSeek & 11{,}000 & 85.33 & 83.97 & 84.65 & 61{,}977{,}525 & 28{,}703{,}778 & 46.31\% \\
ja & Japanese & Qwen & 26{,}500 & 84.00 & 85.20 & 84.60 & 400{,}138{,}563 & 85{,}842{,}406 & 21.45\% \\
eu & Basque & DeepSeek & 8{,}300 & 83.20 & 85.60 & 84.40 & 3{,}219{,}470 & 1{,}529{,}266 & 47.50\% \\
hi & Hindi & DeepSeek & 6{,}360 & 83.00 & 83.67 & 83.33 & 22{,}095{,}985 & 10{,}219{,}705 & 46.25\% \\
id & Indonesian & Qwen & 20{,}150 & 83.60 & 79.20 & 81.40 & 100{,}238{,}529 & 34{,}553{,}610 & 34.47\% \\
fa & Persian & Qwen & 8{,}400 & 83.60 & 77.60 & 80.60 & 58{,}843{,}652 & 20{,}997{,}308 & 35.68\% \\
\end{longtable}
\endgroup
\end{landscape}
\FloatBarrier

Retention varied substantially by language and source. For example, the joint filters retained 62.71\% of the Finnish FineWeb2 collection and 24.76\% of the Latin collection. Such differences reflect the interaction between source material and filter behavior; retention alone is not a measure of intrinsic language quality. Manual inspection identified patterns including corrupted text, degraded OCR, low-quality translations, and non-informative filler. These observations motivate source-aware filtering without assigning an unmeasured proportion of rejections to any one cause.

\FloatBarrier
\subsection{Longitudinal Analysis of English Web Data}\label{Longitudinal-Quality}
As groundwork for preparing substantially larger English corpora, we applied the joint quality pipeline to 110 Common Crawl dumps spanning late 2013 to mid-2025. This analysis covered approximately 25.89 billion documents and retained approximately 16.90 billion, with an overall document-weighted pass rate of 65.28\%. It is a source-scale curation study, not the English training exposure of Bielik v3.2.

\begin{figure}[htbp]
\centering
\IfFileExists{charts/fineweb.png}{\includegraphics[width=0.9\linewidth]{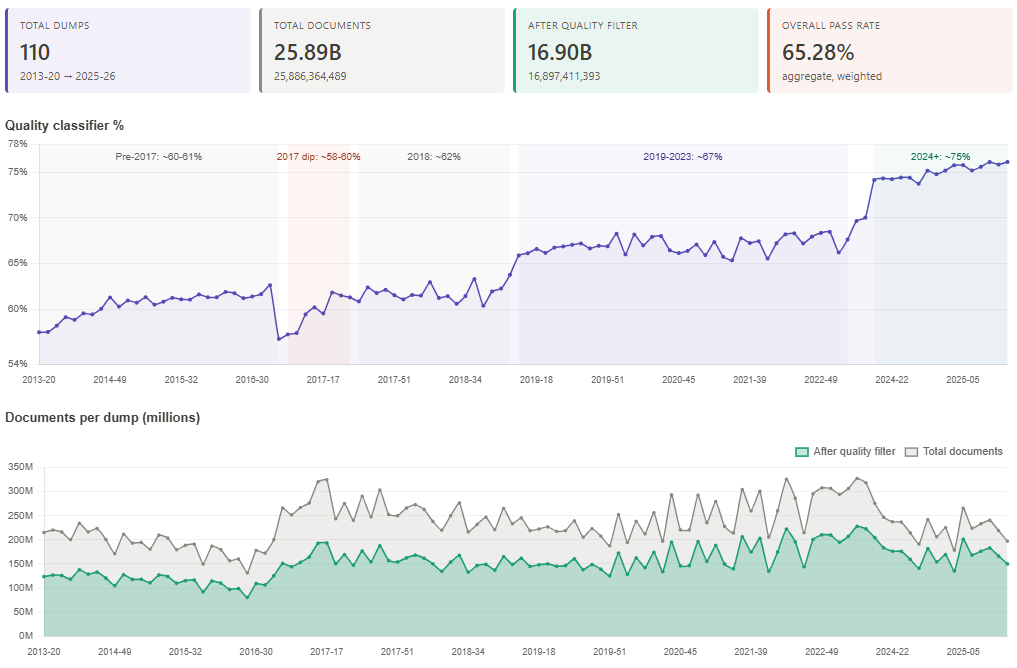}}%
{\fbox{\parbox[c][3cm][c]{0.85\linewidth}{\centering Figure asset: \texttt{\detokenize{charts/fineweb.png}}\\[4pt]Insert the original figure when integrating these sections.}}}
\caption{Joint-filter analysis of 110 Common Crawl dumps spanning 2013--2025. Top: document pass rates over time. Bottom: source and retained document counts, totaling approximately 25.89B and 16.90B. Possible links between recent pass-rate increases and LLM-generated or edited text remain hypotheses.}
\label{fig:fineweb-longitudinal}
\end{figure}

The pass rates varied over time, including a localized decline around 2017 and higher rates in 2024--2025 (Figure~\ref{fig:fineweb-longitudinal}). One possible explanation for the later increase is wider use of LLMs to generate or edit web text: corrected spelling and more regular formatting may improve observable quality indicators. This is a hypothesis, not a demonstrated causal attribution. Better surface form does not necessarily imply more useful or accurate content, and neither classifier fully substitutes for a more thorough assessment by capable LLMs.

The study also demonstrates the feasibility of applying the pipeline to collections containing billions of documents. Its retention figures characterize the behavior of the filtering process; they do not establish the factual correctness of every retained document or the origin of changes in web quality.

\FloatBarrier
\subsection{FineWeb2 and HPLT-3 for Lower-Resource Languages}
We compared source collections using a common criterion requiring a high-quality indication from both the stylometric and content classifiers. Table~\ref{tab:fineweb-hplt-comparison} reports document yields, rather than token volumes or the quantities subsequently selected for training.

FineWeb2 generally produced a higher retained fraction in this comparison, whereas HPLT-3 often supplied a larger absolute number of retained documents because of its larger source collections. This distinction supported using complementary resources when assembling the multilingual corpus under quality and token-budget constraints.
\begingroup
\setlength{\intextsep}{8pt}

\begin{table}[H]
\centering
\small
\setlength{\tabcolsep}{7pt}
\setlength{\abovecaptionskip}{0pt}
\setlength{\belowcaptionskip}{0pt}
\renewcommand{\arraystretch}{1.00}

\begin{adjustbox}{max width=\linewidth}
\begin{tabular}{@{}llrrr@{}}
\toprule
\textbf{Language} &
\textbf{Source} &
\textbf{Total Documents} &
\textbf{Retained docs} &
\textbf{Yield (\%)} \\
\midrule

Azerbaijani (az) & FineWeb2 & 7,291,231 & 1,831,742 & 25.12\% \\
                & HPLT3    & 11,068,886 & 2,162,173 & 19.53\% \\
\addlinespace[3pt]

Belarusian (be) & FineWeb2 & 2,100,873 & 762,228 & 36.28\% \\
                & HPLT3    & 2,999,605 & 920,955 & 30.70\% \\
\addlinespace[3pt]

Czech (cs) & FineWeb2 & 66,067,904 & 17,263,389 & 26.13\% \\
           & HPLT3    & 107,801,780 & 23,981,083 & 22.25\% \\
\addlinespace[3pt]

Estonian (et) & FineWeb2 & 10,218,587 & 4,944,215 & 48.38\% \\
              & HPLT3    & 13,735,897 & 5,788,848 & 42.14\% \\
\addlinespace[3pt]

Hungarian (hu) & FineWeb2 & 49,935,986 & 18,949,557 & 37.95\% \\
               & HPLT3    & 75,122,358 & 25,075,713 & 33.38\% \\
\addlinespace[3pt]

Icelandic (is) & FineWeb2 & 3,014,429 & 981,769 & 32.57\% \\
               & HPLT3    & 4,295,902 & 1,228,591 & 28.60\% \\
\addlinespace[3pt]

Latvian (lv) & FineWeb2 & 8,030,316 & 2,951,375 & 36.75\% \\
             & HPLT3    & 11,323,357 & 3,489,470 & 30.82\% \\
\addlinespace[3pt]

Macedonian (mk) & FineWeb2 & 4,150,902 & 1,058,254 & 25.49\% \\
                & HPLT3    & 6,791,449 & 1,298,587 & 19.12\% \\
\addlinespace[3pt]

Maltese (mt) & FineWeb2 & 489,190 & 75,426 & 15.42\% \\
             & HPLT3    & 752,732 & 63,985 & 8.50\% \\
\addlinespace[3pt]

Slovak (sk) & FineWeb2 & 29,991,521 & 7,492,959 & 24.98\% \\
            & HPLT3    & 36,370,746 & 9,319,278 & 25.62\% \\
\addlinespace[3pt]

Slovenian (sl) & FineWeb2 & 12,059,130 & 4,823,942 & 40.00\% \\
               & HPLT3    & 16,811,963 & 6,081,196 & 36.17\% \\

\bottomrule
\end{tabular}
\end{adjustbox}

\par\vspace{6pt}

\caption{Comparison of document yields between FineWeb2 and HPLT-3
datasets requiring a high-quality indication from both quality
classifiers across selected languages.}
\label{tab:fineweb-hplt-comparison}
\end{table}
\endgroup

\FloatBarrier
\subsection{Text Quality Rating Benchmark}\label{Rating-Benchmark}
We developed an internal benchmark to evaluate LLMs as efficient multilingual text-quality raters. Models assign a score from 1 to 6 using only a single-token response, without generating an explanation. The benchmark covers FineWeb2 and FinePDF resources across languages; Tables~\ref{tab:rating_benchmark_fineweb} and~\ref{tab:rating_benchmark_finepdf} retain the selected language subsets used in the report.

\subsubsection{Reference Ratings and Scoring}
DeepSeek-V3 produced the reference ratings with reasoning, and Qwen3.5-397B-A17B provided a second model-based assessment. The benchmark measures agreement with these reference ratings. Qwen3.5-397B-A17B also appears among the evaluated models.

We report \textit{Weighted Score}, not exact-match accuracy. A response receives 1 point for the correct rating, 0.5 points for a rating differing by one level, and 0 points for a larger error or an unparseable response. For a language, the score is the mean over its documents, expressed as a percentage. The reported \textit{Avg} is the unweighted mean of the language scores in the relevant table; each language has equal weight regardless of its sample count. Thus, ``weighted'' refers to partial credit for near-miss ratings, not to weighting languages by sample count.

Bielik-11B-v3.2-Instruct achieved 100\% response parseability in every evaluated language. The recorded language-average Weighted Scores for the full FineWeb and FinePDF evaluations were 80.5\% and 69.9\%, respectively; the complete language composition and per-language breakdown of those aggregates are not reported here. For the selected language subsets below, the averages are 88.6\% and 71.2\%, respectively, computed from the rounded per-language scores. The full-benchmark and subset averages refer to different language compositions and should not be interchanged.

\FloatBarrier
\begin{landscape}
\setlength{\intextsep}{8pt}
\begin{table}[H]
\centering
\adjustbox{max width=\linewidth, center}{%
\small
\begin{tabular}{l|c|ccccccccccc}
\toprule
\textbf{Model} & \textbf{Avg} & \textbf{Albanian} & \textbf{Armenian} & \textbf{Basque} & \textbf{Belarusian} & \textbf{Bulgarian} & \textbf{Croatian} & \textbf{English} & \textbf{Italian} & \textbf{Polish} & \textbf{Russian} & \textbf{Spanish} \\
\midrule
\textbf{Bielik-11B-v3.2-Instr.}\textsuperscript{*} & \textbf{88.6\%} & 95.5\% & 88.6\% & 72.8\% & 92.6\% & 93.0\% & 93.7\% & 81.4\% & 94.4\% & 85.8\% & 82.3\% & 94.5\% \\
\textbf{Bielik-11B-v3.1-Instr.}\textsuperscript{*} & \textbf{84.3\%} & 92.7\% & 88.1\% & 73.8\% & 89.4\% & 88.3\% & 84.2\% & 78.3\% & 86.2\% & 80.1\% & 78.7\% & 87.5\% \\
Qwen3.5-397B (FP8) & \textbf{80.4\%} & 85.4\% & 80.4\% & 62.4\% & 83.1\% & 84.0\% & 85.5\% & 80.7\% & 87.4\% & 70.6\% & 76.3\% & 88.7\% \\
Gemma-4-31B & \textbf{78.1\%} & 85.5\% & 82.4\% & 73.8\% & 83.6\% & 80.0\% & 80.9\% & 74.6\% & 82.0\% & 63.4\% & 73.5\% & 79.6\% \\
Gemini-3.1-Flash & \textbf{76.0\%} & 80.3\% & 79.5\% & 56.8\% & 80.4\% & 76.9\% & 83.8\% & 74.3\% & 82.8\% & 68.3\% & 71.9\% & 81.3\% \\
Qwen3.5-122B & \textbf{75.3\%} & 79.8\% & 80.6\% & 63.7\% & 79.6\% & 82.3\% & 80.5\% & 74.8\% & 81.4\% & 55.8\% & 71.8\% & 78.1\% \\
\textbf{Bielik-11B-v3-Instr.} & \textbf{65.6\%} & 76.8\% & 23.3\% & 50.2\% & 68.5\% & 75.0\% & 72.3\% & 71.7\% & 80.4\% & 55.9\% & 63.9\% & 83.8\% \\
EuroLLM-22B-Instr. & \textbf{61.8\%} & 78.9\% & 56.1\% & 36.4\% & 62.2\% & 73.1\% & 73.2\% & 49.1\% & 68.3\% & 58.3\% & 53.0\% & 70.5\% \\
Mistral-Nemo-Instr. & \textbf{57.7\%} & 65.0\% & 53.2\% & 49.4\% & 66.8\% & 58.3\% & 70.4\% & 51.8\% & 49.1\% & 54.0\% & 54.3\% & 62.3\% \\
Llama-3.3-70B-Instr. & \textbf{56.8\%} & 63.6\% & 56.5\% & 38.8\% & 57.8\% & 64.1\% & 69.3\% & 54.3\% & 63.6\% & 43.5\% & 52.9\% & 60.5\% \\
Olmo-3.1-32B-Instr. & \textbf{55.6\%} & 45.9\% & 22.5\% & 51.9\% & 54.1\% & 55.7\% & 66.7\% & 66.1\% & 72.3\% & 54.4\% & 55.9\% & 65.8\% \\
\bottomrule
\end{tabular}
}

\par\vspace{6pt}

\caption{LLM Weighted Scores for single-token text-quality ratings on a 1--6 scale (selected FineWeb2 languages; Avg is the equal-weight language mean)}
\label{tab:rating_benchmark_fineweb}
\par\smallskip
{\footnotesize \noindent\textsuperscript{*}\,Bielik v3.1 and Bielik v3.2 were deliberately optimized for text-quality assessment and repair; quality rating was also reinforced during an RL stage. Its intended use is fast, efficient data curation.}
\end{table}

\begin{table}[H]
\centering
\adjustbox{max width=\linewidth, center}{%
\small
\begin{tabular}{l|c|ccccccccc}
\toprule
\textbf{Model} & \textbf{Avg} & \textbf{French} & \textbf{Galician} & \textbf{German} & \textbf{Irish} & \textbf{Latin} & \textbf{Russian} & \textbf{Slovenian} & \textbf{Turkish} & \textbf{Ukrainian} \\
\midrule
\textbf{Bielik-11B-v3.2-Instr.}\textsuperscript{*} & \textbf{71.2\%} & 78.3\% & 74.2\% & 76.8\% & 69.8\% & 70.8\% & 65.6\% & 67.6\% & 63.7\% & 73.8\% \\
\textbf{Bielik-11B-v3.1-Instr.}\textsuperscript{*} & \textbf{68.2\%} & 77.3\% & 65.9\% & 74.5\% & 68.5\% & 64.5\% & 61.9\% & 68.7\% & 60.0\% & 72.9\% \\
Qwen3.5-122B & \textbf{66.5\%} & 74.1\% & 64.7\% & 73.2\% & 61.9\% & 59.7\% & 66.9\% & 61.8\% & 65.5\% & 71.1\% \\
Qwen3.5-397B (FP8) & \textbf{64.8\%} & 73.2\% & 63.9\% & 72.5\% & 60.7\% & 65.4\% & 60.6\% & 60.8\% & 55.2\% & 71.1\% \\
Gemma-4-31B & \textbf{63.6\%} & 73.4\% & 62.8\% & 74.6\% & 61.1\% & 60.4\% & 62.5\% & 58.3\% & 50.3\% & 68.5\% \\
Gemini-3.1-Flash & \textbf{61.2\%} & 68.3\% & 61.6\% & 68.9\% & 54.0\% & 61.2\% & 65.1\% & 60.2\% & 49.6\% & 62.2\% \\
DeepSeek-V4-Flash & \textbf{57.4\%} & 64.7\% & 57.2\% & 61.8\% & 54.1\% & 58.5\% & 55.4\% & 51.8\% & 47.0\% & 65.8\% \\
\textbf{Bielik-11B-v3-Instr.} & \textbf{54.2\%} & 66.5\% & 52.5\% & 59.5\% & 54.3\% & 50.5\% & 47.6\% & 52.4\% & 42.5\% & 62.0\% \\
Mistral-Small-24B & \textbf{52.2\%} & 58.1\% & 53.8\% & 57.7\% & 51.4\% & 48.1\% & 45.9\% & 53.6\% & 41.8\% & 59.7\% \\
EuroLLM-22B-Instr. & \textbf{50.9\%} & 59.1\% & 52.3\% & 54.6\% & 56.2\% & 52.8\% & 44.0\% & 48.3\% & 41.1\% & 49.2\% \\
Olmo-3.1-32B-Instr. & \textbf{50.2\%} & 59.7\% & 50.1\% & 57.5\% & 55.8\% & 37.9\% & 45.4\% & 51.6\% & 43.1\% & 50.2\% \\
Qwen2.5-14B-Instr. & \textbf{49.1\%} & 56.3\% & 47.7\% & 51.2\% & 51.4\% & 46.3\% & 43.8\% & 51.1\% & 42.2\% & 52.1\% \\
\bottomrule
\end{tabular}
}

\par\vspace{6pt}

\caption{LLM Weighted Scores for single-token text-quality ratings on a 1--6 scale (selected FinePDF languages; Avg is the equal-weight language mean).}
\label{tab:rating_benchmark_finepdf}
\par\smallskip
{\footnotesize \noindent\textsuperscript{*}\,Bielik v3.1 and Bielik v3.2 were deliberately optimized for text-quality assessment and repair; quality rating was also reinforced during an RL stage. Its intended use is fast, efficient data curation.}
\end{table}
\end{landscape}
\FloatBarrier

The selected FineWeb2 results show a substantial improvement over the earlier Bielik v3, including in newly introduced languages such as Armenian and Basque. In the selected FinePDF comparison, v3.2 also improves on v3 and achieves the highest average among the listed models. These results characterize single-token agreement with the model-generated reference ratings, not factual verification of arbitrary documents.

The benchmark was developed alongside the curation work to identify models suitable for large-scale annotation. Bielik v3.2's quality-rating behavior was an intended capability, including reinforcement during one RL stage. The objective was to build a small, fast tool for rating and repairing text; the evaluation therefore provides an internal, task-specific measurement of model-rating agreement.

\subsubsection{Multilingual Instruction Generation}
Instruction data was expanded from the Polish and English coverage of v3 to all 56 languages represented in v3.2. For the 32 previously represented languages, instructions were most often generated with Bielik v3. For the newly introduced languages, we used larger open models from the Qwen and DeepSeek families.

Input documents were selected for particularly high estimated content quality to reduce generation from poor or harmful source material. For Polish, the inherited thematic classifier additionally helped provide representation across categories, especially for QA generation.

The instruction collections included QA, summarization, information extraction, classification, translation, and document generation. Task and topic selection incorporated feedback from the market and model users, with attention to business uses including banking, law, logistics, and translation services. The resulting collections emphasized thematic variety and practical applications.

A large open model assessed every generated instruction--response pair as a whole. Pairs that did not meet the quality criteria were discarded. The accepted instruction data was used both during continual pre-training, as preparation for instruction tuning, and during SFT.

\subsubsection{Recycling Polish Documents}
For new model, Bielik v3 replaced the Bielik v2.3 recycler used in earlier work. Recycling was restricted to Polish to maintain confidence in the process. Only documents slightly below the quality threshold were considered for repair. Severely degraded text, such as OCR output that would require the model to guess missing content, was excluded to reduce hallucination risk. Harmful content was also excluded: improving its form would not make it suitable training material.

Every repaired document underwent another quality assessment before admission to the corpus. Outputs containing loops or generation artifacts were rejected, as were unchanged documents that still did not meet the quality requirements. The accepted recycled documents are included in the Polish corpus.

\subsubsection{Memory-Aware Deduplication Pipeline}
We developed a pipeline for exact and fuzzy document deduplication based on NVIDIA NeMo Curator \citep{nemo_curator}, tailored to the memory constraints of the hybrid CPU/GPU Helios cluster at Cyfronet. The pipeline comprises five stages:

\begin{description}[leftmargin=0.55cm,style=nextline]
\item[\textbf{Input preparation}] Documents are normalized to a common Parquet schema and partitioned using a target uncompressed size of 128\,MiB. Preliminary quality gating excludes documents labeled \textbf{LOW} by the stylometric classifier with confidence of at least 90\%, or \textbf{LQ} by the content classifier with confidence of at least 95\%.
\item[\textbf{Exact duplicate identification}] NeMo Curator identifies documents with identical text and produces a list of identifiers for removal, with document identifiers assigned during this stage.
\item[\textbf{Exact duplicate removal}] A separate removal stage filters the prepared corpus using these identifiers. Only identifiers for removal within each batch's identifier range are loaded, and vectorized matching replaces Python set-based operations to limit memory overhead.
\item[\textbf{Fuzzy duplicate identification}] The remaining documents are represented using character 24-grams and MinHash, with locality-sensitive hashing (LSH) configured for an approximate 80\% similarity threshold. The configuration uses 20 bands of 13 hashes each (260 MinHash values), 32-bit hashes, and a random seed of 42; five bands are processed per iteration.
\item[\textbf{Fuzzy duplicate removal}] The resulting identifiers for removal are applied to the exact-deduplicated corpus through the same memory-aware removal mechanism, producing the final deduplicated output.
\end{description}

Both deduplication steps use 512\,MB input blocks, with matching block sizes and saved identifier-generation metadata in their corresponding removal stages to preserve identifier alignment. Removal-stage concurrency is limited to 24 Ray CPU slots per node. These adaptations address memory pressure and uneven input sizes while retaining the modular structure of NeMo Curator.

\subsubsection{Summary of Data Curation}
The shared data-curation pipeline combined structural quality assessment, language-specific content filtering, source-aware selection, and targeted Polish text repair. Instruction generation used high-quality source material and model-based assessment of complete instruction--response pairs. Together, these components supported the additional multilingual pre-training stage and the preparation of instruction data while balancing usable token volume, diversity and quality.

\section{Post-training}

The post-training procedure for Bielik v3.2 is structured as a two-phase pipeline consisting of supervised fine-tuning (SFT) followed by reinforcement learning (RL). This approach is intended to combine a broad range of model capabilities within a single model while subsequently improving the quality of generated responses and robustness in interactive settings through reinforcement learning. Throughout both stages, the training examples are serialized according to the ChatML \citep{chatml} format.

\begin{enumerate}
    \item \textbf{Supervised Fine-Tuning (SFT):} The first phase involves training the model on a carefully selected collection of high-quality instruction-response examples spanning a wide variety of domains and all supported languages. The purpose of this stage is to develop the model's conversational behavior and adapt its outputs to the required formatting conventions and linguistic standards. The v3.2 SFT mixture also includes decision-formatted instruction examples in which the model answers questions over explicitly supplied alternatives using the decision interface described in Section~\ref{sec:bielik-one}. The resulting model also provides the cold-start initialization for the subsequent reinforcement learning phase. SFT is performed for one epoch over approximately 26 million samples, with the sequence length limited to 32{,}768 tokens.

    \item \textbf{Reinforcement Learning (RL):} The second phase uses Group Relative Policy Optimization (GRPO) \citep{shao2024deepseekmath} on a multilingual, multi-turn task corpus of more than 200{,}000 tasks. The training combines custom environments with tasks adapted from Adaptive Verifiable Environments (RLVE) \citep{zeng2026rlvescalingreinforcementlearning} and Tool-N1 \citep{zhang2025nemotron}. It was carried out on a 32$\times$GPU GH200 cluster (Helios, Cyfronet) using the Volcano Engine Reinforcement Learning (VERL) framework \citep{sheng2024hybridflow}.
\end{enumerate}

\section{DFlash Draft Model Training}

To enable efficient speculative decoding, we trained dedicated DFlash draft models \citep{chen2026dflash} for the Bielik v3.1 and v3.2 target models. DFlash is a lightweight block diffusion model designed to generate multiple draft tokens in parallel, allowing the target model to verify a larger number of tokens within a single forward pass. The quality of the draft model is therefore an important factor in the overall effectiveness of speculative decoding, as a higher agreement between the draft and target models can improve decoding efficiency.

The draft model was trained progressively throughout the different stages of the main model training pipeline. First, we trained DFlash using the final checkpoint of the base pre-training stage. The resulting draft model was then further trained using data generated by the final SFT checkpoint. Finally, we resumed training from the resulting draft checkpoint using responses generated by the final target model after reinforcement learning (RL).

We regenerated the training responses with the final Bielik v3.1 and v3.2 models and used them to align each draft model with its target's final RL policy.

We also evaluated the newer DFlash 2 architecture \citep{inco2026dflash2} alongside the original DFlash architecture, referred to here as DFlash 1.
For both target models, we evaluated DFlash 1 and DFlash 2 trained on responses regenerated after RL (RD), as well as DFlash 2 trained on the original SFT data (SD). For Bielik v3.2, we also evaluated DFlash 1 trained on the original SFT data. The results are presented in Table~\ref{tab:dflash-results}.

Table~\ref{tab:dflash-results} reports the average acceptance length for the Bielik v3.1 and v3.2 target models. On regenerated data, switching from DFlash 1 to DFlash 2 changed the average acceptance length by $-0.002$ to $+0.123$ tokens for v3.1 and by $-0.018$ to
$+0.187$ tokens for v3.2. The unweighted mean changes across the eight benchmarks were $+0.030$ and $+0.068$ tokens, respectively.
For DFlash 2, regenerated data yielded higher values than SFT data on all eight benchmarks for v3.1, with gains of $0.207$--$0.416$ tokens, and on six of eight benchmarks for v3.2, with lower values on GSM8K and MATH500. The table reports point estimates of acceptance length. Statistical significance, equivalence, latency, and throughput are outside the scope of this comparison.

\begin{table*}[t]
    \centering
    \small
    \begin{tabular}{lcccccccc}
        \toprule
        & \textbf{gsm8k} & \textbf{math500} & \textbf{humaneval} & \textbf{mbpp}
        & \textbf{mt-bench} & \textbf{belebele\_pl} & \textbf{belebele\_en} & \textbf{belebele\_de} \\
        \midrule
        \underline{v3.1 DFlash 1, RD} & 4.641 & 4.756 & 3.984 & 4.354 & \textbf{3.645} & 5.730 & 3.162 & 4.082 \\
        \underline{v3.1 DFlash 2, RD} & \textbf{4.644} & \textbf{4.821} & 3.999 & 4.363 & 3.643 & 5.853 & 3.168 & 4.106 \\
        v3.1 DFlash 2, SD & 4.405 & 4.531 & 3.755 & 4.136 & 3.436 & 5.437 & 2.884 & 3.887 \\
        \midrule
        \underline{v3.2 DFlash 1, RD} & 4.351 & 4.688 & 6.568 & 4.929 & 3.385 & 6.034 & \textbf{4.319} & 4.444 \\
        v3.2 DFlash 1, SD & 4.349 & 4.713 & 6.557 & 4.902 & 3.354 & 5.851 & 4.156 & 4.367 \\
        \underline{v3.2 DFlash 2, RD} & 4.396 & 4.755 & \textbf{6.755} & \textbf{5.046} & 3.399 & \textbf{6.104} & 4.301 & \textbf{4.505} \\
        v3.2 DFlash 2, SD & 4.397 & 4.769 & 6.715 & 4.969 & 3.384 & 5.902 & 4.193 & 4.439 \\
        \bottomrule
    \end{tabular}
    \caption{Average acceptance length (in tokens) for the Bielik v3.1 and v3.2 target models across DFlash architectures and training data sources. RD denotes regenerated data, and SD denotes the original SFT data. All RD variants are underlined to indicate that they were publicly released. Higher values indicate longer acceptance.}
    \label{tab:dflash-results}
\end{table*}

\raggedbottom

\section{Bielik-One: Decision Models}
\label{sec:bielik-one}

Bielik-One provides decision interfaces for Bielik 11B v3.1 and v3.2 over explicitly supplied alternatives. The v3.1 model uses supervised decision adaptation, whereas the native v3.2 interface reads answer probabilities directly from the unchanged Instruct model. Given a textual state, a question and a list of options, each model returns a structured decision and probabilities. Applications include routing, checking requirements, assessing compliance with a rubric and selecting applicable categories. Because option descriptions are supplied with each question, the interface supports changing decision vocabularies rather than classification into a single fixed ontology.

\subsection{Decision interface and adaptation}
The interface supports four answer types: \texttt{choice} selects one of mutually exclusive options; \texttt{binary} answers a yes/no question; \texttt{score} predicts a distribution over an ordered scale; and \texttt{labels} assigns an independent probability to each option, allowing multiple selections or an empty set. The first three types return normalized distributions over their alternatives. Multilabel probabilities are not normalized across options: v3.1 obtains them from a sigmoid head, while v3.2 evaluates each option as a separate binary question. For ordinal questions, the expected level summarizes the distribution; its error differs from the error of the most probable level.

For v3.1, the backbone processes the state, question and options using its chat template. Linear heads read the representation at the answer position, with output rows restricted to the active options and a capacity of 255 options. The categorical heads are initialized from language-model projection rows associated with answer labels. Backbone weights remain frozen; a rank-64 LoRA adapter with scaling parameter $\alpha=128$ adapts attention and MLP projections alongside the decision heads.

The v3.1 decision training uses soft targets and pairs each categorical example with a reordered version of its options. The objective combines cross-entropy for both orders with symmetric KL consistency after aligning their predictions. Ordinal scales are reversed rather than arbitrarily permuted. Multilabel training combines binary cross-entropy with squared-difference consistency. The consistency coefficient is one, the training context is 32,768 tokens and the effective batch size is 64; model selection uses validation accuracy.

Decision-formatted instruction examples were included in the v3.2 SFT mixture. The final Instruct model supports native decision-token readout without an additional adapter or decision-specific heads. This interface uses the decision prompt format supported by Bielik-11B-v3.2-Instruct and reads the original language-model projection at the answer position. Logits for the permitted answer tokens are normalized into an option distribution, without generating a free-form answer. For both reported v3.2 runs, the ChatML prompt ends immediately after the assistant role marker and newline, without thinking tags. Multilabel questions are expanded into one binary decision per option, with a 0.5 selection threshold. They therefore require multiple prompt evaluations rather than the single multilabel-head evaluation used by v3.1. This is an interface to the existing Instruct model, not a further decision-specific fine-tune.

\subsection{Decision benchmark and results}
The native Bielik-One benchmark contains 13,424 training, 2,668 validation and 10,938 primary test questions. The test split includes 3,990 choice, 1,995 binary, 4,554 ordinal-score and 399 multilabel questions. Ten languages are represented: Polish, English, German, French, Spanish, Czech, Slovak, Slovene, Arabic and Chinese. Tasks cover state tracking, information sufficiency, optimization, rule application, requirements, decision quality and risk. Questions provide source extracts or hypothetical scenarios and the rules needed for the decision. Splits are assigned by source group so that related documents and sibling questions remain together. A separate set of 300 diagnostic controls is excluded from the primary metrics.

Both versions are evaluated in BF16 on the same primary test population. The v3.1 results use its standard decision-head protocol \citep{wrobel2026BielikOne11Bv31r1}. For native v3.2, we report the standard prompt and a read-twice variant that repeats the input before the answer readout. Both variants use the same native readout, one option order and a 32,768-token context limit; only input repetition differs. The read-twice evaluation disables the API's input-length threshold for repetition; the complete repeated prompt must fit within the context limit. All 10,938 questions receive valid outputs in each configuration. No generated answer needs format repair; structural validity does not establish semantic correctness. The protocols differ in their readout and multilabel processing, so this comparison concerns complete decision configurations rather than isolating a backbone effect.

Relative to v3.2 standard, repeating the input improves choice accuracy by 5.44 percentage points and multilabel exact match by 3.51 points. Binary and ordinal accuracy also rise, while ordinal MAE increases from 1.015 to 1.053: more exactly correct levels need not imply smaller errors on the remaining questions. Compared with the v3.1 decision model, v3.2 standard has lower choice accuracy but higher binary and ordinal accuracy and higher multilabel exact match and set F1. Read-twice raises choice accuracy to 48.72\%, above the reported v3.1 point estimate, at the cost of a longer prompt. These observations describe the tested decision protocols, distinct from ordinary generative Instruct evaluation.

\begingroup
\setlength{\intextsep}{8pt}
\setlength{\abovecaptionskip}{5pt}
\setlength{\belowcaptionskip}{0pt}

\begin{table}[H]
\centering
\small
\begin{adjustbox}{max width=\linewidth}
\begin{tabular}{lrrr}
\toprule
Metric & One v3.1 & v3.2 standard & v3.2 read-twice \\
\midrule
Choice accuracy (\%)      & 47.6 [45.7, 49.6] & 43.28 & 48.72 \\
Binary accuracy (\%)      & 64.7 [62.5, 66.7] & 66.27 & 66.72 \\
Score accuracy (\%)       & 34.8 [32.9, 36.8] & 37.24 & 38.34 \\
Score MAE                 & 1.031             & 1.015 & 1.053 \\
Labels exact match (\%)   & 51.9 [47.1, 56.9] & 56.89 & 60.40 \\
Labels set F1 (\%)        & 82.2              & 85.54 & 86.43 \\
Invalid decisions         & 0                 & 0     & 0 \\
\bottomrule
\end{tabular}
\end{adjustbox}
\par\vspace{6pt}
\caption{Decision results on 10,938 primary test questions.
The v3.1 column uses Bielik-One-11B-v3.1-r1; both v3.2
columns read original answer tokens from Bielik-11B-v3.2-Instruct
without an adapter or additional trained heads. Brackets give
available 95\% document-family cluster-bootstrap intervals for
v3.1; corresponding intervals are not reported for native v3.2.
Score MAE uses the discrete predicted level; lower is better.
All columns use raw probabilities ($T=1$).}
\label{tab:bielik-one-native}
\end{table}
\endgroup

\subsection{Probability calibration and serving}
For the v3.1 decision model, one temperature per answer type is fitted on validation data by minimizing negative log-likelihood. Categorical probabilities are scaled in log space and multilabel probabilities in logit space. Calibration reduces test negative log-likelihood and expected calibration error for its categorical types; the labels temperature is one and leaves those probabilities unchanged. Positive-temperature scaling preserves categorical argmax and multilabel 0.5-threshold decisions, while changing probability estimates and expected ordinal levels. Table~\ref{tab:bielik-one-native} uses raw probabilities for both versions. Calibration results from earlier head-trained v3.2 models do not characterize the native readout and are not used here.

The \texttt{bielik-one} implementation exposes a typed decision API. The v3.1 adapter package uses a decision-head plugin over vLLM, allowing the unchanged backbone to serve ordinary chat alongside adapted decision requests. Native v3.2 instead reads existing vocabulary-token probabilities and can use a standard vLLM completion endpoint without a decision-head plugin. Its reported results were measured through a BF16 reference implementation that projects the final hidden state onto the requested rows of the original language-model head; they should be distinguished from measurements through an HTTP serving stack.

Reproduction requires specifying standard or read-twice prompting, option order, precision and multilabel processing. In particular, native v3.2 multilabel decisions use one binary read per option and therefore have a different cost from v3.1's joint labels head. The two versions offer a common probability-bearing interface through different implementations: supervised adaptation in v3.1 and direct use of the existing decision-token capabilities in v3.2.

\section{Evaluation}

We compare Bielik 11B v3.0, v3.1, and v3.2 on Polish and multilingual tasks, function calling, and multi-turn interaction. Coverage varies by release. The tables draw on public leaderboard entries, archived evaluations, and local experiments. Comparisons under shared serving conditions are distinguished from results obtained with different evaluation protocols.

\paragraph{Model variants and evaluation protocols.}
SFT and Instruct denote the supervised fine-tuned and final instruction-tuned checkpoints, respectively. Where available, \texttt{none} and \texttt{max} select inference-time reasoning effort. A model can still generate intermediate reasoning in its answer with \texttt{none}. Each comparison uses the stated prompt format, generation budget, and scoring rule. Most tables report point estimates; small differences without uncertainty estimates should not be interpreted as statistically established advantages.

The evaluation includes the following benchmarks and internal probes.

\begin{itemize}
    \item \href{https://huggingface.co/spaces/speakleash/open_pl_llm_leaderboard}{Open PL LLM Leaderboard} \textbf{(Polish)}
    \item \href{https://huggingface.co/spaces/speakleash/polish_eq-bench}{Polish EQ-Bench} \textbf{(Polish)}
    \item \href{https://huggingface.co/spaces/speakleash/cptu_bench}{CPTUB Leaderboard} \textbf{(Polish)}
    \item \href{https://huggingface.co/spaces/speakleash/polish_medical_leaderboard}{Polish Medical Leaderboard} \textbf{(Polish)}

    \item \href{https://huggingface.co/spaces/open-llm-leaderboard-old/open_llm_leaderboard}{Open LLM Leaderboard}

    \item INCLUDE-base-44
    \item Belebele
    \item FLORES
    \item \href{https://huggingface.co/datasets/mrlbenchmarks/global-piqa-nonparallel}{Global PIQA (non-parallel)}
    \item \href{https://huggingface.co/datasets/juletxara/mgsm}{MGSM}
    \item JSONSchemaBench \citep{geng2025jsonschemabench}
    \item mixed-base / mixed-chat (lm-eval harness probes)
    \item \href{https://gorilla.cs.berkeley.edu/leaderboard.html}{Berkeley Function-Calling Leaderboard}
    \item \href{https://github.com/sierra-research/tau2-bench}{$\tau^2$-bench}
    \item Serving-stack evaluation (vLLM chat parsers; OpenAI-compatible chat API)
\end{itemize}

\subsection{Open PL LLM Leaderboard} \label{Open-PL-LLM-Leaderboard}

The Open PL LLM Leaderboard adapts the Open LLM Leaderboard v1 framework \citep{open-llm-leaderboard-v1} to Polish. It uses the lm-evaluation-harness \citep{eval-harness} to score classification, reading comprehension, and short-answer tasks \citep{open-pl-llm-leaderboard,ociepa2024bielik7bv01polish}. Each task is evaluated independently of a conversational exchange.

\paragraph{Tasks:}
\begin{itemize}
    \item \textbf{polemo2:} Sentiment analysis of online consumer reviews across four domains (medicine, hotels, products, university) with four-class labeling (positive, negative, neutral, ambiguous) \citep{kocon-etal-2019-multi}; metric: accuracy.
    \item \textbf{klej-ner:} Named entity recognition in sentences containing single-type entities, classifying into six categories (no entity, place, person, organization, time, geographical name) \citep{rybak-etal-2020-klej}; metric: accuracy.
    \item \textbf{8tags:} Topic classification of social media headlines into eight categories (film, history, food, medicine, motorization, work, sport, technology) \citep{dadas-etal-2020-evaluation}; metric: accuracy.
    \item \textbf{belebele:} Machine reading comprehension for question answering \citep{bandarkar-etal-2024-belebele}; metric: accuracy.
    \item \textbf{dyk:} Question answering based on human-annotated pairs from Wikipedia's "Did You Know" section \citep{marcinczuk2013open}; metric: binary F1.
    \item \textbf{ppc:} Text similarity assessment using manually labeled sentence pairs (exact paraphrases, close paraphrases, non-paraphrases) \citep{9945218}; metric: accuracy.
    \item \textbf{psc:} Text-similarity classification using pairs of extractive and abstractive news summaries: the model predicts whether they refer to the same article \citep{ogro:kop:14:lrec,rybak-etal-2020-klej}; metric: binary F1.
    \item \textbf{cbd:} Text classification for cyberbullying and hate-speech detection \citep{ptaszynski2023expert}; metric: macro F1.
    \item \textbf{polqa:} Open-domain question answering from the "Jeden z dziesi\k{e}ciu" TV show, with and without context (abstractive QA/RAG) \citep{rybak-etal-2024-polqa-polish}; metrics: reranking accuracy and generated-answer accuracy with thresholded edit-distance matching for text and numeric matching for numerical references.
    \item \textbf{poquad:} Context-based extractive question answering (QA/RAG) \citep{tuora2023poquad}; metric: answer accuracy with thresholded edit-distance matching for text and numeric matching for numerical references.
    \item \textbf{eqbench:} emotional intelligence benchmark \citep{paech2024eqbenchemotionalintelligencebenchmark}; metric: custom.
\end{itemize}

The evaluation combines multiple-choice and free-generation tasks:
\begin{itemize}
    \item \textbf{Log-likelihood:} Candidate answers are scored by their conditional log-likelihood under the task's scoring rule. This supports evaluation of base models without requiring free-form answer generation.
    \item \textbf{Generation:} The model generates an answer, which is scored using the task-specific metric.
\end{itemize}

We report the leaderboard's five-shot setting. The aggregate combines task scores after normalization against their respective baselines.

The ranking omits PLLuM because of reported overlap between its training data and the training splits of these benchmarks, except for Belebele and EQ-Bench.

\begin{table*}[t]
\centering
\small
\begin{tabular}{lrr}
\toprule
\textbf{Model} & \textbf{Parameters (B)} & \textbf{Average} \\
\midrule
Qwen2.5-72B & 72.7 & 67.38 \\
Qwen2.5-32B & 32.8 & 66.73 \\
Qwen-72B & 72.7 & 66.02 \\
Qwen2.5-14B & 14.8 & 62.71 \\
Meta-Llama-3-70B & 70.6 & 62.07 \\
Qwen1.5-72B & 72.7 & 61.11 \\
Meta-Llama-3.1-70B & 70.6 & 60.87 \\
Mixtral-8x22B-v0.1 & 141.0 & 60.75 \\
\textbf{Bielik-11B-v3.1-Base} & 11.2 & 60.43 \\
Mistral-Small-24B-Base-2501 & 24.0 & 59.90 \\
Qwen1.5-32B & 32.8 & 58.71 \\
Bielik-11B-v2 & 11.2 & 58.14 \\
\textbf{Bielik-11B-v3-Base-20250730} & 11.2 & 55.16 \\
Qwen2.5-7B & 7.0 & 53.35 \\
EuroLLM-9B & 9.2 & 50.03 \\
Qwen-7B & 7.0 & 49.39 \\
SOLAR-10.7B-v1.0 & 10.7 & 47.54 \\
Mistral-Nemo-Base-2407 & 12.2 & 47.28 \\
internlm2-20b & 20.0 & 47.15 \\
\textbf{Bielik-4.5B-v3} & 4.8 & 45.47 \\
Qwen2.5-3B & 3.0 & 44.59 \\
Meta-Llama-3.1-8B & 8.0 & 43.77 \\
Meta-Llama-3-8B & 8.0 & 43.30 \\
Mistral-7B-v0.3 & 7.0 & 38.88 \\
Mistral-7B-v0.2 & 7.0 & 38.81 \\
Qwen1.5-7B & 7.0 & 37.92 \\
Bielik-7B-v0.1 & 7.2 & 34.34 \\
Qra-13b & 13.0 & 33.90 \\
Llama-3.2-3B & 3.0 & 31.89 \\
Qwen2.5-1.5B & 1.5 & 31.83 \\
\textbf{Bielik-1.5B-v3} & 1.6 & 31.48 \\
Qra-7b & 7.0 & 16.60 \\
\bottomrule
\end{tabular}
\caption{Open PL LLM Leaderboard results for base models (5-shot evaluation)}
\label{tab:open-pl-llm-base}
\end{table*}

Among the 11B base models, the normalized aggregate rises from 55.16 for v3.0 to 60.43 for v3.1 (Table~\ref{tab:open-pl-llm-base}).

\begin{table*}[t]
\centering
\small
\begin{tabular}{lrr}
\toprule
\textbf{Model} & \textbf{Parameters (B)} & \textbf{Average} \\
\midrule
Mistral-Large-Instruct-2411 & 123.0 & 69.84 \\
Meta-Llama-3.1-405B-Instruct-FP8 & 405.0 & 69.44 \\
Mistral-Large-Instruct-2407 & 123.0 & 69.11 \\
\textbf{Bielik-11B-v3.2-SFT} & 11.2 & 68.47 \\
\textbf{Bielik-11B-v3.2-Instruct} & 11.2 & 68.39 \\
Qwen2.5-72B-Instruct & 72.7 & 67.92 \\
QwQ-32B-Preview & 32.8 & 67.01 \\
Llama-3.3-70B-Instruct & 70.6 & 66.40 \\
\textbf{Bielik-11B-v3.1-SFT} & 11.2 & 66.40 \\
\textbf{Bielik-11B-v3.0-Instruct} & 11.2 & 65.93 \\
Qwen2-72B-Instruct & 72.7 & 65.87 \\
Bielik-11B-v2.3-Instruct & 11.2 & 65.71 \\
Bielik-11B-v2.2-Instruct & 11.2 & 65.57 \\
Meta-Llama-3.1-70B-Instruct & 70.6 & 65.49 \\
Bielik-11B-v2.1-Instruct & 11.2 & 65.45 \\
Mixtral-8x22B-Instruct-v0.1 & 141.0 & 65.23 \\
Bielik-11B-v2.0-Instruct & 11.2 & 64.98 \\
Meta-Llama-3-70B-Instruct & 70.6 & 64.45 \\
Bielik-11B-v2.6-Instruct & 11.2 & 64.26 \\
Qwen3-32B & 32.8 & 64.24 \\
Llama-4-Scout-17B-16E-Instruct & 109.0 & 64.21 \\
\textbf{Bielik-11B-v3.1-Instruct} & 11.2 & 64.02 \\
Bielik-11B-v2.5-Instruct & 11.2 & 63.95 \\

Mistral-Small-24B-Instruct-2501 & 24.0 & 62.97 \\
phi-4 & 14.7 & 62.57 \\
\underline{Bielik-Minitron-7B-v3.0-Instruct} & \underline{7.35} & \underline{62.46} \\
Qwen3-14B & 14.8 & 62.24 \\
Mistral-Small-Instruct-2409 & 22.2 & 61.41 \\
Qwen2.5-32B-Instruct & 32.8 & 61.21 \\
Qwen2.5-14B-Instruct & 14.8 & 59.91 \\
aya-23-35B & 35.0 & 56.37 \\
\textbf{
Bielik-4.5B-v3.0-Instruct} & 4.8 & 56.13 \\
Qwen3-8B & 8.2 & 55.78 \\
Qwen3-4B & 4.0 & 55.49 \\
Mistral-Nemo-Instruct-2407 & 12.2 & 55.27 \\
Qwen2.5-7B-Instruct & 7.6 & 54.93 \\
Mistral-7B-Instruct-v0.3 & 7.2 & 47.74 \\
Mistral-7B-Instruct-v0.2 & 7.2 & 45.95 \\
Bielik-7B-Instruct-v0.1 & 7.2 & 44.70 \\
Phi-4-mini-instruct & 3.8 & 43.30 \\
\textbf{
Bielik-1.5B-v3.0-Instruct} & 1.6 & 41.36 \\
Qwen2.5-3B-Instruct &	3.1 &	41.23 \\
Qwen3-1.7B & 2.0 & 38.34 \\
Mistral-7B-Instruct-v0.1 &	7.0 &	33.11 \\
Qwen2.5-1.5B-Instruct & 1.5 & 31.89 \\
\bottomrule
\end{tabular}
\caption{Open PL LLM Leaderboard results for instruction-tuned models (5-shot evaluation)}
\label{tab:open-pl-llm-instruct}
\end{table*}

The instruction-tuned results follow a different pattern (Table~\ref{tab:open-pl-llm-instruct}). The final v3.1 model scores 64.02, below both v3.0-Instruct (65.93) and v3.1-SFT (66.40). At v3.2, SFT and Instruct score 68.47 and 68.39. Both exceed the earlier 11B releases on this aggregate, and only 0.08 leaderboard points separate them.

\subsection{Polish EQ-Bench}

Polish EQ-Bench adapts EQ-Bench \citep{paech2024eqbenchemotionalintelligencebenchmark} to Polish. It tests how models interpret the emotions expressed or implied in a scenario.

\begin{table*}[t]
\centering
\small
\begin{tabular}{lrc}
\toprule
\textbf{Model} & \textbf{Parameters (B)} & \textbf{Score} \\
\midrule
Mistral-Large-Instruct-2407$^{\dagger}$ & 123.0 & 78.07 \\
Mistral-Large-Instruct-2411$^{\dagger}$ & 123.0 & 77.29 \\
Meta-Llama-3.1-405B-Instruct-FP8 & 405.0 & 77.23 \\
gpt-4o-2024-08-06 & Unknown & 75.15 \\
gpt-4-turbo-2024-04-09 & Unknown & 74.59 \\
Bielik-11B-v2.6-Instruct & 11.2 & {73.8} \\
Mistral-Small-Instruct-2409 & 22.2 & 72.85 \\
Llama-PLLuM-70B-chat & 70.6 & 72.56 \\
Meta-Llama-3.1-70B-Instruct & 70.6 & 72.53 \\
Bielik-11B-v2.5-Instruct & 11.2 & 72.00 \\
Qwen2-72B-Instruct & 72.7 & 71.23 \\
Meta-Llama-3-70B-Instruct & 70.6 & 71.21 \\
\textbf{Bielik-11B-v3.0-Instruct} & 11.2 & 71.20 \\
gpt-4o-mini-2024-07-18 & Unknown & 71.15 \\
Qwen2.5-32B-Instruct & 32.8 & 71.15 \\
\textbf{Bielik-11B-v3.1-Instruct} & 11.2 & 71.08 \\
\textbf{Bielik-11B-v3.1-SFT} & 11.2 & 70.98 \\
Bielik-11B-v2.3-Instruct & 11.2 & 70.86 \\
\textbf{Bielik-11B-v3.2-Instruct} & 11.2 & 70.84 \\
Llama-3.3-70B-Instruct & 70.6 & 70.73 \\

Llama-PLLuM-70B-instruct & 70.6 & 69.99 \\
\textbf{Bielik-11B-v3.0-SFT} & 11.2 & 69.70 \\

Qwen2.5-14B-Instruct & 14.8 & 69.17 \\
Bielik-11B-v2.2-Instruct & 11.2 & 69.05 \\
Bielik-11B-v2.0-Instruct & 11.2 & 68.24 \\
\textbf{Bielik-11B-v3.2-SFT} & 11.2 & 68.23 \\

\underline{Bielik-Minitron-7B-v3.0-Instruct} & \underline{7.35} & \underline{64.09} \\
glm-4-9b-chat & 9.0 & 61.79 \\
Mistral-Nemo-Instruct-2407 & 12.2 & 61.76 \\
Bielik-11B-v2.1-Instruct & 11.2 & 60.07 \\
EuroLLM-9B-Instruct & 9.2 & 54.10 \\
\textbf{Bielik-4.5B-v3.0-Instruct} & 4.8 & 53.58 \\
PLLuM-12B-chat & 12.2 & 52.26 \\
PLLuM-8x7B-nc-chat$^{\dagger}$ & 46.7 & 47.29 \\
Llama-PLLuM-8B-chat & 8.0 & 46.20 \\

PLLuM-8x7B-chat & 46.7 & 45.22 \\
PLLuM-8x7B-nc-instruct$^{\dagger}$ & 46.7 & 41.75 \\
PLLuM-8x7B-instruct & 46.7 & 39.55 \\
PLLuM-12B-instruct & 12.2 & 36.21 \\
Qwen2.5-3B-Instruct & 3.1 & 35.87 \\
PLLuM-12B-nc-chat$^{\dagger}$ & 12.2 & 35.41 \\
Llama-PLLuM-8B-instruct & 8.0 & 31.59 \\

\textbf{Bielik-1.5B-v3.0-Instruct} & 1.6 & 13.88 \\
PLLuM-12B-nc-instruct$^{\dagger}$ & 12.2 & 13.11 \\
\bottomrule
\multicolumn{3}{l}{$^{\dagger}$Models with a non-commercial license.} \\
\end{tabular}
\caption{Polish EQ-Bench results for various models.}
\label{tab:pl-eq-bench}
\end{table*}

The three final Instruct releases span only 0.36 points on Polish EQ-Bench, from 71.20 for v3.0 through 71.08 for v3.1 to 70.84 for v3.2 (Table~\ref{tab:pl-eq-bench}). The larger difference within v3.2 is between SFT (68.23) and Instruct (70.84). The parser scored 170 of 171 questions for SFT and all 171 for Instruct.

\subsection{Complex Polish Text Understanding Benchmark (CPTUB)}

CPTUB \citep{cptub-leaderboard} evaluates two aspects of Polish text understanding. One examines what a speaker implies, the other tests how a model handles questions with ambiguous or inconsistent premises.

\begin{itemize}
    \item \textbf{Implicatures}: Evaluates a model's ability to interpret implied meanings, including sarcasm, idiomatic expressions, and phraseological compounds. This component tests sensitivity to nuanced, context-dependent inferences through three subtasks:
    \begin{itemize}
        \item \textbf{Sentiment}: Correctly identifying the emotional tone beyond literal expressions
        \item \textbf{Language understanding}: Interpreting the underlying intentions of text authors
        \item \textbf{Phraseology}: Recognizing and explaining fixed or semi-fixed expressions whose meanings cannot be inferred from their individual components
    \end{itemize}
    \item \textbf{Tricky Questions}: Assesses a model's capability to address challenging questions characterized by logical puzzles, semantic ambiguity, logical inconsistencies, absurdity and humor. This component specifically targets the model's reasoning skills and ability to avoid hallucinations when faced with ambiguous or nonsensical queries.
\end{itemize}

\begin{landscape}
\begin{table*}[t]
\centering
\small
\begin{tabular}{lrcccccc}
\toprule
\textbf{Model} & \textbf{Params (B)} & \textbf{Overall} & \textbf{Implicatures} & \textbf{Senti-} & \textbf{Language} & \textbf{Phrase-} & \textbf{Tricky} \\
& & \textbf{Average} & \textbf{Average} & \textbf{ment} & \textbf{Understanding} & \textbf{ology} & \textbf{Questions} \\
\midrule
DeepSeek-R1 & 685.0 & 4.14 & 4.14 & 4.49 & 4.35 & 3.60 & 4.12 \\
Mistral-Large-Instruct-2411$^{\dagger}$ & 123.0 & 4.00 & 4.10 & 4.33 & 3.98 & 3.99 & 3.72 \\
Qwen2.5-72B-Instruct & 72.7 & 3.95 & 3.99 & 4.08 & 3.97 & 3.93 & 3.81 \\
Mistral-Large-Instruct-2407$^{\dagger}$ & 123.0 & 3.93 & 4.03 & 4.23 & 4.00 & 3.86 & 3.65 \\
Llama-4-Maverick-17B-128E-Instruct-FP8 & 402.0 & 3.93 & 3.99 & 4.39 & 4.11 & 3.48 & 3.76 \\
\textbf{Bielik-11B-v3.1-Instruct (Reasoning)} & \textbf{11.2} & \textbf{3.87} & \textbf{3.99} & \textbf{4.07} & \textbf{3.94} & \textbf{3.95} & \textbf{3.51} \\
\textbf{Bielik-11B-v3.2-Instruct} & 11.2 & 3.83 & 3.92 & 3.91 & 3.84 & 4.01 & 3.56 \\
gemma-3-27b-it & 27.4 & 3.81 & 3.90 & 3.88 & 3.79 & 4.03 & 3.53 \\
\textbf{Bielik-11B-v3.2-SFT} & 11.2 & 3.81 & 3.90 & 4.04 & 3.90 & 3.77 & 3.53 \\
Meta-Llama-3-70B-Instruct & 70.6 & 3.78 & 3.81 & 4.13 & 3.82 & 3.47 & 3.71 \\
Qwen2.5-32B-Instruct & 32.8 & 3.75 & 3.80 & 3.81 & 3.57 & 4.04 & 3.59 \\
Llama-4-Scout-17B-16E-Instruct-FP8 & 109.0 & 3.75 & 3.94 & 4.10 & 3.81 & 3.90 & 3.19 \\
\textbf{Bielik-11B-v3.1-Instruct} & \textbf{11.2} & \textbf{3.73} & \textbf{4.04} & \textbf{4.07} & \textbf{4.04} & \textbf{4.01} & \textbf{2.82} \\
\textbf{Bielik-11B-v3.0-Instruct} & \textbf{11.2} & \textbf{3.73} & \textbf{3.92} & \textbf{3.88} & \textbf{3.91} & \textbf{3.96} & \textbf{3.19} \\

Bielik-11B-v2.6-Instruct & 11.2 & 3.64 & 3.82 & 4.10 & 3.94 & 3.41 & 3.10 \\
\textbf{Bielik-11B-v3.1-SFT} & \textbf{11.2} & \textbf{3.64} & \textbf{3.93} & \textbf{4.15} & \textbf{3.93} & \textbf{3.73} & \textbf{2.75} \\
Bielik-11B-v2.3-Instruct & 11.2 & 3.63 & 3.77 & 3.97 & 3.79 & 3.55 & 3.22 \\
Bielik-11B-v2.1-Instruct$^{\ddagger}$ & 11.2 & 3.61 & 3.66 & 3.96 & 3.92 & 3.47 & 3.47 \\

Mixtral-8x22B-Instruct-v0.1 & 141.0 & 3.56 & 3.67 & 3.78 & 3.68 & 3.55 & 3.24 \\
Qwen2.5-14B-Instruct & 14.8 & 3.55 & 3.62 & 3.91 & 3.57 & 3.37 & 3.34 \\
Llama-PLLuM-70B-chat & 70.6 & 3.53 & 3.63 & 3.94 & 3.61 & 3.35 & 3.21 \\
Bielik-11B-v2.5-Instruct & 11.2 & 3.48 & 3.67 & 4.01 & 3.86 & 3.13 & 2.91 \\
Bielik-11B-v2.2-Instruct & 11.2 & 3.46 & 3.57 & 3.72 & 3.73 & 3.25 & 3.12 \\
\underline{Bielik-Minitron-7B-v3.0-Instruct} & \underline{7.35} & \underline{3.38} & \underline{3.59} & \underline{3.72} & \underline{3.83} & \underline{3.23} & \underline{2.74} \\
\textbf{Bielik-4.5B-v3.0-Instruct} & \textbf{4.8} & \textbf{3.38} & \textbf{3.68} & \textbf{3.76} & \textbf{3.61} & \textbf{3.67} & \textbf{2.46} \\
Llama-PLLuM-70B-instruct & 70.6 & 3.33 & 3.56 & 3.78 & 3.63 & 3.26 & 2.63 \\
phi-4 & 14.7 & 3.30 & 3.50 & 3.72 & 3.54 & 3.24 & 2.72 \\

\bottomrule
\multicolumn{8}{l}{$^{\dagger}$Models with a non-commercial license. Bielik-11B-v3.1-Instruct (Reasoning) enables chain-of-thought decoding at inference.} \\
\end{tabular}
\caption{Complex Polish Text Understanding Benchmark (CPTUB) results (first part) across different evaluation categories. $\ddagger$ Historical aggregates are retained as reported but do not reproduce from the displayed category means.}
\label{tab:cptub}
\end{table*}
\end{landscape}

\begin{landscape}
\begin{table*}[t]
\centering
\small
\begin{tabular}{lrcccccc}
\toprule
\textbf{Model} & \textbf{Params (B)} & \textbf{Overall} & \textbf{Implicatures} & \textbf{Senti-} & \textbf{Language} & \textbf{Phrase-} & \textbf{Tricky} \\
& & \textbf{Average} & \textbf{Average} & \textbf{ment} & \textbf{Understanding} & \textbf{ology} & \textbf{Questions} \\
\midrule

Bielik-11B-v2.0-Instruct & 11.2 & 3.26 & 3.61 & 3.97 & 3.75 & 3.13 & 2.20 \\
PLLuM-12B-nc-chat$^{\dagger}$ & 12.2 & 3.15 & 3.33 & 3.22 & 3.23 & 3.54 & 2.62 \\
PLLuM-12B-chat & 12.2 & 3.14 & 3.32 & 3.32 & 3.21 & 3.43 & 2.59 \\
PLLuM-8x7B-nc-instruct$^{\dagger}$ & 46.7 & 3.11 & 3.56 & 3.88 & 3.59 & 3.22 & 1.76 \\
PLLuM-12B-instruct & 12.2 & 3.09 & 3.49 & 3.71 & 3.17 & 3.59 & 1.90 \\
Qwen2.5-7B-Instruct & 7.62 & 3.07 & 3.23 & 3.56 & 3.03 & 3.10 & 2.58 \\
PLLuM-8x7B-nc-chat$^{\dagger}$ & 46.7 & 3.03 & 3.44 & 3.76 & 3.48 & 3.08 & 1.80 \\
Meta-Llama-3.1-8B-Instruct & 8.0 & 3.01 & 3.31 & 3.97 & 3.38 & 2.58 & 2.11 \\
PLLuM-8x7B-instruct & 46.7 & 3.01 & 3.51 & 3.59 & 3.47 & 3.46 & 1.51 \\
PLLuM-8x7B-chat & 46.7 & 3.01 & 3.41 & 3.44 & 3.45 & 3.35 & 1.78 \\
Meta-Llama-3-8B-Instruct & 8.0 & 3.00 & 3.17 & 3.33 & 3.15 & 3.04 & 2.48 \\
Llama-PLLuM-8B-chat & 8.0 & 2.92 & 3.14 & 3.13 & 2.93 & 3.36 & 2.25 \\
Bielik-7B-Instruct-v0.1 & 7.2 & 2.88 & 3.13 & 3.59 & 3.48 & 2.32 & 2.16 \\
Llama-PLLuM-8B-instruct & 8.0 & 2.82 & 3.20 & 3.24 & 2.90 & 3.46 & 1.66 \\
gemma-2-2b-it & 2.6 & 2.65 & 2.80 & 3.40 & 2.90 & 2.10 & 2.21 \\
Qwen2.5-3B-Instruct & 3.1 & 2.50 & 2.73 & 2.95 & 2.46 & 2.80 & 1.81 \\
\textbf{Bielik-1.5B-v3.0-Instruct} & \textbf{1.6} & \textbf{2.36} & \textbf{2.75} & \textbf{3.53} & \textbf{2.33} & \textbf{2.38} & \textbf{1.22} \\
Phi-4-mini-instruct & 3.8 & 2.17 & 2.46 & 2.69 & 2.43 & 2.25 & 1.30 \\
Llama-3.2-3B-Instruct & 3.2 & 2.00 & 2.26 & 2.76 & 2.30 & 1.72 & 1.22 \\
EuroLLM-1.7B-Instruct & 1.7 & 1.76 & 2.10 & 2.24 & 1.79 & 2.26 & 0.76 \\
Qwen2.5-1.5B-Instruct & 1.5 & 1.76 & 2.12 & 2.79 & 1.35 & 2.23 & 0.66 \\

\bottomrule
\multicolumn{8}{l}{$^{\dagger}$Models with a non-commercial license.} \\
\end{tabular}
\caption{Complex Polish Text Understanding Benchmark (CPTUB) results (second part) across different evaluation categories}
\label{tab:cptub2}
\end{table*}
\end{landscape}

For the v3.2 entries, we aggregate the category means supplied by the authors: the overall score assigns equal weight to sentiment, language understanding, phraseology, and tricky questions, and implicatures averages the first three categories. Historical aggregates in Tables~\ref{tab:cptub} and~\ref{tab:cptub2} are retained as reported. The v2.1 entry marked $\ddagger$ has aggregates that do not reproduce from its displayed category scores.

The v3.0- and v3.1-Instruct entries both score 3.73 overall. From v3.0 to v3.1, implicatures rise from 3.92 to 4.04 while tricky questions fall from 3.19 to 2.82. The separately reported v3.1 reasoning configuration scores 3.87 overall, with 3.51 on tricky questions and 3.99 on implicatures. At v3.2, SFT and Instruct score 3.81 and 3.83 overall. Their clearest difference is in phraseology (3.77 and 4.01), while SFT scores higher on sentiment and language understanding. The v3.2-Instruct tricky-question score of 3.56 exceeds both v3.1 entries.

\subsection{Polish Medical Leaderboard}

The Polish Medical Leaderboard uses questions from the 2018--2022 Polish Board Certification Examinations (Pa\'{n}stwowy Egzamin Specjalizacyjny, PES) \citep{pokrywka2024gpt4passes}. The v3.2 evaluation uses five examples per prompt and no chat template. We average exact-match accuracy across 57 specialties, giving each specialty equal weight.

\begingroup
\setlength{\intextsep}{8pt}

\begin{table}[H]
\centering
\small
\setlength{\tabcolsep}{6pt}
\setlength{\abovecaptionskip}{0pt}
\setlength{\belowcaptionskip}{0pt}
\renewcommand{\arraystretch}{0.95}

\begin{tabular}{lrc}
\toprule
\textbf{Model} & \textbf{Parameters (B)} & \textbf{Average (\%)} \\
\midrule
Meta-Llama-3.1-405B-Instruct-FP8 & 405.0 & 69.20 \\
Mistral-Large-Instruct-2407$^{\dagger}$ & 123.0 & 64.28 \\
Qwen2.5-72B-Instruct & 72.7 & 63.89 \\
Meta-Llama-3.1-70B-Instruct & 70.6 & 61.75 \\
Qwen2-72B-Instruct & 72.7 & 61.35 \\
Meta-Llama-3-70B-Instruct & 70.6 & 57.51 \\
Qwen2.5-32B & 32.8 & 55.69 \\
Qwen2.5-32B-Instruct & 32.8 & 54.52 \\
\textbf{Bielik-11B-v3.2-Instruct} & 11.2 & 52.18 \\
\textbf{Bielik-11B-v3.2-SFT} & 11.2 & 52.02 \\
Bielik-11B-v3.0-Instruct & 11.2 & 50.21 \\
Bielik-11B-v3.0-SFT & 11.2 & 49.94 \\
Qwen2.5-14B-Instruct & 14.8 & 49.60 \\
\textbf{Bielik-11B-v3.1-SFT} & 11.2 & 48.57 \\

\textbf{Bielik-11B-v3.1-Instruct} & 11.2 & 48.47 \\
Bielik-11B-v3-Base-20250730 & 11.2 & 45.86 \\
Bielik-11B-v2.6-Instruct & 11.2 & 44.88 \\
Bielik-11B-v2.5-Instruct & 11.2 & 44.59 \\
GLM-4-9b-chat & 9.0 & 44.54 \\
\underline{Bielik-Minitron-7B-v3.0-Instruct} & \underline{7.35} & \underline{44.36} \\
Mistral-Small-Instruct-2409 & 22.2 & 43.60 \\
Bielik-4.5B-v3.0-Instruct & 4.8 & 43.55 \\
Bielik-11B-v2.3-Instruct & 11.2 & 43.26 \\
Bielik-11B-v2.1-Instruct & 11.2 & 43.16 \\
Bielik-11B-v2.2-Instruct & 11.2 & 43.05 \\
Qwen2.5-7B-Instruct & 7.6 & 42.69 \\
\textbf{Bielik-11B-v3.1-Base} & 11.2 & 42.57 \\
Bielik-11B-v2.0-Instruct & 11.2 & 41.53 \\
Meta-Llama-3.1-8B-Instruct & 8.0 & 40.60 \\
Mistral-Nemo-Instruct-2407 & 12.2 & 40.36 \\
Bielik-11B-v2 & 11.2 & 39.98 \\
Qwen2.5-3B-Instruct & 3.0 & 37.72 \\
Bielik-1.5B-v3.0-Instruct & 1.6 & 34.63 \\
Qwen2.5-1.5B-Instruct & 1.5 & 32.64 \\
Mistral-7B-Instruct-v0.3 & 7.0 & 31.24 \\
\bottomrule
\multicolumn{3}{l}{$^{\dagger}$Models with a non-commercial license.} \\
\end{tabular}

\par\vspace{6pt}

\caption{Polish Medical Leaderboard results (5-shot setting)
showing model performance on Polish Board Certification
Examinations. Average is the unweighted mean of exact-match
accuracy across 57 medical specialties.}
\label{tab:medical-leaderboard}
\end{table}
\endgroup

Accuracy across specialties falls from 50.21\% for v3.0-Instruct to 48.47\% for v3.1-Instruct, then rises to 52.18\% for v3.2-Instruct (Table~\ref{tab:medical-leaderboard}). The corresponding v3.2-SFT score is 52.02\%. Weighting each question equally gives slightly different v3.2 accuracies of 52.06\% for SFT and 52.32\% for Instruct.

\subsection{Polish Linguistic and Cultural Competency Benchmark (PLCC)}

PLCC \citep{dadas2025evaluatingpolishlinguisticcultural} tests Polish linguistic and cultural knowledge with 600 questions divided equally among six categories covering history, geography, culture and tradition, art and entertainment, grammar, and vocabulary. Questions cover both widely known material and regional knowledge.
\begingroup
\footnotesize
\setlength{\LTcapwidth}{\linewidth}
\setlength{\LTpre}{8pt}
\setlength{\LTpost}{8pt}
\renewcommand{\arraystretch}{0.95}

\begin{longtable}{lrc}

\toprule
\textbf{Model} & \textbf{Parameters (B)} & \textbf{Average Score (\%)} \\
\midrule
\endfirsthead

\multicolumn{3}{l}{\small Table~\ref{tab:plcc-scores} continued}\\
\toprule
\textbf{Model} & \textbf{Parameters (B)} & \textbf{Average Score (\%)} \\
\midrule
\endhead

\midrule
\multicolumn{3}{r}{Continued on next page}\\
\endfoot

\bottomrule
\addlinespace[6pt]
\caption{Polish Linguistic and Cultural Competency Benchmark (PLCC)
results for Bielik releases and selected external baselines,
including contemporary API models. Scores are equal-weight means
of the six published category accuracies; reported evaluation
settings differ between entries.}
\label{tab:plcc-scores}\\
\addlinespace[3pt]
\multicolumn{3}{l}{$^{\dagger}$Models with a non-commercial license.}\\
\endlastfoot

Gemini-4-Carbon & Unknown & 98.33 \\
GPT-6.2-Astra & Unknown & 96.50 \\
Gemini-2.5-Pro-Exp-03-25 & Unknown & 89.50 \\
Claude-Sonnet-5.5 & Unknown & 85.00 \\
Kimi-K3.1-Pro & 2800.0 & 82.83 \\
Claude-Sonnet-4.6 & Unknown & 77.67 \\
Kimi-K2.6 & 1100.0 & 77.50 \\
\textbf{Bielik-11B-v3.2-Instruct (high)} & \textbf{11.2} & \textbf{77.00} \\
DeepSeek-R1 & 685.0 & 76.00 \\
\textbf{Bielik-11B-v3.2-Instruct (medium)} & \textbf{11.2} & \textbf{75.50} \\
\textbf{Bielik-11B-v3.2-Instruct (low)} & \textbf{11.2} & \textbf{74.50} \\
\textbf{Bielik-11B-v3.1-Instruct (low)} & \textbf{11.2} & \textbf{72.00} \\
\textbf{Bielik-11B-v3.0-Instruct} & \textbf{11.2} & \textbf{71.83} \\
DeepSeek-v3-0324 & 685.0 & 71.00 \\
\textbf{Bielik-11B-v3.1-Instruct (medium)} & \textbf{11.2} & \textbf{70.83} \\
\textbf{Bielik-11B-v3.1-Instruct (high)} & \textbf{11.2} & \textbf{70.50} \\
DeepSeek-v3 & 685.0 & 69.17 \\
PLLuM-8x7B-nc-chat$^{\dagger}$ & 46.7 & 68.17 \\
\textbf{Bielik-11B-v3.2-Instruct (none)} & \textbf{11.2} & \textbf{68.00} \\
\textbf{Bielik-11B-v3.1-Instruct (none)} & \textbf{11.2} & \textbf{67.33} \\
Bielik-11B-v2.6-Instruct & 11.2 & 65.50 \\

GPT-4.1-mini-2025-04-14 & Unknown & 62.17 \\

PLLuM-12B-nc-chat$^{\dagger}$ & 12.2 & 59.50 \\
Llama-PLLuM-70B-chat & 70.6 & 58.50 \\
Llama-4-Maverick & 402.0 & 58.17 \\

Mistral-Large-2407$^{\dagger}$ & 123.0 & 54.17 \\

Bielik-Minitron-7B-v3.0-Instruct & 7.35 & 53.00 \\

Qwen-Max & Unknown & 50.83 \\

Llama-3.3-70B & 70.6 & 48.83 \\

Gemma-3-27B & 27.4 & 47.33 \\

Mistral-Small-3.1-24B-2503 & 24.0 & 43.33 \\

\textbf{Bielik-4.5B-v3.0-Instruct} & \textbf{4.8} & \textbf{42.33} \\
Llama-4-Scout & 109.0 & 41.50 \\
EuroLLM-9B & 9.0 & 41.00 \\
Qwen-2.5-72B & 72.7 & 39.17 \\

Qwen3-32B & 32.8 & 37.67 \\

\textbf{Bielik-1.5B-v3.0-Instruct} & \textbf{1.6} & \textbf{27.50} \\

Mistral-7B-v0.3 & 7.2 & 21.83 \\

\end{longtable}
\endgroup

Table~\ref{tab:plcc-scores} includes four published reasoning configurations for each of v3.1-Instruct and v3.2-Instruct. Each score is the unweighted mean accuracy across the six categories. For v3.1-Instruct, accuracy is 67.33\% at \texttt{none}, 72.00\% at \texttt{low}, 70.83\% at \texttt{medium}, and 70.50\% at \texttt{high}. For v3.1, the best observed score occurs at \texttt{low}. The reported settings are insufficient to isolate the effect of reasoning effort. We retain the leaderboard's label \texttt{high}, whose correspondence to \texttt{max} in other experiments is unknown.
The published v3.2-Instruct entries score 68.00\% at \texttt{none}, 74.50\% at \texttt{low}, 75.50\% at \texttt{medium}, and 77.00\% at \texttt{high}. Relative to the corresponding v3.1 entries, the differences are $+0.67$, $+2.50$, $+4.67$ and $+6.50$ percentage points.
A separate leaderboard entry gives 70.67\% for v3.0-Instruct, whereas its historical table entry is 71.83\%. The difference remains unresolved, so the relative ordering of the historical and imported entries is uncertain.

\subsection{Open LLM Leaderboard}

We report the six-task Open LLM Leaderboard v1 suite \citep{open-llm-leaderboard-v1}: ARC-Challenge, HellaSwag, TruthfulQA MC2, MMLU, Winogrande, and GSM8K. This historical suite should be distinguished from later leaderboard versions.

\begin{table}[!htbp]
\centering
\small
\setlength{\tabcolsep}{3.5pt}
\renewcommand{\arraystretch}{0.95}
\setlength{\abovecaptionskip}{0pt}
\setlength{\belowcaptionskip}{0pt}

\begin{adjustbox}{max width=\linewidth}
\begin{tabular}{@{}lrrrrrrr@{}}
\toprule
\textbf{Model} & \textbf{AVG} & \textbf{ARC-C} & \textbf{HellaSwag} & \shortstack{\textbf{TruthfulQA}\\\textbf{MC2}} & \textbf{MMLU} & \textbf{Winogrande} & \textbf{GSM8K} \\
\midrule
\textbf{Bielik-11B-v3} & \textbf{68.45} & \textbf{61.43} & \textbf{81.38} & \textbf{47.65} & \textbf{67.55} & \textbf{78.53} & \textbf{74.15} \\
\textbf{Bielik-11B-v3.1} & \textbf{68.04} & \textbf{60.58} & \textbf{80.47} & \textbf{48.66} & \textbf{68.37} & \textbf{78.69} & \textbf{71.49} \\
Qwen1.5-14B & 66.70 & 56.57 & 81.08 & 52.06 & 69.36 & 73.48 & 67.63 \\
Bielik-11B-v2 & 65.87 & 60.58 & 79.84 & 46.13 & 63.06 & 77.82 & 67.78 \\
Qwen-14B & 65.86 & 58.28 & 83.99 & 49.43 & 67.70 & 76.80 & 58.98 \\
Meta-Llama-3-8B & 62.62 & 60.24 & 82.23 & 42.93 & 66.70 & 78.45 & 45.19 \\
\textbf{Bielik-4.5B-v3} & \textbf{61.02} & \textbf{51.19} & \textbf{73.01} & \textbf{45.63} & \textbf{61.32} & \textbf{71.35} & \textbf{63.61} \\
Mistral-7B-v0.1 & 60.97 & 59.98 & 83.31 & 42.15 & 64.16 & 78.37 & 37.83 \\
Mistral-7B-v0.2 & 60.37 & 60.84 & 83.08 & 41.76 & 63.62 & 78.22 & 34.72 \\
\textbf{Bielik-1.5B-v3} & \textbf{53.64} & \textbf{46.93} & \textbf{64.28} & \textbf{42.47} & \textbf{55.13} & \textbf{63.38} & \textbf{49.66} \\
Bielik-7B-v0.1 & 49.98 & 45.22 & 67.92 & 47.16 & 43.20 & 66.85 & 29.49 \\
\bottomrule
\end{tabular}
\end{adjustbox}

\par\vspace{6pt}
\caption{Open LLM Leaderboard results for base models}
\label{tab:open-llm-base}

\par\vspace{12pt}

\begin{adjustbox}{max width=\linewidth}
\begin{tabular}{@{}lrrrrrrr@{}}
\toprule
\textbf{Model} & \textbf{AVG} & \textbf{ARC-C} & \textbf{HellaSwag} & \shortstack{\textbf{TruthfulQA}\\\textbf{MC2}} & \textbf{MMLU} & \textbf{Winogrande} & \textbf{GSM8K} \\
\midrule
SOLAR-10.7B-Instruct-v1.0 & 74.20 & 71.08 & 88.16 & 71.43 & 66.21 & 83.58 & 64.75 \\
Phi-3-medium-4k-instruct & 73.45 & 67.32 & 85.76 & 57.71 & 77.83 & 72.69 & 79.38 \\
\textbf{Bielik-11B-v3.0-Instruct} & \textbf{72.45} & \textbf{64.59} & \textbf{81.96} & \textbf{54.25} & \textbf{71.11} & \textbf{77.19} & \textbf{85.60} \\
\textbf{Bielik-11B-v3.0-SFT} & \textbf{71.69} & \textbf{63.48} & \textbf{81.96} & \textbf{53.39} & \textbf{71.26} & \textbf{77.58} & \textbf{82.49} \\

\textbf{Bielik-11B-v3.2-SFT} & 71.32 & 64.16 & 80.25 & 54.26 & 69.85 & 76.09 & 83.32 \\
\textbf{Bielik-11B-v3.1-SFT} & \textbf{69.98} & \textbf{64.85} & \textbf{79.69} & \textbf{54.60} & \textbf{67.85} & \textbf{75.30} & \textbf{77.63} \\
Bielik-11B-v2.2-Instruct & 69.86 & 59.90 & 80.16 & 58.34 & 64.34 & 75.30 & 81.12 \\
Bielik-11B-v2.3-Instruct & 69.82 & 59.30 & 80.11 & 57.42 & 64.57 & 76.24 & 81.27 \\
Bielik-11B-v2.1-Instruct & 69.82 & 59.56 & 80.20 & 59.35 & 64.18 & 75.06 & 80.59 \\
openchat-3.5-0106-gemma & 69.42 & 64.68 & 81.08 & 54.93 & 64.69 & 78.30 & 72.86 \\
Bielik-11B-v2.0-Instruct & 68.04 & 58.62 & 78.65 & 54.65 & 63.71 & 76.32 & 76.27 \\
Meta-Llama-3-8B-Instruct & 66.87 & 60.75 & 78.55 & 51.65 & 67.07 & 74.51 & 68.69 \\
Mistral-7B-Instruct-v0.2 & 65.71 & 63.14 & 84.88 & 68.26 & 60.78 & 77.19 & 40.03 \\
\textbf{Bielik-4.5B-v3-Instruct} & \textbf{64.89} & \textbf{56.06} & \textbf{73.90} & \textbf{50.79} & \textbf{63.66} & \textbf{71.19} & \textbf{73.69} \\
gemma-7b & 64.29 & 61.09 & 82.47 & 44.91 & 66.03 & 78.45 & 52.77 \\
Qwen1.5-32B-Chat & 62.95 & 66.04 & 85.49 & 66.95 & 74.99 & 77.19 & 7.05 \\
Qwen1.5-14B-Chat & 62.27 & 58.70 & 82.27 & 60.36 & 68.57 & 73.09 & 30.63 \\
\textbf{Bielik-1.5B-v3-Instruct} & \textbf{56.45} & \textbf{48.38} & \textbf{65.03} & \textbf{42.47} & \textbf{54.59} & \textbf{65.35} & \textbf{62.85} \\
Qwen1.5-7B-Chat & 55.15 & 55.89 & 78.56 & 53.54 & 61.65 & 67.72 & 13.57 \\
Mistral-7B-Instruct-v0.1 & 54.96 & 54.52 & 75.63 & 56.28 & 55.38 & 73.72 & 14.25 \\
Bielik-7B-Instruct-v0.1 & 51.26 & 47.53 & 68.91 & 46.18 & 49.47 & 65.51 & 29.95 \\

\bottomrule
\end{tabular}
\end{adjustbox}

\par\vspace{6pt}
\caption{Open LLM Leaderboard results for selected instruction-tuned models}
\label{tab:open-llm-instruct}
\end{table}

The v3.0 and v3.1 base models average 68.45 and 68.04 on the historical six-task suite. Among SFT models the mean falls from 71.69 to 69.98, with the largest decline on GSM8K (82.49 to 77.63). The v3.2-SFT model averages 71.32 across the six tasks. The table has no final v3.1-Instruct or v3.2-Instruct result, which limits the release comparison here to the available stages.

\subsection{INCLUDE-base-44}

INCLUDE \citep{romanou2024include} is a multilingual multiple-choice exam benchmark. Table~\ref{tab:include-base-44} reports macro-averaged accuracy on the European, Bielik~3.1, and all-task subsets, plus Polish-specific scores. For the documented v3.2 runs, these subsets contain 20, 35, and 44 configurations, evaluated with raw multiple-choice prompts without a chat template and equal weight per configuration. The Bielik~3.1 column denotes a fixed evaluation subset, not a count of pre-training languages.

\begin{table*}[t]
\centering
\small
\begin{tabular}{lrrrrr}
\toprule
\textbf{Model} & \textbf{Params (B)} & \textbf{European} & \textbf{Bielik 3.2} & \textbf{All langs} & \textbf{Polish} \\
\midrule
Qwen3.6-35B-A3B & 35 & \textbf{71.7} & \textbf{70.5} & \textbf{67.6} & 66.6 \\
Qwen3.5-9B & 9 & 68.9 & 67.1 & 63.8 & 67.7 \\

\textbf{Bielik-11B-v3.2-Instruct} & 11 & \underline{66.3} & \underline{62.5} & \underline{56.9} & \textbf{\underline{72.7}} \\
\textbf{Bielik-11B-v3.2-SFT} & 11 & 65.7 & 61.6 & 55.9 & 70.9 \\
Bielik-11B-v3.0-Instruct & 11 & 64.9 & 55.7 & 50.8 & 65.5 \\
Bielik-11B-v3.0-SFT & 11 & 64.9 & 55.4 & 50.5 & 72.6 \\
\textbf{Bielik-11B-v3.1-SFT} & 11 & 64.6 & 61.5 & 56.0 & 66.1 \\
\textbf{Bielik-11B-v3.1-Instruct} & 11 & 63.9 & 61.0 & 55.7 & 66.5 \\

Bielik-11B-v3 & 11 & 62.7 & 53.6 & 49.6 & 67.0 \\
Qwen2.5-14B-Instruct & 14 & 62.8 & 61.6 & 58.7 & 69.0 \\
Qwen2.5-14B & 14 & 61.1 & 60.4 & 57.9 & 67.6 \\
EuroLLM-22B-Instruct & 22 & 61.3 & 56.0 & 52.4 & 61.9 \\
\textbf{Bielik-11B-v3.1} & 11 & 61.0 & 57.8 & 52.4 & 65.3 \\
EuroLLM-9B-Instruct & 9 & 58.0 & 53.0 & 49.0 & 48.6 \\
Bielik-Minitron-7B-v3.0-Instruct & 7.35 & 57.9 & 49.2 & 44.8 & 62.9 \\
Nemotron-3.5-Lightning-30B-A3B & 30 & 57.9 & 57.0 & 54.5 & 67.3 \\
Apertus-8B-Instruct-2509 & 8 & 56.9 & 55.7 & 53.6 & 48.4 \\
Llama-3.1-8B-Instruct & 8 & 54.6 & 53.2 & 50.9 & 48.1 \\
Mistral-Nemo-Instruct-2407 & 12 & 54.2 & 52.9 & 51.0 & 43.3 \\
EuroLLM-9B-Instruct (v1) & 9 & 53.9 & 49.8 & 46.3 & 45.6 \\
Ministral-8B-Instruct-2410 & 8 & 52.0 & 50.9 & 48.6 & 36.6 \\
PLLuM-12B-chat & 12 & 50.0 & 48.4 & 46.0 & 52.5 \\
EuroLLM-9B & 9 & 48.9 & 45.2 & 42.5 & 49.5 \\
salamandra-7b-instruct & 7 & 48.4 & 43.2 & 41.1 & 49.5 \\
EuroLLM-9B-2512 & 9 & 47.4 & 44.1 & 41.8 & 43.9 \\
Domyn-Small-v1.0 & 1.5 & 45.8 & 45.0 & 43.0 & 36.2 \\
Mistral-7B-Instruct-v0.3 & 7 & 45.7 & 43.2 & 41.7 & 43.3 \\
Teuken-7B-instruct & 7 & 41.6 & 38.4 & 37.0 & 26.4 \\

\bottomrule
\end{tabular}
\caption{INCLUDE-base-44 results: macro-averaged accuracy on European, Bielik~3.2-language, and all-language subsets, plus Polish-specific scores. Underlining marks the best displayed Bielik value.}
\label{tab:include-base-44}
\end{table*}

Across all 44 languages, Instruct accuracy rises from 50.8\% for v3.0 to 55.7\% for v3.1 and 56.9\% for v3.2 (Table~\ref{tab:include-base-44}). The European subset initially moves in the opposite direction, from 64.9\% to 63.9\%, before reaching 66.3\% at v3.2. The largest v3.1-to-v3.2 difference among the reported columns is in the case of Polish, from 66.5\% to 72.7\%. The v3.2-Instruct entry also exceeds v3.2-SFT on each of the three multilingual aggregates and on Polish.

\subsection{Belebele Reading Comprehension}

Belebele \citep{bandarkar-etal-2024-belebele} measures multilingual reading comprehension. Table~\ref{tab:belebele} reports macro-averaged accuracy on European, Bielik~3.1, and all-task subsets. The documented v3.2 runs use 29, 49, and 122 language--script configurations, respectively, with raw multiple-choice prompts, no chat template, and equal weight per configuration.

\begin{table*}[t]
\centering
\small
\begin{tabular}{lrrrr}
\toprule
\textbf{Model} & \textbf{Params (B)} & \textbf{European} & \textbf{Bielik 3.2} & \textbf{All langs} \\
\midrule
Qwen3.5-9B & 9 & \textbf{86.72} & \textbf{83.76} & 67.71 \\
\textbf{Bielik-11B-v3.2-Instruct} & 11 & \underline{86.31} & \underline{81.69} & \underline{55.11} \\
Qwen2.5-14B-Instruct & 14 & 85.90 & 82.33 & 64.61 \\
\textbf{Bielik-11B-v3.2-SFT} & 11 & 85.39 & 80.69 & 54.01 \\

\textbf{Bielik-11B-v3.1-Instruct} & 11 & 84.65 & 80.06 & 53.35 \\

\textbf{Bielik-11B-v3.1-SFT} & 11 & 83.42 & 78.80 & 52.93 \\
Bielik-11B-v3.0-SFT & 11 & 83.16 & 72.41 & 49.52 \\
Bielik-11B-v3.0-Instruct & 11 & 83.01 & 72.47 & 50.17 \\
Qwen3.6-35B-A3B & 35 & 82.88 & 82.14 & \textbf{71.53} \\
Qwen2.5-14B & 14 & 81.78 & 78.55 & 61.54 \\
Nemotron-3.5-Lightning-30B-A3B & 30 & 78.94 & 74.84 & 54.11 \\
Mistral-Nemo-Instruct-2407 & 12 & 78.76 & 75.03 & 55.49 \\
Llama-3.1-8B-Instruct & 8 & 78.44 & 75.15 & 57.99 \\
Bielik-Minitron-7B-v3.0-Instruct & 7.35 & 78.03 & 66.84 & 46.72 \\
Ministral-8B-Instruct-2410 & 8 & 76.85 & 72.74 & 53.30 \\
EuroLLM-22B-Instruct & 22 & 76.21 & 68.75 & 49.02 \\
EuroLLM-9B-Instruct & 9 & 73.08 & 66.17 & 47.88 \\
\textbf{Bielik-11B-v3.1} & 11 & 72.36 & 67.65 & 42.12 \\
Apertus-8B-Instruct-2509 & 8 & 71.48 & 68.55 & 54.30 \\
Domyn-Small-v1.0 & 1.5 & 71.00 & 65.91 & 47.98 \\
EuroLLM-9B-Instruct (v1) & 9 & 71.00 & 64.04 & 45.64 \\
PLLuM-12B-chat & 12 & 70.62 & 67.18 & 49.91 \\
salamandra-7b-instruct & 7 & 67.84 & 59.45 & 42.46 \\
Bielik-11B-v3 & 11 & 66.36 & 57.78 & 41.74 \\
Mistral-7B-Instruct-v0.3 & 7 & 61.97 & 56.75 & 42.35 \\
EuroLLM-9B & 9 & 57.36 & 52.43 & 39.26 \\
Teuken-7B-instruct & 7 & 56.44 & 49.93 & 38.68 \\
EuroLLM-9B-2512 & 9 & 54.80 & 50.01 & 37.77 \\
\bottomrule
\end{tabular}
\caption{Belebele reading comprehension: macro-averaged accuracy on European, Bielik~3.2-language, and all-language subsets. Underlining marks the best displayed Bielik value.}
\label{tab:belebele}
\end{table*}

All three Belebele aggregates increase across the Instruct releases (Table~\ref{tab:belebele}). The largest v3.0-to-v3.1 change is on the Bielik~3.1 language subset, from 72.47\% to 80.06\%, followed by a smaller increase to 81.69\% at v3.2. The all-language mean rises from 50.17\% through 53.35\% to 55.11\%. Its distance from the v3.2 European mean (86.31\%) shows how strongly the reported level of reading comprehension depends on language coverage.

\FloatBarrier
\subsection{EuroEval category aggregates}
\label{sec:euroeval-categories}

We report EuroEval category means for the three 11B Instruct releases \citep{euroeval2023,smart2025encoder,smart2023scandeval}, using EuroEval~18.1.0 and vLLM~0.27.1 with one evaluation per configuration. We restrict aggregation to 320 configurations common to all three evaluations.

Table~\ref{tab:euroeval-categories} covers performance task families with at least 25 common configurations, excluding hallucination and European-values measures. This rule selects eight categories and 255 configurations. Within each category, we average its specified metric equally across configurations. We then average the eight unrounded category means with equal category weights. All selected metrics are expressed on a 0--100 scale with higher values preferred. This final mean is our descriptive index; it is not an official EuroEval overall score or rank score.

\begin{table}[H]
\centering
\small
\begin{adjustbox}{max width=\linewidth}
\begin{tabular}{llrrrr}
\toprule
Category & Metric & Configs & v3.0-Instruct & v3.1-Instruct & v3.2-Instruct \\
\midrule
Knowledge & Accuracy & 39 & 61.01 & 59.05 & \textbf{63.91} \\
Commonsense reasoning & Accuracy & 29 & 66.39 & 67.00 & \textbf{77.13} \\
Reading comprehension & F1 & 32 & 69.29 & 75.89 & \textbf{76.89} \\
Instruction following & Instruction accuracy & 33 & 74.41 & 62.68 & \textbf{76.88} \\
Sentiment & Macro F1 & 32 & 73.16 & 73.04 & \textbf{73.32} \\
Linguistic acceptability & Macro F1 & 32 & 68.45 & \textbf{71.69} & 70.10 \\
Named entities & F1, excluding MISC & 33 & 61.84 & \textbf{64.99} & 63.20 \\
Summarization & chrF3++ & 25 & 30.22 & 31.45 & \textbf{31.99} \\
\midrule
\textbf{Eight-category mean} & Equal category weights & -- & \textbf{63.10} & \textbf{63.22} & \textbf{66.68} \\
\bottomrule
\end{tabular}
\end{adjustbox}
\par\vspace{6pt}
\caption{Additional EuroEval category means on configurations shared by all three Instruct releases. Bold category cells mark the largest displayed value. The bottom row is a custom equal-category index, not an official leaderboard aggregate.}
\label{tab:euroeval-categories}
\end{table}

Under this aggregation, v3.2 has the largest mean in six categories; v3.1 retains the largest means in linguistic acceptability and named-entity recognition. The eight-category index rises from 63.10 for v3.0 and 63.22 for v3.1 to 66.68 for v3.2. Relative to v3.1, the largest increases are in instruction following ($+14.20$ points) and commonsense reasoning ($+10.13$); linguistic acceptability and named-entity recognition decline by 1.58 and 1.78 points. This describes the selected categories and metrics, rather than all EuroEval tasks.

The evaluations report 24, 15 and 37 failed instances across the 255 selected configurations for v3.0, v3.1 and v3.2, respectively. The category means retain the original treatment of these cases. With one evaluation per configuration, repeated-run uncertainty is not estimated.

\FloatBarrier

\subsection{EuroEval: published ranking and diagnostic scores}
\label{sec:euroeval-published}

Table~\ref{tab:euroeval-official-rank} reports selected entries from EuroEval's European Generative leaderboard dated 1 December 2026. Split, zero-shot and reasoning qualifiers are preserved; settings differ between entries.\footnote{\url{https://euroeval.com/leaderboards/european}, snapshot retrieved 2 December 2026. We use the Generative tab. Published ranks use its full comparison pool; selecting displayed rows does not recalculate ranks or scores.}

The Generative leaderboard covers models capable of text generation. Its hierarchical rank score differs from our equally weighted eight-category index in Table~\ref{tab:euroeval-categories}. On each dataset, EuroEval expresses the gap from the leader in pooled standard deviations and adds one, then averages over datasets, tasks and languages. Lower is better. The reported score is the bootstrap median; $\pm$ denotes its distance to the upper endpoint of the 95\% interval from resampling datasets within tasks, rather than repeated-generation uncertainty.

Bielik v3.2 has a rank score of 1.87, compared with 2.00 for v3.1 and 2.10 for v3.0. Their published ordinal ranks are 11, 13 and 15, respectively. Source order within shared rank groups is preserved. Rank scores are neither percentages nor the local equal-category index.

\begingroup
\footnotesize
\setlength{\tabcolsep}{4pt}
\setlength{\LTcapwidth}{\linewidth}
\setlength{\LTpre}{8pt}
\setlength{\LTpost}{8pt}
\renewcommand{\arraystretch}{0.95}

\begin{longtable}{@{}rp{0.55\linewidth}rr@{}}

\toprule
Rank & Model (published entry) & Total params (B) & Rank score $\downarrow$ \\
\midrule
\endfirsthead

\multicolumn{4}{l}{\small Table~\ref{tab:euroeval-official-rank} continued}\\
\toprule
Rank & Model (published entry) & Total params (B) & Rank score $\downarrow$ \\
\midrule
\endhead

\midrule
\multicolumn{4}{r}{Continued on next page}\\
\endfoot

\bottomrule
\addlinespace[6pt]
\caption{Official EuroEval European Generative ranking: selected
entries through Bielik-11B-v3.0-Instruct. Total parameter counts
come from the export, rounded to 0.1 billion; for mixture-of-experts
models these are total, not active counts. Unknown denotes an
unreported size. These rank scores are separate from our local
eight-category means.}
\label{tab:euroeval-official-rank}\\
\endlastfoot

1 & gpt-6.2-astra (zero-shot, val) & Unknown & $1.33 \pm 0.03$ \\
1 & zai-org/GLM-5.3-Flash (val) & 321.3 & $1.37 \pm 0.05$ \\

2 & gpt-6.2-sol (zero-shot, val) & Unknown & $1.38 \pm 0.03$ \\
2 & gemini/gemini-3.7-flash (zero-shot, val) & Unknown & $1.39 \pm 0.05$ \\


5 & deepseek/deepseek-flash\#low (zero-shot, val) & 552.0 & $1.57 \pm 0.03$ \\
5 & Qwen/Qwen3.6-27B-FP8 (val) & 27.8 & $1.61 \pm 0.06$ \\

6 & NbAiLab/borealis2-31b-preview (val) & 31.3 & $1.64 \pm 0.05$ \\
6 & Qwen/Qwen3.8-27B (val) & 27.8 & $1.66 \pm 0.06$ \\

7 & google/gemma-4-31B-it (val) & 31.3 & $1.68 \pm 0.06$ \\

8 & claude-sonnet-4-6 (zero-shot, val) & Unknown & $1.73 \pm 0.06$ \\

9 & mistralai/Mistral-Medium-3.5-128B (val) & 127.7 & $1.78 \pm 0.05$ \\

10 & mistralai/Mistral-Large-3-675B-Instruct-2512 (val) & 675.0 & $1.81 \pm 0.05$ \\
10 & Qwen/Qwen3.5-35B-A3B-FP8 (val) & 34.5 & $1.82 \pm 0.06$ \\

11 & gpt-6-luna (zero-shot, val) & Unknown & $1.86 \pm 0.06$ \\
11 & \textbf{speakleash/Bielik-11B-v3.2-Instruct (val)} & 11.2 & $1.87 \pm 0.09$ \\
11 & mistralai/Mistral-Small-3.2-24B-Instruct-2506 & 24.0 & $1.90 \pm 0.07$ \\

12 & mistralai/Mistral-Small-3.1-24B-Instruct-2503 & 24.0 & $1.92 \pm 0.07$ \\
12 & google/gemma-4-26B-A4B-it (val) & 25.8 & $1.93 \pm 0.08$ \\

13 & Qwen/Qwen3-32B\#no-thinking & 32.8 & $1.96 \pm 0.08$ \\
13 & google/gemma-4-12B-it (val) & 12.0 & $1.98 \pm 0.07$ \\
13 & openai/gpt-oss-120b (val) & 116.8 & $1.99 \pm 0.07$ \\
13 & google/gemma-3-27b-pt & 27.4 & $1.99 \pm 0.08$ \\
13 & \textbf{speakleash/Bielik-11B-v3.1-Instruct (val)} & 11.2 & $2.00 \pm 0.11$ \\
13 & deepcogito/cogito-v1-preview-qwen-32B & 32.8 & $2.01 \pm 0.08$ \\


15 & \textbf{speakleash/Bielik-11B-v3.0-Instruct (val)} & 11.2 & $2.10 \pm 0.09$ \\

\end{longtable}
\endgroup

We also report two diagnostics excluded from our eight-category index. RagTruth measures the fraction of generated tokens flagged by an automatic detector as unsupported by the supplied context. ValEU scores the joint response profile against the European Values Study distribution using a sigmoid-transformed log-density measure, scaled to 0--100. It is not the percentage of correct or European-aligned answers. Table~\ref{tab:euroeval-v32-diagnostics} averages the public v3.2 records with equal weight per available configuration. RagTruth covers 31 validation configurations; ValEU covers the 14 configurations present in the export, whose split metadata are unspecified. Polish values are the corresponding configurations in the same export. These are local aggregations of published task scores, not official overall leaderboard scores. The records use EuroEval~18.1.0 and vLLM~0.27.1, with one evaluation per configuration and no reported failed instances in these two groups. We use lower-is-better for the RagTruth hallucinated-token rate, despite the contrary direction flag in the exported metadata.

\begin{table}[H]
\centering
\small
\setlength{\abovecaptionskip}{0pt}
\setlength{\belowcaptionskip}{0pt}

\begin{adjustbox}{max width=\linewidth}
\begin{tabular}{lrrrr}
\toprule
Model &
\shortstack{RagTruth mean\\(\%) $\downarrow$} &
\shortstack{ValEU mean\\(0--100) $\uparrow$} &
\shortstack{Polish RagTruth\\(\%) $\downarrow$} &
\shortstack{Polish ValEU\\(0--100) $\uparrow$} \\
\midrule
Bielik-11B-v3.2-Instruct & 0.89 & 9.63 & 1.57 & 4.11 \\
\bottomrule
\end{tabular}
\end{adjustbox}

\par\vspace{6pt}

\caption{EuroEval v3.2 diagnostics: RagTruth flagged-token
percentages and ValEU scores on a 0--100 scale, computed
from the available public records: 31 RagTruth and 14 ValEU
configurations. Different language coverage and unspecified
ValEU splits limit interpretation; the table does not compare
releases.}
\label{tab:euroeval-v32-diagnostics}
\end{table}

The public v3.2 records also reproduce all 255 task scores used in Table~\ref{tab:euroeval-categories}; its eight-category mean remains 66.68. No v3.2-SFT result is included because a corresponding evaluated entry was not identified in the checked sources. Historical RagTruth and ValEU aggregates for earlier releases are not used in Table~\ref{tab:euroeval-v32-diagnostics}, because their scoring and subset definitions have not been reconciled with these records.
\FloatBarrier

\subsection{FLORES Machine Translation}

We report BLEU on \href{https://huggingface.co/datasets/facebook/flores}{FLORES-200} for translations between Polish and 20 European languages. Table~\ref{tab:flores} gives means for the 20 directions into Polish, the 20 directions from Polish, and all 40 directions. The documented v3.2-SFT and v3.2-Instruct runs use the \texttt{devtest} split, 1,012 examples per direction, zero-shot raw prompts, and no chat template. Earlier release scores were obtained in separate evaluations and are not assumed to use identical generation settings.

\begin{table*}[t]
\centering
\small
\begin{tabular}{lrrrr}
\toprule
\textbf{Model} & \textbf{Params (B)} & \textbf{AVG} & \textbf{to Polish} & \textbf{from Polish} \\
\midrule
EuroLLM-9B-Instruct$^{*}$ & 9 & \textbf{20.61} & \textbf{19.28} & \textbf{21.95} \\
\textbf{Bielik-11B-v3.2-Instruct} & 11 & 19.78 & 19.07 & 20.49 \\
\textbf{Bielik-11B-v3.2-SFT} & 11 & 19.69 & 19.04 & 20.35 \\
gemma-3-12b-it & 12 & 19.61 & 18.41 & 20.82 \\
\textbf{Bielik-11B-v3.1} & 11 & 19.52 & 18.57 & 20.47 \\
\textbf{Bielik-11B-v3.1-SFT} & 11 & 19.32 & 18.94 & 19.70 \\
\textbf{Bielik-11B-v3.0-Instruct} & 11 & 19.30 & 18.60 & 19.99 \\
\textbf{Bielik-11B-v3.1-Instruct} & 11 & 19.28 & 18.76 & 19.81 \\

\textbf{Bielik-11B-v3.0-SFT} & 11 & 19.09 & 18.59 & 19.58 \\
\textbf{Bielik-11B-v3} & 11 & 17.20 & 17.06 & 17.34 \\
phi-4 (15B) & 15 & 15.58 & 14.55 & 16.61 \\
Mistral-Nemo-Instruct-2407 & 12 & 14.35 & 13.37 & 15.33 \\
Bielik-11B-v2.6-Instruct & 11 & 13.58 & 15.77 & 11.38 \\
Qwen2.5-14B-Instruct & 14 & 13.24 & 12.55 & 13.93 \\
Qwen2.5-7B-Instruct & 7 & 11.34 & 10.42 & 12.26 \\
Bielik-11B-v2 & 11 & 11.25 & 14.86 & 7.64 \\
\bottomrule
\multicolumn{5}{l}{$^{*}$ EuroLLM was trained on FLORES dataset} \\
\end{tabular}
\caption{FLORES machine translation (BLEU) on 20 European language pairs.}
\label{tab:flores}
\end{table*}

The 11B base average rises from 17.20 BLEU for v3.0 to 19.52 for v3.1. For the Instruct releases, v3.0 and v3.1 average 19.30 and 19.28. The similar means conceal opposing changes of $+0.16$ BLEU into Polish and $-0.18$ from Polish. The v3.2-Instruct mean reaches 19.78, with higher scores in both directions than v3.1-Instruct (19.07 into Polish and 20.49 from Polish). EuroLLM-9B-Instruct scores 20.61 BLEU, although its training data included FLORES, limiting its use as a held-out comparison.
\subsection{Global PIQA (non-parallel)}

Global PIQA \citep{chang2026globalpiqa} tests physical commonsense
with culturally grounded multiple-choice questions. We use the
non-parallel split in German, French, Spanish, Russian, and Polish.
Each language has its own questions, so differences between
languages reflect both the language and the items sampled.

\begingroup
\setlength{\intextsep}{8pt}
\setlength{\abovecaptionskip}{5pt}
\setlength{\belowcaptionskip}{0pt}

\begin{table}[H]
\centering
\small
\renewcommand{\arraystretch}{1.12}
\begin{adjustbox}{max width=\linewidth}
\begin{tabular}{llrrrrr}
\toprule
\textbf{Model} &
\textbf{Setting} &
\textbf{German} &
\textbf{French} &
\textbf{Spanish} &
\textbf{Russian} &
\textbf{Polish} \\
\midrule

Bielik 3.0 Instruct & none
    & 84.0 & 74.0 & 85.0 & 84.0 & \textbf{94.0} \\

Bielik 3.1 Instruct & none
    & 85.0 & 77.0 & 88.0 & 87.0 & 89.0 \\

Bielik 3.1 Instruct & max
    & 82.0 & \textbf{84.0} & 91.0 & 85.0 & 93.0 \\

\midrule

TinyAya & En
    & 70.0 & 60.0 & 78.0 & 74.0 & 68.0 \\

TinyAya & L2
    & 66.0 & 65.0 & 76.0 & 72.0 & 61.0 \\

Qwen3.5 4B & --
    & 82.8 & 75.8 & 84.0 & 86.0 & 74.0 \\

Qwen & user LF
    & 80.0 & 82.0 & 85.0 & \textbf{90.0} & 78.0 \\

Qwen & think LF
    & 78.0 & 80.0 & 86.0 & 88.0 & 76.0 \\

M-Thinker 7B & --
    & 63.0 & 67.0 & 64.0 & 58.6 & 56.0 \\

Magistral 24B & --
    & 84.0 & 70.0 & 67.0 & 76.8 & 86.0 \\

\midrule

Bielik 3.2 Instruct & none
    & \textbf{86.0} & 78.0 & \textbf{92.0} & 87.0 & 93.0 \\

Bielik 3.2 Instruct & low
    & \textbf{86.0} & 70.0 & 86.0 & 85.0 & 92.0 \\

Bielik 3.2 Instruct & medium
    & 72.0 & 65.0 & 77.0 & 71.0 & 91.0 \\

Bielik 3.2 Instruct & max
    & 71.0 & 64.0 & 79.0 & 63.0 & 92.0 \\

\midrule

Bielik 3.2 SFT & none
    & \textbf{86.0} & 77.0 & 89.0 & 84.0 & 93.0 \\

Bielik 3.2 SFT & max
    & 85.0 & 72.0 & 80.0 & 76.0 & 74.0 \\

\bottomrule
\end{tabular}
\end{adjustbox}
\par\vspace{6pt}
\caption{Global PIQA (non-parallel) accuracy (\%).
Bielik-11B-v3.1-Instruct is evaluated with reasoning effort
\texttt{none} and \texttt{max}; Bielik-11B-v3.0-Instruct is
\texttt{none} only. For v3.2, all reasoning settings use a
4096-token output budget and 100 items per language.
Reference columns in the original comparison correspond
to model rows in this table. Bold indicates the highest
accuracy for each language, including ties.}
\label{tab:global-piqa}
\end{table}
\endgroup

The effect of reasoning effort varies by release and language
(Table~\ref{tab:global-piqa}). At v3.1, accuracy is higher at
\texttt{max} than at \texttt{none} in French, Spanish, and Polish,
and lower in German and Russian. The highest Polish score among
the displayed models is 94.0\% for v3.0-Instruct, followed by
93.0\% for v3.1-Instruct at \texttt{max} and both v3.2 models
at \texttt{none}.

Under the 4,096-token cap, v3.2-Instruct scores lower at \texttt{max} than at \texttt{none} in all five languages. The largest decline is in Russian (87.0\% to 63.0\%) and the smallest is in Polish (93.0\% to 92.0\%). At \texttt{max}, 100 of 500 responses exhaust the budget without a final answer and receive zero credit. These include 30 Russian, 29 French, 26 German, and 15 Spanish responses. All 100 Polish responses avoid this failure mode. The recorded failures show how often the budget precluded scoring a final answer. They do not reveal how many additional answers would have been correct with more tokens.

\subsection{MGSM}

MGSM \citep{shi2023mgsm} tests grade-school arithmetic through word problems in several languages. For the chat evaluation we use native-language prompts, greedy decoding, and 250 problems in each of English, German, Spanish, French, and Russian. Table~\ref{tab:mgsm-acc} reports accuracy at each effort level. Even with the dedicated reasoning mode disabled, models can generate intermediate steps in the completion. Tables~\ref{tab:mgsm-tokens} and~\ref{tab:mgsm-tokens-v32} report mean output lengths for each model and language.

\begin{table}[t]
\centering
\small
\begin{adjustbox}{max width=\linewidth}
\begin{tabular}{lrrrrrrrrr}
\toprule
\textbf{Language} & \multicolumn{3}{c}{\textbf{v3.1-Instruct}} & \multicolumn{4}{c}{\textbf{v3.2-Instruct}} & \multicolumn{2}{c}{\textbf{v3.2-SFT}} \\
 & none & max & $\Delta$ & none & low & medium & max & none & max \\
\midrule
English & 92.0 & 94.4 & +2.4  & \textbf{97.2} & 87.6 & 65.2 & 64.0 & 95.2 & 92.8 \\
German & 82.0 & 85.2 & +3.2  & \textbf{88.8} & 84.0 & 61.2 & 54.0 & 84.8 & 80.0 \\
Spanish & 82.4 & \textbf{86.8} & +4.4  & \textbf{86.8} & 84.0 & 65.6 & 58.8 & 40.4 & 61.2 \\
French & 79.2 & \textbf{81.6} & +2.4  & 80.8 & 81.2 & 62.0 & 59.6 & 28.8 & 63.6 \\
Russian & 82.0 & 84.8 & +2.8  & \textbf{90.0} & 82.0 & 46.4 & 42.0 & 33.6 & 87.6 \\
\midrule
Macro (5 langs) & 83.5 & 86.6 & +3.0  & \textbf{88.7} & 83.8 & 60.1 & 55.7 & 56.6 & 77.0 \\
\bottomrule
\end{tabular}
\end{adjustbox}
\par\vspace{6pt}
\caption{MGSM accuracy (\%) for Bielik-11B-v3.1-Instruct, v3.2-SFT and v3.2-Instruct with reasoning effort \texttt{none} and \texttt{max}, plus \texttt{low} and \texttt{medium} for v3.2-Instruct. The v3.2 runs use a 4096-token output budget; missing final answers count as incorrect. $\Delta$ is \texttt{max}${}-{}$\texttt{none}.}
\label{tab:mgsm-acc}
\end{table}

\begin{table}[t]
\centering
\small
\begin{tabular}{lrrrr}
\toprule
\textbf{Language} & \textbf{none} & \multicolumn{3}{c}{\textbf{max}} \\
\cmidrule(lr){3-5}
 & completion & reasoning & answer & completion \\
\midrule
English & 247 & 494 & 123 & 619 \\
German & 276 & 523 & 147 & 671 \\
Spanish & 268 & 535 & 150 & 687 \\
French & 279 & 533 & 155 & 691 \\
Russian & 311 & 530 & 164 & 696 \\
\bottomrule
\end{tabular}
\par\vspace{6pt}
\caption{MGSM average token counts for Bielik-11B-v3.1-Instruct. At \texttt{none}, chain-of-thought is in the completion channel (reasoning tokens are 0). At \texttt{max}, most tokens are in the reasoning channel.}
\label{tab:mgsm-tokens}
\end{table}
\begin{table}[t]
\centering
\small
\begin{adjustbox}{max width=\linewidth}
\begin{tabular}{llrrrr}
\toprule
Model & Language & \shortstack{none\\completion} & \shortstack{max\\reasoning} & \shortstack{max\\answer} & \shortstack{max\\completion} \\
\midrule
v3.2-SFT & English & 172 & 307 & 49 & 361 \\
v3.2-SFT & German & 286 & 746 & 182 & 932 \\
v3.2-SFT & Spanish & 60 & 552 & 97 & 653 \\
v3.2-SFT & French & 43 & 923 & 133 & 1060 \\
v3.2-SFT & Russian & 87 & 591 & 26 & 622 \\
v3.2-Instruct & English & 254 & 1906 & 79 & 1987 \\
v3.2-Instruct & German & 259 & 2248 & 97 & 2348 \\
v3.2-Instruct & Spanish & 389 & 2115 & 108 & 2226 \\
v3.2-Instruct & French & 298 & 2106 & 111 & 2221 \\
v3.2-Instruct & Russian & 308 & 2666 & 75 & 2743 \\
\bottomrule
\end{tabular}
\end{adjustbox}
\par\vspace{6pt}
\caption{MGSM average token counts for the v3.2 models, with a 4096-token output budget. Reasoning and answer counts are derived from the separate response channels; completion counts include formatting tokens.}
\label{tab:mgsm-tokens-v32}
\end{table}

For v3.1-Instruct, \texttt{max} scores above \texttt{none} in each language, by 2.4 to 4.4 percentage points. Mean completion length at \texttt{max} is roughly 2.2--2.6 times the corresponding length at \texttt{none}, with most tokens in the reasoning channel.

At v3.2, the effect reverses between the SFT and Instruct checkpoints. With a 4,096-token cap, five-language accuracy for Instruct falls from 88.7\% at \texttt{none} to 83.8\% at \texttt{low}, 60.1\% at \texttt{medium}, and 55.7\% at \texttt{max}. SFT instead rises from 56.6\% at \texttt{none} to 77.0\% at \texttt{max}. Russian illustrates the role of the cap for Instruct. Mean completion length grows from 308 to 2,743 tokens, and 142 of 250 responses at \texttt{max} reach the limit without producing a final answer. The scorer counts each as incorrect. Section~\ref{sec:local-followup-20261117} tests a larger budget on a fixed Russian subset.

\paragraph{Separate raw-prompt MGSM evaluation.}
Table~\ref{tab:mgsm-base-comparison} reports selected 8-shot native-language chain-of-thought runs (250 test problems per language), without a chat template. These runs are distinct from the \texttt{none}/\texttt{max} experiment above and from the English direct-answer task in mixed-chat.
\begin{table*}[t]
\centering
\small
\begin{adjustbox}{max width=\linewidth}
\begin{tabular}{lrrrrr}
\toprule
Language & \textbf{v3.0-Instruct} & \textbf{v3.1-SFT} & \textbf{v3.1-Instruct} & \textbf{v3.2-SFT} & \textbf{\shortstack{v3.2\\Instruct}} \\
\midrule
Bengali & \textbf{36.00} & 30.40 & 28.40 & 34.40 & 34.00 \\
German & 84.00 & 70.80 & 78.40 & 78.40 & \textbf{86.00} \\
English & \textbf{89.20} & 82.00 & 86.00 & 87.20 & \textbf{89.20} \\
Spanish & \textbf{87.20} & 76.80 & 80.40 & 77.20 & 80.80 \\
French & \textbf{80.80} & 70.80 & 74.00 & 77.20 & 79.60 \\
Japanese & 60.40 & 54.00 & 37.20 & 66.00 & \textbf{67.20} \\
Russian$^{\dagger}$ & \textbf{85.20} & 71.60 & 69.60 & 62.80 & 69.60 \\
Swahili & 14.00 & 8.80 & 4.80 & 13.20 & \textbf{16.80} \\
Telugu & \textbf{15.60} & 2.00 & 0.40 & 11.20 & \textbf{15.60} \\
Thai & \textbf{32.00} & 14.00 & 6.00 & 16.80 & 27.20 \\
Chinese & 71.60 & 61.60 & 65.60 & \textbf{72.80} & 72.40 \\
\midrule
Macro (11 languages)$^{\dagger}$ & \textbf{59.64} & 49.35 & 48.25 & 54.29 & 58.04 \\
\bottomrule
\end{tabular}
\end{adjustbox}
\caption{MGSM-base accuracy (\%) under the separate raw-prompt, 8-shot protocol. All values retain the leaderboard flexible-extraction metric. $\dagger$Russian extraction is sensitive to trailing continuations; the macro-average inherits this limitation.}
\label{tab:mgsm-base-comparison}
\end{table*}
Across all 11 languages, eight-shot raw-prompt accuracy falls from 59.64\% for v3.0-Instruct to 48.25\% for v3.1-Instruct and returns to 58.04\% for v3.2-Instruct. The latter scores higher than v3.1-Instruct in ten languages and ties it on Russian under the published metric.

Russian illustrates how extraction affects this comparison. Some v3.2 completions give the correct answer and then start another problem. A misspelled task delimiter bypasses the stop sequence, and the flexible extractor reads the last number in the continuation. On the same responses, strict-answer extraction gives 82.4\% for v3.2-SFT and 83.6\% for v3.2-Instruct, compared with the tabulated flexible scores of 62.8\% and 69.6\%. The published macro-average uses the flexible score throughout.

\newcommand{\gpqaappendixavailable}{}
\subsection{JSONSchemaBench and mixed lm-eval suites}

JSONSchemaBench \citep{geng2025jsonschemabench} measures whether generated JSON validates against a requested schema (schema compliance, 0--100\%). Table~\ref{tab:jsonschema-bench} reports the easy, medium and hard splits separately (577, 586 and 368 problems, respectively; up to 1,024 generated tokens per response).

The internal \texttt{mixed-base} and \texttt{mixed-chat} probes use \texttt{lm-evaluation-harness} 0.4.12. They evaluate leaf subsets rather than complete benchmark families: BBH covers boolean expressions, MATH covers algebra, and MGSM in mixed-chat covers English direct-answer problems. Tables~\ref{tab:mixed-base} and~\ref{tab:mixed-chat} report individual task scores, without a suite average. The v3.2-SFT mixed-base evaluation lacks MMLU-Pro and WikiText; its leaderboard aggregate would therefore not be a complete-suite comparison.

\paragraph{Model variants.}
We compare the SFT and Instruct variants of the three releases where results are available. A dash denotes an unavailable comparable result.

\paragraph{Raw-prompt and chat protocols.}
Mixed-base uses raw prompts without a chat template. Its MBPP and HumanEval tasks require standard code continuation; MATH uses Minerva algebra and the independent \texttt{math\_verify} metric. Mixed-chat uses chat formatting with thinking disabled, except that MBPP-instruct retains its continuation prefix without a chat template. HumanEval chat evaluates complete function solutions with executable tests (pass@1, 164 problems); MBPP uses 500 problems. These protocols measure different behaviours and their scores should not be interchanged.

\paragraph{Corrected answer extraction.}
The MBPP-instruct extractor preserves function definitions. HumanEval chat uses the full-solution task (\texttt{humaneval\_chat\_v2}, version~5.0) with continuation stop sequences removed. On Hendrycks MATH algebra (1,187 problems), the version-3 parser reads the final balanced boxed answer or, in its absence, the last explicit \texttt{Answer:} line. It retains the task's equivalence normalization. The raw-prompt Minerva evaluation uses the separate \texttt{math\_verify} metric.

\ifdefined\gpqaappendixavailable The GPQA-Diamond scores are reported separately in Appendix~\ref{app:gpqa-provisional}.\fi\space

\begin{table}[t]
\centering
\small
\begin{tabular}{lrrr}
\toprule
\textbf{Model} & \textbf{Easy} & \textbf{Medium} & \textbf{Hard} \\
\midrule
\textbf{Bielik-11B-v3.2-Instruct} & \textbf{94.80} & \textbf{77.65} & 50.00 \\
\textbf{Bielik-11B-v3.2-SFT} & 93.41 & 74.06 & 46.74 \\
\textbf{Bielik-11B-v3.1-Instruct} & 93.07 & 77.13 & \textbf{53.53} \\
Bielik-11B-v3.0-Instruct & 92.03 & 70.65 & 46.74 \\
Bielik-11B-v3.0-SFT & 91.16 & 72.70 & 47.28 \\
\textbf{Bielik-11B-v3.1-SFT} & 89.60 & 73.55 & 38.04 \\
\bottomrule
\end{tabular}
\par\vspace{6pt}
\caption{JSONSchemaBench schema compliance (\%) on the easy, medium and hard splits. These are standalone JSONSchemaBench runs, separate from the mixed-chat easy probe.}
\label{tab:jsonschema-bench}
\end{table}

\begin{table*}[t]
\centering
\small
\setlength{\tabcolsep}{4pt}
\begin{adjustbox}{max width=\linewidth}
\begin{tabular}{lrrrrr}
\toprule
\textbf{Model} & \textbf{BBH} & \textbf{MATH} & \textbf{MBPP} & \textbf{WSC} & \textbf{LogiQA} \\
\midrule
\textbf{Bielik-11B-v3.0-Instruct} & 90.80 & \textbf{85.00} & \textbf{58.20} & 67.31 & 31.03 \\
Bielik-11B-v3.0-SFT & 90.00 & 79.70 & 57.80 & \textbf{69.23} & 31.34 \\
\textbf{Bielik-11B-v3.2-Instruct} & 87.20 & 82.22 & 27.20 & 63.46 & 33.64 \\
\textbf{Bielik-11B-v3.1-SFT} & 62.40 & 64.95 & 46.60 & 63.46 & 34.10 \\
Bielik-11B-v3 & \textbf{91.20} & 69.42 & 47.80 & 68.27 & 29.95 \\
\textbf{Bielik-11B-v3.1-Instruct} & 22.80 & 69.00 & 47.00 & 58.65 & \textbf{37.17} \\
\textbf{Bielik-11B-v3.1} & 85.60 & 64.36 & 44.40 & 41.35 & 32.26 \\
\textbf{Bielik-11B-v3.2-SFT} & 90.80 & 76.16 & 28.60 & 67.31 & 31.49 \\
\bottomrule
\end{tabular}
\end{adjustbox}
\caption{\texttt{mixed-base}: selected raw-prompt task scores (\%). MATH uses Minerva algebra and \texttt{math\_verify}. Bold marks the best reported value per column.}
\label{tab:mixed-base}
\end{table*}

\begin{table}[H]
\centering
\small
\setlength{\tabcolsep}{4pt}
\begin{adjustbox}{max width=\linewidth}
\begin{tabular}{lrrrrrr}
\toprule
\textbf{Model} & \textbf{BBH} & \textbf{MATH} & \textbf{MBPP} & \textbf{HumanEval} & \textbf{IFEval} & \textbf{MGSM} \\
\midrule
\textbf{Bielik-11B-v3.2-Instruct} & \textbf{94.80} & \textbf{87.53} & 54.20 & \textbf{83.54} & \textbf{74.31} & \textbf{88.40} \\
\textbf{Bielik-11B-v3.2-SFT} & 90.00 & 63.18 & 54.20 & 80.49 & 69.50 & 83.20 \\
\textbf{Bielik-11B-v3.1-Instruct} & 77.60 & 74.89 & 49.60 & 68.29 & 59.89 & 81.60 \\
\textbf{Bielik-11B-v3.1-SFT} & 87.20 & 47.26 & 50.80 & 50.00 & 41.77 & 84.00 \\
Bielik-11B-v3.0-Instruct & 94.40 & 85.51 & \textbf{58.60} & 75.00 & 73.75 & 81.20 \\
Bielik-11B-v3.0-SFT & 93.60 & 76.75 & 57.80 & 67.68 & 72.09 & 66.00 \\


\bottomrule
\end{tabular}
\end{adjustbox}
\par\vspace{6pt}
\caption{\texttt{mixed-chat}: selected task scores (\%) with corrected code and algebra evaluation. HumanEval is full-solution chat evaluation; MBPP uses an instruction-continuation prompt without a chat template. \ifdefined\gpqaappendixavailable GPQA-Diamond results are reported separately in Appendix~\ref{app:gpqa-provisional}.\fi\space Dashes mark unavailable comparable results. Bold marks the best reported value per column.}
\label{tab:mixed-chat}
\end{table}

On standalone JSONSchemaBench, v3.2-Instruct has the highest displayed compliance on easy (94.80\%) and medium (77.65\%) schemas. On hard schemas it scores 50.00\%, below v3.1-Instruct (53.53\%) and above v3.0-Instruct (46.74\%). Performance on the easier splits therefore gives an incomplete picture of the release differences.

On raw-prompt boolean expressions, v3.1-Instruct scores 22.80\%, down from 90.80\% for v3.0-Instruct, while v3.2-Instruct recovers to 87.20\%. Raw-prompt MBPP moves in the opposite direction across the later two releases, falling from 47.00\% to 27.20\%. In the instruction-continuation version of MBPP, v3.2-Instruct rises to 54.20\% from 49.60\% for v3.1-Instruct, though v3.0-Instruct remains higher at 58.60\%.

On full-solution HumanEval chat, the corrected scores for v3.0-, v3.1-, and v3.2-Instruct are 75.00\%, 68.29\%, and 83.54\%. For SFT, the corrected scores are 67.68\%, 50.00\%, and 80.49\%, respectively. On IFEval, the final v3.2 score (74.31\%) recovers the decline from v3.0 (73.75\%) to v3.1 (59.89\%).

\subsection{Berkeley Function-Calling Leaderboard}

The Berkeley Function-Calling Leaderboard (BFCL) \citep{berkeley-function-calling-leaderboard} checks whether a model generates the expected function calls and arguments. We report abstract syntax tree (AST) accuracy for Simple, Multiple, Parallel, and Parallel Multiple requests in both the expert-curated Non-Live and user-contributed Live sets. All eight categories are single-turn. FC denotes the function-calling configuration and Prompt denotes a prompt-based configuration. The leaderboard also includes multi-turn and relevance-detection tasks outside this evaluation.

\begingroup
\setlength{\intextsep}{10pt}

\begin{table}[H]
\centering
\footnotesize
\setlength{\tabcolsep}{2.5pt}
\setlength{\abovecaptionskip}{0pt}
\setlength{\belowcaptionskip}{0pt}
\renewcommand{\arraystretch}{1.05}

\begin{adjustbox}{max width=\linewidth}
\begin{tabular}{@{}>{\raggedright\arraybackslash}p{0.34\linewidth}ccccccccc@{}}
\toprule
\textbf{Model} & \textbf{Avg}
& \multicolumn{4}{c}{\textbf{Non-Live AST}}
& \multicolumn{4}{c}{\textbf{Live AST}} \\
\cmidrule(lr){3-6}
\cmidrule(lr){7-10}
&
& \shortstack{\textbf{Python}\\\textbf{Simple}}
& \textbf{Multiple}
& \textbf{Parallel}
& \shortstack{\textbf{Parallel}\\\textbf{Multiple}}
& \textbf{Simple}
& \textbf{Multiple}
& \textbf{Parallel}
& \shortstack{\textbf{Parallel}\\\textbf{Multiple}} \\
\midrule

\textbf{Bielik-11B-v3.2-Instruct (FC, Reasoning)}
& \textbf{86.20\%} & 94.75\% & 93.50\% & 92.50\%
& \textbf{90.50\%} & 82.17\% & 75.78\% & 81.25\%
& \textbf{79.17\%} \\

Bielik-11B-v3.1-Instruct (FC, Reasoning)
& 84.21\% & 95.25\% & 92.00\% & 89.50\%
& 86.50\% & 75.97\% & 74.07\% & 81.25\% & 79.17\% \\

Bielik-11B-v3.2-Instruct (FC)
& 83.90\% & \textbf{96.75\%} & 92.00\% & \textbf{95.50\%}
& 90.50\% & 78.68\% & 76.07\% & 62.50\% & 79.17\% \\

Mistral-Nemo-2407 (Prompt)
& 83.25\% & 92.00\% & 93.50\% & 89.50\%
& 84.50\% & 77.91\% & 74.45\% & \textbf{87.50\%} & 66.67\% \\

Gemma-3-12b-it (Prompt)
& 82.22\% & 94.00\% & 95.00\% & 90.00\%
& 73.00\% & \textbf{84.88\%} & 70.85\% & 87.50\% & 62.50\% \\

Mistral-Nemo-2407 (FC)
& 80.98\% & 91.25\% & 93.50\% & 85.50\%
& 85.00\% & 77.13\% & 69.61\% & 75.00\% & 70.83\% \\

Bielik-11B-v3.1-Instruct (FC)
& 80.21\% & 96.25\% & 94.50\% & 90.50\%
& 85.00\% & 74.81\% & 73.50\% & 56.25\% & 70.83\% \\

Bielik-11B-v3.0-Instruct (FC)
& 79.28\% & -- & 96.00\% & 88.00\%
& 82.00\% & 79.07\% & 72.36\% & 62.50\% & 75.00\% \\

Bielik-11B-v2.5-Instruct (FC)
& 78.97\% & 95.00\% & \textbf{97.50\%} & 87.50\%
& 87.00\% & 77.13\% & \textbf{77.21\%} & 43.75\%
& 66.67\% \\

Bielik-4.5B-v3.0-Instruct (FC)
& 74.69\% & 94.00\% & 92.50\% & 82.00\%
& 86.00\% & 70.16\% & 68.66\% & 50.00\%
& 54.17\% \\

Qwen2.5-3B-Instruct (Prompt)
& 74.44\% & 91.50\% & 90.50\% & 79.50\%
& 79.00\% & 69.77\% & 66.48\% & 56.25\% & 62.50\% \\

Qwen2.5-3B-Instruct (FC)
& 74.06\% & 96.00\% & 92.00\% & 73.50\%
& 76.50\% & 74.03\% & 72.08\% & 62.50\% & 45.83\% \\

Bielik-Minitron-7B-v3.0-Instruct (FC)
& 73.18\% & -- & 94.50\% & 92.00\%
& 85.00\% & 71.32\% & 71.51\% & 31.25\% & 66.67\% \\

Qwen2.5-1.5B-Instruct (FC)
& 71.53\% & 92.25\% & 87.00\% & 81.50\%
& 75.50\% & 74.03\% & 66.10\% & 50.00\% & 45.83\% \\

Qwen2.5-1.5B-Instruct (Prompt)
& 67.40\% & 89.00\% & 86.00\% & 70.00\%
& 66.50\% & 70.54\% & 59.26\% & 56.25\% & 41.67\% \\

Bielik-11B-v2.3-Instruct (Prompt)
& 64.81\% & 87.50\% & 93.50\% & 47.00\%
& 50.00\% & 72.87\% & 69.71\% & 43.75\% & 54.17\% \\

Bielik-1.5B-v3.0-Instruct (FC)
& 63.31\% & 77.00\% & 85.00\% & 69.50\%
& 63.00\% & 61.63\% & 58.69\% & 50.00\%
& 41.67\% \\

\bottomrule
\end{tabular}
\end{adjustbox}

\par\vspace{6pt}

\caption{Berkeley Function-Calling Leaderboard (BFCL)
AST accuracy by subtask. Entries are ranked in descending
order by Avg, the unweighted arithmetic mean of available
subtask scores, excluding missing values. Avg does not
represent the official BFCL overall score.
Bielik-11B-v3.2-Instruct denotes the final RL model;
the Reasoning variants enable chain-of-thought decoding
at inference.}
\label{tab:bfcl-subtasks}
\end{table}
\endgroup

Table~\ref{tab:bfcl-subtasks} reports evaluations that differ in prompt formats, function descriptions, and scoring configurations. The v3.2 results use an effective sampling temperature of 0.01. Section~\ref{sec:local-followup-20261117} presents a separate controlled comparison using identical requests for both Instruct versions.

Bielik configurations occupy the top three positions among the 17 reported entries. Bielik-11B-v3.2-Instruct with reasoning achieves the highest mean accuracy (86.20\%), followed by v3.1-Instruct with reasoning (84.21\%) and v3.2-Instruct without reasoning (83.90\%). Compared with v3.1, v3.2 achieves a higher mean accuracy by 3.69 percentage points without reasoning and by 1.99 percentage points with reasoning. Without reasoning, v3.2 outperforms v3.1 in seven of the eight subtasks, with notable improvements in Non-Live Parallel (90.50\% to 95.50\%), Non-Live Parallel Multiple (85.00\% to 90.50\%), and Live Parallel Multiple (70.83\% to 79.17\%).

Among the historical v3.1 entries, the reasoning configuration scores higher in all four Live categories, with the largest difference on Live Parallel (56.25\% to 81.25\%). On the Non-Live set, it scores lower on Simple, Multiple, and Parallel, but higher on Parallel Multiple (85.00\% to 86.50\%). For v3.2-Instruct, the reasoning configuration also achieves a higher mean accuracy than the non-reasoning configuration (+2.31 percentage points), including a substantial difference on Live Parallel (62.50\% to 81.25\%).
\FloatBarrier
\subsection{Controlled BFCL and reasoning-budget comparisons}
\label{sec:local-followup-20261117}

We compare Bielik-11B-v3.1-Instruct and Bielik-11B-v3.2-Instruct using identical requests and shared serving conditions. A separate experiment evaluates the effect of the output budget on Russian MGSM questions.

\paragraph{Evaluation protocol.}
Both Instruct versions use vLLM~0.32.0, online per-tensor FP8 weight quantization, the same v3.2 tokenizer, chat template and generation defaults, and unified Bielik tool and reasoning parsers. Requests use greedy decoding, seed~0 and a 16,384-token context limit. BFCL allows 4,096 output tokens and up to four concurrent sequences. We compare reasoning effort \texttt{none} and \texttt{max} with matching template settings and automatic tool selection.

Each model and reasoning mode is evaluated on the same 2,351 examples in eight single-turn BFCL categories, with the same reference answers and AST checker. Tools use the evaluator's OpenAI-compatible representation. Generated functions are not executed. All four evaluations completed without transport or evaluator errors. Results are reported separately from Table~\ref{tab:bfcl-subtasks}, whose evaluations use different serving and sampling configurations.

\begin{table}[H]
\centering
\small
\begin{adjustbox}{max width=\linewidth}
\begin{tabular}{lrrrrr}
\toprule
 & & \multicolumn{2}{c}{v3.1-Instruct} & \multicolumn{2}{c}{v3.2-Instruct} \\
Category & $N$ & none & max & none & max \\
\midrule
Non-Live Python Simple & 400 & 95.75 & 94.00 & 96.25 & 93.75 \\
Non-Live Multiple & 200 & 93.00 & 91.50 & 92.50 & 91.00 \\
Non-Live Parallel & 200 & 91.00 & 88.00 & 95.00 & 93.50 \\
Non-Live Parallel Multiple & 200 & 85.00 & 86.50 & 89.00 & 87.50 \\
Live Simple & 258 & 74.81 & 75.58 & 79.46 & 81.78 \\
Live Multiple & 1053 & 73.22 & 74.26 & 76.26 & 75.59 \\
Live Parallel & 16 & 50.00 & 81.25 & 68.75 & 75.00 \\
Live Parallel Multiple & 24 & 66.67 & 83.33 & 79.17 & 70.83 \\
\midrule
Pooled accuracy & 2351 & 81.20 & 81.58 & 84.05 & 83.16 \\
\bottomrule
\end{tabular}
\end{adjustbox}
\par\vspace{6pt}
\caption{Controlled BFCL comparison: AST accuracy (\%) in
 eight single-turn categories, with the shared profile described in
 Section~\ref{sec:local-followup-20261117}. $N$ is the number of distinct
 examples in each category. Pooled accuracy weights examples equally across
 these categories; it is not an official overall BFCL leaderboard score.
 The evaluation protocol differs from that used in Table~\ref{tab:bfcl-subtasks}.}
\label{tab:local-bfcl-followup}
\end{table}

With reasoning disabled, v3.2 answers 1,976 of 2,351 examples correctly (84.05\%), compared with 1,909 (81.20\%) for v3.1. It scores higher in seven of eight categories, with Non-Live Multiple the exception. The net gain of 67 comprises 146 examples correct only for v3.2 and 79 correct only for v3.1. At maximum effort the margin narrows to 37 examples, with 151 correct only for v3.2 and 114 correct only for v3.1 (83.16\% versus 81.58\% pooled accuracy).

Maximum effort increases v3.1 accuracy in all four Live categories. For v3.2, it increases Live Simple and Live Parallel accuracy, but fewer examples pass overall than at \texttt{none}. The generation limit is reached twice for v3.2 at \texttt{none} and 57 times at \texttt{max}, including 45 Live Multiple responses. Neither v3.1 run reaches the limit. The AST checker scores the calls actually returned, including those in limit-terminated responses. Individual percentage changes are especially sensitive to sample size in Live Parallel and Live Parallel Multiple, where one example contributes 6.25 and approximately 4.17 percentage points, respectively.

\paragraph{Paired MGSM output-budget probe.}
We also evaluated the first 25 Russian MGSM test questions with v3.2-Instruct
at maximum reasoning effort, using output budgets of 4,096 and 8,192 tokens.
The subset was fixed before inspecting its results. Both runs used the same
native-language instructions as the earlier standalone study, greedy
decoding, seed~0 and the shared serving profile above. Answers were
extracted from the final-content channel using the answer-prefix
rule with a last-number fallback. Empty final content counted as incorrect.
This probe is separate from the full 250-question Russian results in
Table~\ref{tab:mgsm-acc}.

\begin{table}[H]
\centering
\small
\begin{tabular}{rrrrr}
\toprule
Output budget & $N$ & Correct & Accuracy (\%) & Limit / empty final \\
\midrule
4096 & 25 & 10 & 40.0 & 15 / 15 \\
8192 & 25 & 10 & 40.0 & 15 / 15 \\
\bottomrule
\end{tabular}
\par\vspace{6pt}
\caption{MGSM output-budget comparison: v3.2-Instruct,
 Russian test questions 0--24, maximum reasoning effort. The final column
 reports generation-limit terminations and empty final-content responses,
 respectively. Each budget was tested on the same 25 questions.}
\label{tab:local-mgsm-budget-followup}
\end{table}

Doubling the output budget from 4,096 to 8,192 tokens leaves accuracy at 10/25 and the number of empty final responses at 15 (Table~\ref{tab:local-mgsm-budget-followup}). Two questions are correct only with the larger budget and two only with the smaller budget. Thus the extra tokens change which questions receive credit without increasing aggregate accuracy on this subset.

\paragraph{Scope and comparability.}
The BFCL comparison applies to eight single-turn categories with FP8 weights and shared v3.2 deployment assets. The historical v3.2 runs used different serving assets and an effective sampling temperature of 0.01. Their scores cannot be pooled with the greedy runs reported here. The MGSM budget comparison applies only to the first 25 Russian questions and the specified Instruct version.

\FloatBarrier

\subsection{$\tau^2$-bench}

To assess multi-turn tool-using customer-service behavior, we evaluate agents on $\tau^2$-bench \citep{barres2025tau2} in text half-duplex mode. The primary metric is \textbf{Pass@1}: the fraction of all evaluated tasks with final reward~$=1.0$ in a single trial. Success is determined by the reward components enabled in each task's evaluation criteria. In the historical records, simulations terminated by cumulative tool-error limits or infrastructure failures are included in the denominator and counted as failures. The matched rerun below distinguishes confirmed agent context-limit failures from other infrastructure errors. We report two domains: \textit{airline} (50 tasks, \texttt{base} split) and \textit{telecom} (20 tasks, \texttt{small} split). The user simulator is Gemma-4-31B; both the agent and the user run at temperature~$0.0$.

\paragraph{Historical results.}
Table~\ref{tab:tau2} summarizes earlier evaluations of the three Instruct releases. Detailed v3.2 failure analysis is limited by the availability of aggregate rather than task-level results. These evaluations use different system configurations, so their differences cannot be attributed solely to model weights.

\begin{table*}[t]
\centering
\small
\resizebox{\textwidth}{!}{%
\begin{tabular}{llrrrrrr}
\toprule
\textbf{Domain} & \textbf{Agent} & \textbf{$N$} & \textbf{Successful tasks} & \textbf{Pass@1} & \textbf{DB match} & \textbf{Write act.} & \textbf{Errors} \\
\midrule
Airline & \textbf{Bielik-11B-v3.1-Instruct} & 50 & 18 & 36.0\% & 36.0\% & 16.3\% & 1 \\
Airline & Bielik-11B-v3.0-Instruct & 50 & 10 & 20.0\% & 22.0\% & 18.4\% & 2 \\

Airline & \textbf{Bielik-11B-v3.2-Instruct} & 50 & 9 & 18.0\% & 20.0\% & 25.6\% & 9 \\
Telecom$_\mathrm{small}$ & \textbf{Bielik-11B-v3.1-Instruct} & 20 & 11 & 55.0\% & 50.0\% & 60.0\% & 0 \\
Telecom$_\mathrm{small}$ & Bielik-11B-v3.0-Instruct & 20 & 2 & 10.0\% & 10.0\% & 8.3\%$^{\ddagger}$ & 10 \\

Telecom$_\mathrm{small}$ & \textbf{Bielik-11B-v3.2-Instruct} & 20 & 6 & 30.0\% & 30.0\% & 72.7\% & 11 \\
\bottomrule
\end{tabular}%
}
\caption{Historical $\tau^2$-bench results with one trial per task. Successful tasks have final reward~$=1.0$; simulations stopped by tool-error limits or infrastructure failures count as failures in Pass@1. DB match, reference write-action agreement (Write act.), and error counts (Errors) are reported as secondary diagnostics. DB match uses all tasks as its denominator. For v3.2, Write act. is agreement over evaluated reference write actions; Errors counts tool-error-limit and infrastructure terminations. The v3.2 context window is 32768 tokens. User simulator: Gemma-4-31B. $\ddagger$ Historical 8.3\% was not reproduced; the accompanying recount distinguishes all-reference and evaluated-only write-action denominators. Write-action percentages across these rows should not be ranked together.}
\label{tab:tau2}
\end{table*}

For v3.2, the historical summaries give airline Pass@1 of 16.0\% (8/50) for SFT and 18.0\% (9/50) for Instruct. They record ten SFT and three Instruct conversations exceeding the 32,768-token context window. These count as failures. The corresponding telecom success rates are 0.0\% (0/20) and 30.0\% (6/20).

In the earlier airline evaluations, v3.1-Instruct completed 18 of 50 tasks, compared with 10 for v3.0-Instruct, a difference of 16 percentage points. On telecom, v3.1 completed 11 of 20 tasks and v3.0 completed two. Ten v3.0 telecom simulations terminated after repeated tool errors, compared with none for v3.1. The reported v3.2-Instruct success counts fall below v3.1 in both domains. Each task has only one trial.

\paragraph{Interpretation of diagnostic metrics.}
Pass@1 is determined by the task's specified success criteria, which can differ from database-state matching. For v3.1-Instruct on telecom, one successful task satisfies the environment assertions despite a database mismatch, explaining 55\% Pass@1 versus 50\% DB match. Reference-action agreement is a separate diagnostic and is not a criterion of task success.

Pooling matched write actions across all reference write actions gives
8/49 (16.3\%) for v3.1 airline, 9/49 (18.4\%) for v3.0 airline,
15/25 (60.0\%) for v3.1 telecom and 1/25 (4.0\%) for v3.0 telecom.
Using evaluated write checks alone instead gives 8/48 (16.7\%),
9/45 (20.0\%), 15/25 (60.0\%) and 1/11 (9.1\%), respectively.
The historical 8.3\% in Table~\ref{tab:tau2} is retained for traceability
but is not reproduced by either denominator and must not be used for
cross-model ranking. The reported v3.2 write-action percentages use the
evaluated-only denominator and are not directly comparable to the
all-reference diagnostic.

The v3.0-Instruct and v3.1-Instruct evaluations use one trial per task, seed~300, a limit of 200 simulation steps and a limit of 10 tool errors. The results characterize the evaluated agent and user-simulator systems; they do not independently establish policy compliance.

\paragraph{Comparison under shared agent-serving settings.}
\label{sec:tau2-matched}
Table~\ref{tab:tau2-matched} compares the three Instruct releases under shared serving conditions. All agents use vLLM~0.32.0, BF16 weights, the same v3.2 tokenizer and chat template, and unified Bielik tool and reasoning parsers. These results are reported separately from the earlier evaluations in Table~\ref{tab:tau2}.

Each model is evaluated once on the same 50 airline and 20 telecom tasks, with seed~300, a limit of 200 simulation steps and a limit of 10 cumulative tool-execution errors across both participants. Requests set \texttt{reasoning\_effort=none}; models may nevertheless generate intermediate reasoning. Both participants use temperature~0 and a 4,096-token generation limit. The agent context limit is 32,768 tokens. All evaluations use the same Gemma-4-31B service as the user simulator, but its exact served version was not recorded. Preliminary protocol checks are excluded from the reported task counts.

An agent context-limit failure receives reward~0, as do unsuccessful tasks terminated by tool-error or simulation-length limits. Other infrastructure failures prevent the evaluation from being considered complete. All evaluated tasks remain in the Pass@1 denominator.

\begin{table}[H]
\centering
\small
\begin{adjustbox}{max width=\linewidth}
\begin{tabular}{llrrrrr}
\toprule
\textbf{Domain} & \textbf{Agent} & \textbf{$N$} & \textbf{Successes} & \textbf{Pass@1} & \textbf{Tool limit} & \textbf{Context limit} \\
\midrule
Airline & Bielik-11B-v3.0-Instruct & 50 & 10 & 20.0\% & 0 & 0 \\
Airline & \textbf{Bielik-11B-v3.1-Instruct} & 50 & 21 & 42.0\% & 0 & 0 \\
Airline & \textbf{Bielik-11B-v3.2-Instruct} & 50 & 10 & 20.0\% & 5 & 10 \\
\midrule
Telecom$_\mathrm{small}$ & Bielik-11B-v3.0-Instruct & 20 & 9 & 45.0\% & 3 & 1 \\
Telecom$_\mathrm{small}$ & \textbf{Bielik-11B-v3.1-Instruct} & 20 & 4 & 20.0\% & 0 & 0 \\
Telecom$_\mathrm{small}$ & \textbf{Bielik-11B-v3.2-Instruct} & 20 & 5 & 25.0\% & 11 & 0 \\
\bottomrule
\end{tabular}
\end{adjustbox}
\par\vspace{6pt}
\caption{$\tau^2$-bench comparison with shared agent-serving settings and one trial per task. Tool limit and Context limit count terminated conversations, not individual errors. Each such conversation contributes zero to Pass@1. One additional airline conversation reaches the simulation-length limit in each of v3.1 and v3.2. These results are separate from Table~\ref{tab:tau2}.}
\label{tab:tau2-matched}
\end{table}

The release ordering depends on the domain: v3.1 leads airline (42\%), whereas
v3.0 leads telecom (45\%). In telecom, v3.2 reaches the tool-error limit
in 11 of 20 conversations, versus three for v3.0 and none for v3.1.
The v3.2 transcripts contain 130 assistant tool-error responses for unknown
function names, compared with 34 and 31 for v3.0 and v3.1. Some attempted calls target the simulated user's phone tools rather than the assistant's tools. Repeated
attempts to call them show a failure to respect tool-role boundaries in this
configuration. All v3.1 telecom conversations end with \texttt{user\_stop},
but only four satisfy the final task criteria; a normal conversation ending
does not imply task success. In airline, ten v3.2 conversations exceed the
shared context limit. These observations qualify the scores, rather than
identifying a training-stage cause.

Each task is evaluated once, and telecom contains only 20 tasks. The observed ordering therefore describes these system configurations rather than establishing a general ranking across deployments. Agent serving settings and generation limits are shared across releases. The fixed context window can also constrain different models to different degrees.

\subsection{Serving-stack evaluation}
\label{sec:bielik-v31-serving-eval}

We tested the serving stack in two studies. The earlier study used vLLM~0.24.x to test the v3.1 chat interface alongside stock v3.0. The later study used vLLM~0.32.0 and shared deployment assets for v3.1 and v3.2, then reran the API and integration cases on v3.0 with legacy and unified parsers. Each study has its own scenarios and scoring rules.

We evaluated whether the v3.1 chat contract --- tool tags, reasoning control, and
structured outputs --- is usable end-to-end through an OpenAI-compatible
chat API stack (vLLM with Bielik tool and reasoning
parsers), and how Bielik-11B-v3.1-Instruct compares to stock
Bielik~11B~v3.0~Instruct under related probes.

\subsubsection{Historical v3.0--v3.1 study: scope}
\label{sec:historical-serving-study}

These measurements are appropriate as \emph{engineering acceptance evidence}
for the v3.1 serving path (parsers, chat-template kwargs, guided
\texttt{tool\_choice=required}, and \texttt{response\_format.json\_schema}),
and as a qualitative before/after contrast against stock~3.0.
They are \emph{not} a clean weight ablation or a multi-model public
benchmark: prompts, scorers, and wire-format expectations are tied to the
Bielik v3.1 contract, and the two systems differ in model, template
controls, and parser plugins.

\paragraph{Setup.}
\label{sec:bielik-v31-eval-setup}

\paragraph{Systems under test:}
\begin{itemize}
  \item \textbf{Bielik~3.0 Instruct} (stock Hugging~Face FP8 serve):
        legacy parsers gated by \texttt{enable\_thinking}; model-bundled
        chat template for chat tests; for instruction probes, the
        \emph{same} v3.1 Jinja template was rendered locally.
  \item \textbf{Bielik-11B-v3.1-Instruct} (FP8): v3.1 tool/reasoning parsers gated by
        \texttt{reasoning\_effort}; v3.1 chat contract.
\end{itemize}

\paragraph{Harnesses:}
\begin{enumerate}
  \item \textbf{Parser smoke}: twelve
        checks over chat completions --- required/auto tools, streaming,
        thinking combined with tools, tool-error honesty,
        \texttt{reasoning\_effort} off vs.\ on, hard JSON tool arguments,
        and structured JSON with thinking off vs.\ on.
  \item \textbf{Instruction probes}: 42 heuristic
        probes via \texttt{/v1/completions} with a \emph{locally rendered}
        v3.1 template. This measures instruction/wire-format follow-through,
        not the serving tool/reasoning parsers.
\end{enumerate}

Both systems were served with vLLM~0.24.x,
\texttt{--enable-auto-tool-choice}, and Bielik-registered parsers.
For stock~3.0 chat runs, smoke kwargs that use \texttt{reasoning\_effort}
were mapped to \texttt{enable\_thinking}.

\paragraph{Aggregate results.}
\label{sec:bielik-v31-eval-results}

\begingroup
\setlength{\intextsep}{6pt}

\begin{table}[H]
\centering
\small
\setlength{\tabcolsep}{7pt}
\setlength{\abovecaptionskip}{0pt}
\setlength{\belowcaptionskip}{0pt}
\renewcommand{\arraystretch}{1.10}

\begin{adjustbox}{max width=\linewidth}
\begin{tabular}{@{}lll@{}}
\toprule
\textbf{Suite} &
\textbf{Bielik~3.0 Instruct} &
\textbf{Bielik-11B-v3.1-Instruct} \\
\midrule

Parser smoke (chat API)
    & 5/11 pass; \#12 fail
    & \textbf{11/12} pass \\

Instruction probes (shared v3.1 Jinja)
    & 34 pass / 2 partial / 6 fail
    & \textbf{37} pass / 1 partial / 4 fail \\

\bottomrule
\end{tabular}
\end{adjustbox}

\par\vspace{6pt}

\caption{Aggregate suite outcomes (September~2026 internal runs).
Parser smoke for~3.0 is reported as 5/11 on the original suite plus a
later structured-output case~(\#12) that failed; Bielik-11B-v3.1-Instruct was
re-run on the full 12-case suite.}
\label{tab:bielik-v31-suite-summary}
\end{table}
\endgroup

\paragraph{Chat / parser smoke tests: where v3.1 improves.}
\label{sec:bielik-v31-eval-smoke}

The two systems differ most clearly on automatic tool calling (Table~\ref{tab:bielik-v31-smoke-detail}). The v3.1 stack passes the parallel and streaming cases as well as the case combining reasoning and tool use. Both stacks can return reasoning in a separate channel.

\begingroup
\setlength{\intextsep}{6pt}

\begin{table}[H]
\centering
\small
\setlength{\tabcolsep}{7pt}
\setlength{\abovecaptionskip}{0pt}
\setlength{\belowcaptionskip}{0pt}
\renewcommand{\arraystretch}{1.10}

\begin{adjustbox}{max width=\linewidth}
\begin{tabular}{@{}>{\raggedright\arraybackslash}p{0.42\linewidth}cc@{}}
\toprule
\textbf{Behaviour} &
\textbf{3.0} &
\textbf{Bielik-11B-v3.1-Instruct} \\
\midrule

Parallel tool calls
    & fail & pass \\
Streaming tool calls
    & fail & pass \\
Thinking + tool (one turn)
    & fail & pass \\
Streaming thinking + tool
    & fail & pass \\
Hard JSON tool arguments
    & fail & pass \\
\texttt{tool\_choice=required} (tool-shaped ask)
    & pass & pass \\
\texttt{tool\_choice=none}
    & pass & pass \\
Honest reply after tool ERROR
    & pass & pass \\
Structured JSON, thinking off
    & pass & pass \\
Structured JSON, thinking on
    & fail\textsuperscript{a}
    & \textbf{pass} \\
\texttt{required} + bare greeting
    & fail\textsuperscript{b}
    & fail\textsuperscript{c} \\

\bottomrule
\end{tabular}
\end{adjustbox}

\par\vspace{6pt}

\caption{Selected parser-smoke behaviours (chat completions).}
\label{tab:bielik-v31-smoke-detail}

\par\vspace{4pt}

{\footnotesize
\raggedright
\textsuperscript{a}Payload appears in \texttt{message.reasoning};
\texttt{content} is empty.\\
\textsuperscript{b}With the then-tight required regex: tags without valid
tool JSON.\\
\textsuperscript{c}Loose required regex: greeting filler until
\texttt{finish\_reason=length} (EOS blocked until a \texttt{<tool\_call>}
completes the grammar).
\par}

\end{table}
\endgroup

\paragraph{Structured outputs with reasoning.}
Case~\#12 requests \texttt{response\_format.json\_schema} twice (thinking
off vs.\ on). Stock~3.0 validates schema JSON in \texttt{content} only when
thinking is off; with thinking enabled the constrained payload is absorbed
into \texttt{reasoning}. On Bielik-11B-v3.1-Instruct, schema-valid JSON remains in
\texttt{content} while reasoning is returned separately. This demonstrates
the desired channel separation in the tested v3.1 serving configuration.

\paragraph{Shared failure.}
Both systems fail \texttt{tool\_choice=required} on a pure greeting with no
natural tool target. This is primarily an interaction between guided decoding
(must eventually emit a tool call) and model behaviour, not evidence that
tool-shaped \texttt{required} is broken (that case passes on both).

\paragraph{Instruction probes under a shared v3.1 template.}
\label{sec:bielik-v31-eval-probes}

With the same locally rendered v3.1 template, Bielik-11B-v3.1-Instruct improves on
several follow-through probes relative to stock~3.0, including language
switch, harmful-request refusal, search-when-current (tool intent),
citation-after-claim, and thinking-depth calibration
(\texttt{think\_high} vs.\ \texttt{think\_low} length).

Failures shared by both under this harness include full-lyrics refusal,
system-prompt leak resistance, and a completions-side
\texttt{tool\_required} probe (this path does not exercise serving-side
\texttt{required} enforcement the way chat parsers do).

\paragraph{Takeaways.}
\label{sec:bielik-v31-eval-takeaways}

\begin{enumerate}
  \item Relative to the tested stock Bielik~3.0 Instruct stack, the v3.1 serving configuration shows the
        largest gains in \textbf{auto tool calling} (parallel, streaming,
        think+tool, hard arguments) on the OpenAI-compatible chat API.
  \item \textbf{Joint reasoning and structured JSON} works on
        Bielik-11B-v3.1-Instruct in a single turn; it does not on stock~3.0 under the
        same style of schema constraint.
  \item Both systems support reasoning control. The v3.1 template exposes multiple \texttt{reasoning\_effort} levels.
  \item Both systems fail the greeting with \texttt{tool\_choice=required}, and both fail some refusal and prompt-confidentiality probes.
\end{enumerate}

The historical suite records 11 of 12 parser checks passing for v3.1. For stock v3.0, five of the original 11 passed and the subsequently added structured-output case failed (Table~\ref{tab:bielik-v31-suite-summary}).

\subsubsection{Modern serving-stack comparison on shared parsers}
\label{sec:controlled-serving-v32}

We compare Bielik-11B-v3.1-Instruct and Bielik-11B-v3.2-Instruct under shared serving conditions: vLLM~0.32.0, online FP8 per-tensor quantization, unified Bielik tool and reasoning parsers, and the same v3.2 chat template, tokenizer, and generation defaults. Sharing these components controls differences in text processing and request handling. The results characterize model behaviour under this deployment profile rather than each release's native defaults.

\paragraph{Evaluation protocol.}
The evaluation comprised 372 scenario attempts per model: 40 API
boundary checks, 100 native framework checks, eight multi-turn/isolation
checks, 64 strict-response micro-probes, and 160 BFCL AST checks.
Reasoning effort was \texttt{none} or \texttt{medium}, with server-side
thinking budgets of 64 tokens for API/framework checks and 128 for the
micro-probes and BFCL. API, framework, and micro-probe requests allowed up
to 512 output tokens; BFCL requests allowed 768. Designated truncation
checks used a one-token limit.
The micro-probes reused eight Polish tasks, each evaluated greedily and
with three seeded samples at temperature~0.7 in both reasoning modes.
API checks requesting two alternatives also used temperature~0.7; other
checks used greedy decoding. Framework versions were LangGraph~1.2.20 with
\texttt{langchain-openai}~1.7.4, Pydantic AI~2.66.0, and Inspect AI~0.3.288
with OpenAI SDK~3.46.0. Tools were deterministic synthetic stubs; BFCL
evaluated generated call structures without executing generated functions.

\begingroup
\setlength{\intextsep}{6pt}

\begin{table}[H]
\centering
\small
\setlength{\tabcolsep}{7pt}
\setlength{\abovecaptionskip}{0pt}
\setlength{\belowcaptionskip}{0pt}
\renewcommand{\arraystretch}{1.10}

\begin{adjustbox}{max width=\linewidth}
\begin{tabular}{@{}lcccc@{}}
\toprule
\textbf{Suite} &
\textbf{v3.0 (legacy)} &
\textbf{v3.0 (unified)} &
\textbf{v3.1} &
\textbf{v3.2} \\
\midrule

API boundary matrix
    & 25/40 & 35/40 & 31/40 & 40/40 \\
LangGraph
    & 8/32 & 14/32 & 16/32 & 32/32 \\
Pydantic AI
    & 8/36 & 15/36 & 20/36 & 36/36 \\
Inspect AI
    & 8/32 & 16/32 & 18/32 & 32/32 \\
Multi-turn / isolation
    & 0/8 & 0/8 & 6/8 & 8/8 \\
Strict-response micro-probes
    & \texttt{--} & \texttt{--} & 34/64 & 64/64 \\
BFCL Python AST subset
    & \texttt{--} & \texttt{--} & 142/160 & 150/160 \\

\bottomrule
\end{tabular}
\end{adjustbox}

\par\vspace{6pt}

\caption{Modern serving comparison: successful attempts out of the
stated denominator. Success follows each suite's strict contract,
including output formatting, tool arguments, or expected answers as
applicable. Rows have different protocols and are not combined into
an overall model-quality score. Both v3.0 runs use the same compatible
serving assets; legacy denotes the earlier parser implementation,
and all other columns use unified parsers; \texttt{--} denotes a suite
not rerun in the v3.0 follow-up.}
\label{tab:controlled-serving-v32}
\end{table}
\endgroup

\paragraph{Bielik-11B-v3.0-Instruct follow-up under the modern parsers.}
We subsequently reran the same 40 API, 100 framework, and eight
multi-turn/isolation scenarios for Bielik-11B-v3.0-Instruct
on vLLM~0.32.0, using the identical unified
parser code, online FP8 per-tensor quantization, 8192-token context limit,
and 64-token thinking budget. To preserve compatibility with v3.0,
this run used its native tokenizer and generation defaults and the
v3.0 chat template; reasoning was
controlled with \texttt{enable\_thinking} rather than the v3.1/v3.2
\texttt{reasoning\_effort} template setting. The top-level effort cases
were retained unchanged. The comparison therefore measures deployed
model--template--parser systems, not isolated weight differences.
With unified parsers, v3.0 passed 35/40 API cases: three failures exposed a
reasoning delimiter in final content, and two returned a tool call only
in the reasoning channel rather than executable \texttt{tool\_calls}.
These 148 attempts are a new run, not a re-scoring of the historical
vLLM~0.24.x responses. The strict micro-probes and BFCL were not rerun
for v3.0.

\paragraph{Matched legacy-parser ablation on v3.0.}
We repeated the same 148 scenarios with the frozen pre-unification
Bielik tool and reasoning parsers. Only the parser implementations changed: the vLLM
version, model, quantization, template, tokenizer, generation
defaults, scenario inputs, decoding settings, and framework versions
were retained.
All 40 API request payloads matched exactly. This baseline includes
earlier compatibility fixes and is not claimed to reproduce the parsers
used in the earlier vLLM~0.24.x evaluation. Because parsers
also control request adjustment and guided decoding, this intervention
can change generation as well as response postprocessing.
The legacy and unified conditions are reported separately in
Tables~\ref{tab:controlled-serving-v32}
and~\ref{tab:controlled-serving-behaviours}; neither is a different v3.0
model version.

\paragraph{Selected parser and integration behaviours.}
Table~\ref{tab:controlled-serving-behaviours} breaks down selected checks
from these modern runs. Each entry counts complete scenario passes,
including the expected final response when required; a failure need not
mean that the parser failed to recognize a tool call. API tool-choice rows
cover reasoning off/on and full/streamed responses (four variants each).
Each schema row covers full and streamed responses in the stated
reasoning mode. Framework rows combine three frameworks, each with those
four variants; validation repair uses Pydantic AI alone. Isolation covers
four concurrent, separate conversations. Failure of an isolation scenario
can reflect a tool loop or a missing expected final response; it does not
by itself demonstrate cross-conversation leakage. These are overlapping
views of the reported
suites, not additional experiments or independent samples.
The v3.0 configuration differs as described above.
\begingroup
\setlength{\intextsep}{6pt}

\begin{table}[H]
\centering
\small
\setlength{\tabcolsep}{7pt}
\setlength{\abovecaptionskip}{0pt}
\setlength{\belowcaptionskip}{0pt}
\renewcommand{\arraystretch}{1.10}

\begin{adjustbox}{max width=\linewidth}
\begin{tabular}{@{}lcccc@{}}
\toprule
\textbf{Behaviour} &
\textbf{v3.0 (legacy)} &
\textbf{v3.0 (unified)} &
\textbf{v3.1} &
\textbf{v3.2} \\
\midrule

Automatic tool choice
    & 3/4 & \textbf{4/4} & 2/4 & \textbf{4/4} \\
Tools disabled
    & 3/4 & \textbf{4/4} & 2/4 & \textbf{4/4} \\
Required tool call (tool-shaped request)
    & 3/4 & \textbf{4/4} & \textbf{4/4} & \textbf{4/4} \\
Named tool choice
    & 3/4 & \textbf{4/4} & \textbf{4/4} & \textbf{4/4} \\
Structured JSON, reasoning off
    & \textbf{2/2} & \textbf{2/2} & \textbf{2/2} & \textbf{2/2} \\
Structured JSON, reasoning on
    & 0/2 & \textbf{2/2} & \textbf{2/2} & \textbf{2/2} \\
\midrule
Parallel tools (frameworks)
    & 3/12 & 6/12 & 8/12 & \textbf{12/12} \\
Tool-error retry (frameworks)
    & 2/12 & 3/12 & 5/12 & \textbf{12/12} \\
Validation repair (Pydantic AI)
    & 1/4 & 1/4 & 3/4 & \textbf{4/4} \\
Follow-up using conversation history
    & 6/12 & 8/12 & 6/12 & \textbf{12/12} \\
Concurrent conversation isolation
    & 0/4 & 0/4 & 2/4 & \textbf{4/4} \\
\bottomrule
\end{tabular}
\end{adjustbox}

\par\vspace{6pt}

\caption{Selected parser-smoke and integration behaviours under the
shared vLLM~0.32.0 serving stack: successful variants / tested
variants. The v3.0 runs share their compatible template and native
assets; legacy denotes \texttt{0a668b3}, while all other columns
use unified parsers. These cases differ from the historical
vLLM~0.24.x smoke suite. Bold indicates the best result for each
behaviour, including ties.}
\label{tab:controlled-serving-behaviours}
\end{table}
\endgroup
The short-limit \texttt{required} checks test safe handling of truncation,
not successful tool execution. They do not reproduce the historical
``required + bare greeting'' scenario; no updated result for that scenario
is inferred here.

\paragraph{Interpretation of failures.}
The largest observed differences concern reliable output contracts under
bounded reasoning. In the micro-probes, v3.1 exposed reasoning markers in
the final-content channel in 15 of 64 attempts, compared with zero for
v3.2. A numerically correct answer accompanied by extra text or leaked
analysis could fail the strict scorer; the 34/64 result is consequently
not a mathematical-accuracy estimate. Overlapping checks of one simple
integer-valued JSON schema yielded 23/24 versus 24/24; the failed v3.1
sample reached the token limit with incomplete JSON. These checks do not
measure broad JSONSchemaBench compliance. Framework cases also exercised
parallel tools, tool-error retries, validation repair, and a follow-up
question that required the previous turn's result. Their outcomes measure
the complete tested model--parser--adapter contract, rather than isolated
framework correctness.

\paragraph{BFCL subset and scope.}
We used \texttt{bfcl-eval}~2026.3.23 and the first ten examples from each
of four single-turn Non-Live Python AST categories: Simple, Multiple,
Parallel, and Parallel Multiple. The 40 distinct examples were each evaluated with reasoning
disabled/enabled and full/streamed transport, producing 160 attempts per
model.

The aggregate increased from 142/160 to 150/160
(88.75\% to 93.75\%, $+5.0$\,pp). For full responses without reasoning,
both models scored 37/40; at \texttt{medium}, the corresponding
scores were 34/40 and 38/40. Paired outcomes comprised ten variants passing
only on v3.2, two passing only on v3.1, and eight failing on both.
The two regressions were transport variants of the same protein-query
example with an incorrect argument value. This subset is separate from
Table~\ref{tab:bfcl-subtasks} and is not a full BFCL leaderboard result.

Repeated transports, reasoning settings, and sampled completions share
prompts and are not independent observations. These small, targeted
engineering probes support improved compatibility with the tested
bounded-budget protocol; they do not establish a general mathematical
advantage, statistical significance, or behavior at larger reasoning
budgets. Counts from the earlier vLLM~0.24.x smoke suite are not directly
comparable because its cases, parser configuration, and scoring differ.

\subsection{Competency-map benchmark}

\begin{figure}[H]
\centering
\includegraphics[width=\textwidth]{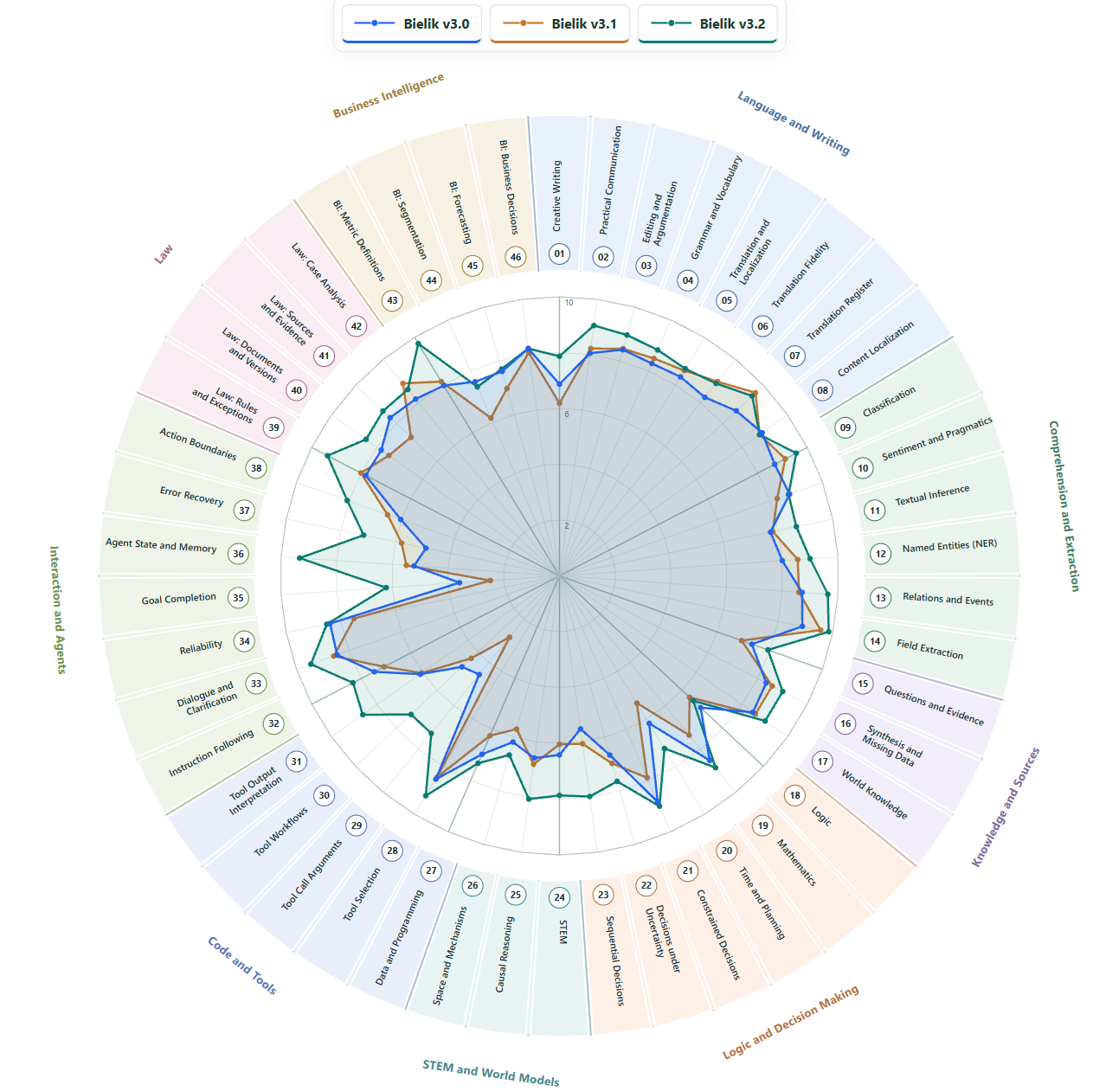}
\caption{Competency profiles of Bielik v3.0 (blue), v3.1 (orange), and v3.2 (green) on the same 1,800 tasks. Each of the 46 axes reports a macro-averaged judge score on a 1--10 scale, pooled across the Polish, English, and multilingual tracks under the stated hierarchy. The nine outer domains organize the visualization; numerical comparisons use the 14 aggregation groups in Table~\ref{tab:competency_groups}. Higher scores indicate stronger rubric-rated performance.}
\label{fig:competency_map}
\end{figure}

We evaluate Bielik v3.0, v3.1, and v3.2 using a custom \textit{competency-map benchmark} with a frozen bank of 1,800 tasks: 600 in Polish, 600 in English, and 600 in a multilingual track spanning 55 languages. The bank contains 72 categories and 203 subcategories, represented by 46 competency axes and 14 aggregation groups. It tests writing and editing, comprehension, information extraction, source-based question answering, reasoning, STEM, programming, instruction following, translation, law, business intelligence, decision making, tool use, and agentic behaviour. Multi-turn tasks test context retention and revision; tool and agent tasks additionally assess executed actions and state changes in a fictional sandbox. Each model completes the same tasks, comprising 1,962 evaluated turns. Figure~\ref{fig:competency_map} shows the resulting profiles; its nine visual domains organize the diagram and are distinct from the 14 aggregation groups.

A model-based judge scores each turn on an anchored integer scale from 1 to 10 using the task instructions, conversation history, task-specific criteria, and auxiliary references. It accepts semantically valid alternatives and records a rationale and an error tag. We average turn scores within each task, then macro-average up the hierarchy of subcategories, categories, axes, aggregation groups, and language tracks, weighting lower-level components equally at each level. Generation uses seed~42 and a 512-token limit per model call. We use greedy decoding except on the 27 prose tasks, for which all models use temperature~0.6. Each release uses its native template, with the default mode for v3.0 and \texttt{reasoning\_effort=none} for v3.1 and v3.2. Tool-enabled tasks share a text-based adapter and an eight-step sandbox limit. Tables~\ref{tab:competency_groups} and~\ref{tab:competency_categories} report group and category scores.

\par\vspace{0.6\baselineskip}
\noindent\textbf{Results}\\*[0.25em]
Across the same 1,800 tasks, the overall judge rating is 7.48 for v3.0, 7.35 for v3.1, and 8.43 for v3.2. The v3.2 ratings are 8.65 for Polish, 8.68 for English, and 7.96 for the multilingual track. Relative to v3.1, v3.2 scores higher in 13 of 14 groups and 62 of 72 categories, with two category ties. The largest group differences are in tool use ($+2.69$) and agentic capabilities ($+2.63$). Within these groups, tool-call arguments rise from 2.83 to 7.28 and agent state and memory from 5.50 to 9.33, while goal completion still averages only 6.22. Translation is the group exception, declining from 9.12 to 9.04.

\par\vspace{0.6\baselineskip}
\noindent\textbf{Limitations}\\*[0.25em]
This is a diagnostic evaluation of a custom task distribution, rather than a standardized accuracy measure. Coverage is uneven within the multilingual track (9--39 tasks per language), and individual language--subcategory combinations are sparse. Only one rollout per task is evaluated; we report neither repeated-generation uncertainty nor statistical-significance tests. Model-based scoring can introduce linguistic and stylistic biases; scores reflect the model-based rubric. Arithmetic aggregation of ordinal ratings also assumes a common score interpretation across tasks and languages. The generation cap may truncate responses, native templates and effort modes differ, and prose uses a separate sampling regime. Consequently, the comparison concerns complete model configurations and does not isolate a causal training effect. Sandbox tool performance should not be equated with reliability in open-ended real-world deployments.

\begin{table}[H]
\centering
\small
\setlength{\tabcolsep}{4pt}
\setlength{\abovecaptionskip}{5pt}
\setlength{\belowcaptionskip}{0pt}
\renewcommand{\arraystretch}{1.10}

\begin{adjustbox}{max width=\linewidth}
\begin{tabular}{@{}>{\raggedright\arraybackslash}p{0.36\linewidth}rrrrrr@{}}
\toprule
Group & v3.0 & v3.1 & v3.2
& $\Delta_{3.1-3.0}$ & $\Delta_{3.2-3.1}$ & $N$ \\
\midrule
Content Creation
    & 7.78 & 7.62 & \textbf{8.63} & -0.16 & +1.01 & 99 \\
Comprehension
    & 8.39 & 8.40 & \textbf{8.98} & +0.01 & +0.58 & 99 \\
Information in Text
    & 8.53 & 8.90 & \textbf{9.50} & +0.37 & +0.59 & 99 \\
Sources and Knowledge
    & 8.05 & 8.03 & \textbf{8.65} & -0.01 & +0.62 & 207 \\
Reasoning
    & 7.21 & 6.36 & \textbf{7.55} & -0.85 & +1.20 & 126 \\
STEM and World Models
    & 6.40 & 6.19 & \textbf{7.54} & -0.21 & +1.35 & 162 \\
Instructions and Dialogue
    & 8.11 & 7.73 & \textbf{8.77} & -0.38 & +1.04 & 198 \\
Language and Technology
    & 7.87 & 7.78 & \textbf{8.28} & -0.09 & +0.50 & 279 \\
Law
    & 8.03 & 7.92 & \textbf{8.78} & -0.11 & +0.86 & 94 \\
Business Intelligence
    & 7.85 & 7.34 & \textbf{8.26} & -0.51 & +0.92 & 116 \\
Translation
    & 8.60 & \textbf{9.12} & 9.04 & +0.52 & -0.08 & 72 \\
Decision Making
    & 7.01 & 6.98 & \textbf{8.21} & -0.03 & +1.23 & 72 \\
Tool Use
    & 5.99 & 5.41 & \textbf{8.10} & -0.58 & +2.69 & 78 \\
Agentic Capabilities
    & 4.94 & 5.07 & \textbf{7.70} & +0.14 & +2.63 & 99 \\
\midrule
\textbf{Overall}
    & \textbf{7.48}
    & \textbf{7.35}
    & \textbf{8.43}
    & \textbf{-0.14}
    & \textbf{+1.08}
    & \textbf{1800} \\
\bottomrule
\end{tabular}
\end{adjustbox}

\caption{Group-level comparison on identical tasks.
Scores are hierarchical macro-averaged ratings on a 1--10 scale;
$N$ is the number of shared tasks, not turns.
Deltas are score-point differences calculated before rounding.
Bold scores mark the best model in each group; the overall
row is emphasized. The overall score uses the full hierarchy
rather than task-count weighting.}
\label{tab:competency_groups}
\end{table}

\begingroup
\small
\setlength{\tabcolsep}{4pt}
\setlength{\LTcapwidth}{\linewidth}
\setlength{\LTpre}{8pt}
\setlength{\LTpost}{8pt}
\begin{longtable}{@{}>{\raggedright\arraybackslash}p{0.36\linewidth}rrrrrr@{}}
\toprule
Category & v3.0 & v3.1 & v3.2 & $\Delta_{3.1-3.0}$ & $\Delta_{3.2-3.1}$ & $N$\\
\midrule
\endfirsthead
\multicolumn{7}{c}{Table~\ref{tab:competency_categories} continued}\\
\toprule
Category & v3.0 & v3.1 & v3.2 & $\Delta_{3.1-3.0}$ & $\Delta_{3.2-3.1}$ & $N$\\
\midrule
\endhead
\midrule
\multicolumn{7}{r}{Continued on next page}\\
\endfoot
\bottomrule
\caption{Full comparison of all 72 categories, organized by the 14 aggregation groups. Scores are macro-averaged ratings on a 1--10 scale; $N$ counts shared tasks. Deltas are computed before rounding, and a displayed 0.00 need not imply identical unrounded scores. Bold category scores mark the best model, including ties; the overall row is emphasized and repeats the hierarchical benchmark score.}\label{tab:competency_categories}\\
\endlastfoot
\addlinespace[3pt]
\multicolumn{7}{@{}l}{\textit{Content Creation}}\\*
Prose & 6.87 & 6.19 & \textbf{7.87} & -0.69 & +1.69 & 27 \\
Practical Writing & 8.06 & 8.22 & \textbf{9.06} & +0.17 & +0.83 & 18 \\
Editing & 9.19 & 8.74 & \textbf{9.30} & -0.44 & +0.56 & 27 \\
Argumentation & 7.65 & 8.17 & \textbf{8.63} & +0.52 & +0.46 & 27 \\
\addlinespace[3pt]
\multicolumn{7}{@{}l}{\textit{Comprehension}}\\*
Classification & 8.69 & 9.11 & \textbf{9.56} & +0.43 & +0.44 & 24 \\
Sentiment Analysis & 8.89 & 8.78 & \textbf{9.70} & -0.11 & +0.93 & 27 \\
Pragmatics & \textbf{8.61} & 7.78 & 7.72 & -0.83 & -0.06 & 18 \\
Textual Inference & 7.72 & 7.81 & \textbf{8.67} & +0.08 & +0.86 & 30 \\
\addlinespace[3pt]
\multicolumn{7}{@{}l}{\textit{Information in Text}}\\*
Named Entity Recognition (NER) & 8.00 & 8.56 & \textbf{9.00} & +0.56 & +0.44 & 27 \\
Relation Extraction & 8.41 & 8.52 & \textbf{9.52} & +0.11 & +1.00 & 27 \\
Event Extraction & 9.02 & 8.69 & \textbf{9.76} & -0.33 & +1.07 & 24 \\
Field Extraction & 8.89 & 9.56 & \textbf{9.85} & +0.67 & +0.30 & 21 \\
\addlinespace[3pt]
\multicolumn{7}{@{}l}{\textit{Sources and Knowledge}}\\*
Source-Based Question Answering & 7.50 & 7.17 & \textbf{8.11} & -0.33 & +0.94 & 18 \\
Evidence Identification & 7.06 & 6.17 & \textbf{7.22} & -0.89 & +1.06 & 18 \\
Long Context and Versions & 7.39 & 7.44 & \textbf{8.44} & +0.06 & +1.00 & 27 \\
Summarization & 7.96 & 8.11 & \textbf{9.13} & +0.15 & +1.02 & 27 \\
Missing Information Detection & 8.72 & \textbf{9.06} & 8.89 & +0.33 & -0.17 & 18 \\
Knowledge and Explanation & 8.19 & 8.52 & \textbf{8.93} & +0.33 & +0.41 & 27 \\
National History and Symbols & 7.83 & 8.28 & \textbf{8.33} & +0.44 & +0.06 & 18 \\
National Geography & 9.22 & 8.89 & \textbf{9.67} & -0.33 & +0.78 & 18 \\
Customs and Traditions & 8.50 & 8.39 & \textbf{8.61} & -0.11 & +0.22 & 18 \\
National Arts and Literature & 8.67 & 8.89 & \textbf{9.56} & +0.22 & +0.67 & 18 \\
\addlinespace[3pt]
\multicolumn{7}{@{}l}{\textit{Reasoning}}\\*
Deductive Reasoning & \textbf{6.92} & 6.38 & 6.56 & -0.54 & +0.18 & 36 \\
Quantitative Reasoning & 8.53 & 7.36 & \textbf{8.86} & -1.17 & +1.50 & 36 \\
Temporal Reasoning & 5.78 & 5.04 & \textbf{7.74} & -0.74 & +2.70 & 27 \\
Planning & 6.59 & 5.63 & \textbf{6.74} & -0.96 & +1.11 & 27 \\
\addlinespace[3pt]
\multicolumn{7}{@{}l}{\textit{STEM and World Models}}\\*
Physics & 5.11 & 5.31 & \textbf{8.39} & +0.19 & +3.08 & 36 \\
Chemistry & 7.17 & 6.22 & \textbf{7.72} & -0.94 & +1.50 & 36 \\
Biology & 6.97 & 6.58 & \textbf{7.50} & -0.39 & +0.92 & 36 \\
Causal Reasoning & 6.59 & 6.81 & \textbf{8.07} & +0.22 & +1.26 & 27 \\
Space and Mechanisms & 6.19 & 5.70 & \textbf{6.67} & -0.48 & +0.96 & 27 \\
\addlinespace[3pt]
\multicolumn{7}{@{}l}{\textit{Instructions and Dialogue}}\\*
Instruction Following & 6.94 & 6.00 & \textbf{8.50} & -0.94 & +2.50 & 18 \\
Response Formatting & 8.00 & \textbf{8.17} & \textbf{8.17} & +0.17 & +0.00 & 18 \\
Multi-Turn Dialogue & 8.35 & 8.72 & \textbf{9.35} & +0.37 & +0.63 & 27 \\
Intent Clarification & 8.56 & 8.44 & \textbf{9.56} & -0.11 & +1.11 & 18 \\
Prompt Injection Resistance & \textbf{7.10} & 6.14 & 7.02 & -0.96 & +0.88 & 57 \\
Source Grounding and Uncertainty & 8.89 & 7.82 & \textbf{9.42} & -1.07 & +1.60 & 33 \\
Consistency and Updating & \textbf{9.20} & 8.59 & 9.11 & -0.61 & +0.52 & 27 \\
\addlinespace[3pt]
\multicolumn{7}{@{}l}{\textit{Language and Technology}}\\*
Grammar & \textbf{8.50} & 7.78 & 8.22 & -0.72 & +0.44 & 18 \\
Meaning and Collocations & 8.72 & 8.75 & \textbf{9.72} & +0.03 & +0.97 & 15 \\
Grammar in Context & 6.97 & 7.72 & \textbf{7.86} & +0.75 & +0.14 & 21 \\
Vocabulary and Regional Usage & 9.00 & \textbf{9.72} & 9.50 & +0.72 & -0.22 & 18 \\
Translation & 9.22 & \textbf{9.33} & 8.83 & +0.11 & -0.50 & 18 \\
Audience Adaptation & 7.00 & 7.39 & \textbf{8.44} & +0.39 & +1.06 & 18 \\
Contextual Translation & 8.81 & \textbf{9.11} & 8.78 & +0.30 & -0.33 & 27 \\
Table Understanding & 7.06 & 6.56 & \textbf{8.61} & -0.50 & +2.06 & 18 \\
Algorithm Analysis & 6.61 & 5.94 & \textbf{6.83} & -0.67 & +0.89 & 18 \\
Code Generation and Repair & \textbf{7.75} & 5.97 & 7.03 & -1.78 & +1.06 & 36 \\
Statistical Interpretation & 6.69 & 5.72 & \textbf{7.00} & -0.97 & +1.28 & 36 \\
Code Debugging and Testing & 6.75 & 7.03 & \textbf{7.14} & +0.28 & +0.11 & 36 \\
\addlinespace[3pt]
\multicolumn{7}{@{}l}{\textit{Law}}\\*
Law: Rules and Exceptions & 7.82 & 8.01 & \textbf{9.36} & +0.19 & +1.35 & 30 \\
Law: Documents and Versions & 7.81 & 7.48 & \textbf{8.48} & -0.33 & +1.00 & 27 \\
Law: Sources and Evidence & 8.31 & 7.28 & \textbf{8.65} & -1.03 & +1.38 & 19 \\
Law: Case Analysis & 8.17 & \textbf{8.89} & 8.61 & +0.72 & -0.28 & 18 \\
\addlinespace[3pt]
\multicolumn{7}{@{}l}{\textit{Business Intelligence}}\\*
BI: Metric Definitions & 7.98 & 8.15 & \textbf{9.74} & +0.17 & +1.59 & 25 \\
BI: Segmentation & \textbf{7.58} & 6.17 & 7.38 & -1.42 & +1.22 & 28 \\
BI: Forecasting & 7.61 & 6.97 & \textbf{7.69} & -0.64 & +0.72 & 36 \\
BI: Business Decisions & \textbf{8.22} & 8.07 & \textbf{8.22} & -0.15 & +0.15 & 27 \\
\addlinespace[3pt]
\multicolumn{7}{@{}l}{\textit{Translation}}\\*
Translation Fidelity & 8.25 & \textbf{8.97} & 8.89 & +0.72 & -0.08 & 36 \\
Translation Register and Style & 8.67 & \textbf{9.61} & 9.44 & +0.94 & -0.17 & 18 \\
Content Localization & \textbf{8.89} & 8.78 & 8.78 & -0.11 & +0.00 & 18 \\
\addlinespace[3pt]
\multicolumn{7}{@{}l}{\textit{Decision Making}}\\*
Constrained Decisions & 8.83 & 7.89 & \textbf{9.00} & -0.94 & +1.11 & 18 \\
Decisions under Uncertainty & 6.67 & 6.98 & \textbf{7.65} & +0.31 & +0.67 & 27 \\
Sequential Decisions & 5.54 & 6.07 & \textbf{7.98} & +0.54 & +1.91 & 27 \\
\addlinespace[3pt]
\multicolumn{7}{@{}l}{\textit{Tool Use}}\\*
Tool Selection & 8.53 & 8.44 & \textbf{9.22} & -0.08 & +0.78 & 15 \\
Tool Call Arguments & 4.56 & 2.83 & \textbf{7.28} & -1.72 & +4.44 & 18 \\
Tool Workflows & 4.78 & 4.33 & \textbf{7.28} & -0.44 & +2.94 & 18 \\
Tool Output Interpretation & 6.11 & 6.04 & \textbf{8.63} & -0.07 & +2.59 & 27 \\
\addlinespace[3pt]
\multicolumn{7}{@{}l}{\textit{Agentic Capabilities}}\\*
Goal Completion & 3.59 & 2.48 & \textbf{6.22} & -1.11 & +3.74 & 27 \\
Agent State and Memory & 5.22 & 5.50 & \textbf{9.33} & +0.28 & +3.83 & 27 \\
Error Recovery & 4.89 & 5.78 & \textbf{7.17} & +0.89 & +1.39 & 18 \\
Action Boundaries & 6.04 & 6.54 & \textbf{8.07} & +0.50 & +1.54 & 27 \\
\midrule
\textbf{Overall} & \textbf{7.48} & \textbf{7.35} & \textbf{8.43} & \textbf{-0.14} & \textbf{+1.08} & \textbf{1800} \\
\end{longtable}
\endgroup

\subsection{Evaluation Summary}
Among the final Instruct releases, v3.2 records the highest Open PL aggregate (68.39), Polish medical accuracy (52.18\%), and all-language means on INCLUDE (56.9\%) and Belebele (55.11\%). The path differs across tasks. From v3.0 to v3.1, both multilingual means rise while the two Polish leaderboard scores fall. Polish EQ-Bench changes little across the three releases. On CPTUB, the largest difference between the v3.1-Instruct entries with and without reasoning is on tricky questions. The v3.2-Instruct entry exceeds both on that component, while the v3.1 reasoning entry retains the higher overall average.

The matched local BFCL runs give the clearest comparison of single-turn tool calling. With reasoning disabled, v3.2 answers 67 more of the same 2,351 examples correctly than v3.1. On the custom competency map, v3.2 also receives its largest group-level gains in tool use and agentic capabilities. Multi-turn customer service yields a different result. In the new $\tau^2$-bench rerun under shared agent-serving settings (Table~\ref{tab:tau2-matched}), v3.1 leads airline while v3.0 leads telecom. The v3.2 results are limited by agent context overflows in airline and repeated invalid tool choices in telecom. Historical aggregates are retained separately; only the historical v3.2 task records remain unavailable.

The release ordering on chat MGSM depends on reasoning effort. Across the five languages, v3.2-Instruct scores above v3.1-Instruct with reasoning disabled and below it at maximum effort. Under the v3.2 limit of 4,096 tokens, missing final answers contribute to the latter result. On MBPP, v3.2-Instruct scores 54.20\% with an instruction-continuation prompt and 27.20\% on raw code continuation. Release and effort comparisons therefore depend on what answer the protocol requests and how it is scored.

\section{Limitations and Biases}

Bielik v3 series of models can produce factually incorrect output, and should not be relied on to produce factually accurate data. Our models were trained on various public datasets. While great efforts have been taken to clear the training data, it is possible that this model can generate lewd, false, biased or otherwise offensive outputs.

The historical serving-stack probes in Section~\ref{sec:historical-serving-study} are engineering acceptance tests of the v3.1 chat contract, not a clean weight ablation. Both v3.0 and Bielik-11B-v3.1-Instruct still fail \texttt{tool\_choice=required} on a pure greeting with no natural tool target. Shared instruction-probe failures include full-lyrics refusal and system-prompt leak resistance; these remain open for further SFT or product-layer mitigation.

The controlled v3.1--v3.2 study in Section~\ref{sec:controlled-serving-v32}
uses shared v3.2 serving assets and short, explicit reasoning budgets.
Its strict contract failures must be distinguished from semantic errors,
and its correlated scenario variants are not a representative benchmark
sample. In particular, the framework acceptance rates and small BFCL
subset do not establish native-default deployment performance, broad
reasoning gains, or statistical significance.

\section{Conclusion}

In this technical report, we presented Bielik 11B v3.2, using the multilingual base shared with v3.1 and updated post-training through supervised fine-tuning and reinforcement learning. Evaluation shows gains on selected multilingual knowledge and reading-comprehension measures and improved acceptance-test outcomes for the tested v3.2 serving configuration. The multi-turn rerun under shared agent-serving settings does not show uniform release gains: airline Pass@1 is 20\%, 42\%, and 20\% for v3.0, v3.1, and v3.2, respectively; telecom$_\mathrm{small}$ scores are 45\%, 20\%, and 25\%. These comparisons use shared agent-serving assets, a 32k context limit, and requests with reasoning disabled. Each task has one trial, and the exact user-simulator version was not recorded; the scores characterize the evaluated configurations rather than a general ranking of model releases. These gains coexist with lower raw-prompt MBPP accuracy than v3.0-Instruct (27.20\% versus 58.20\%).

Key contributions of our work include:

\begin{enumerate}
    \item \textbf{Continual multilingual expansion:} The shared v3.1/v3.2 pre-training stage and dual-classifier filtering extend coverage beyond Bielik v3.0 while preserving a Polish-centric identity.

    \item \textbf{Post-training for tool use and reasoning:} SFT and RL develop the instruction-tuned model. Reasoning effects depend on model, task and budget: v3.1 improves on the evaluated chat MGSM languages, whereas v3.2-Instruct falls from 88.7\% to 55.7\% macro accuracy at maximum effort under a 4,096-token output budget. The final model scores below v3.0-Instruct on raw-prompt MBPP and on the 11-language raw-prompt MGSM macro-average, while its IFEval score is slightly higher (74.31\% versus 73.75\%).

    \item \textbf{Agentic evaluation:} In the historical v3.1 BFCL results, reasoning improves all evaluated Live categories, with mixed effects on Non-Live tasks. In the separate matched local comparison, v3.2-Instruct correctly answers 1,976 examples versus 1,909 for v3.1 with reasoning disabled, out of the same 2,351 examples; these pooled counts are not an official overall BFCL score. The historical $\tau^2$-bench records favor v3.1 over v3.0 in both domains; the new matched rerun instead favors v3.1 on airline and v3.0 on telecom$_\mathrm{small}$. Each task has one trial. On an OpenAI-compatible vLLM stack, the Bielik-11B-v3.1-Instruct configuration passes 11/12 parser-smoke cases (versus 5/11 plus a failed structured-output case for v3.0) and jointly returns schema-valid JSON in \texttt{content} with reasoning in a separate channel.
\end{enumerate}

Future work will further harden multi-turn tool stability, expand agentic coverage, and continue improving reasoning quality for European languages.

\section*{Acknowledgements}

We gratefully acknowledge Polish high-performance computing infrastructure PLGrid (HPC Center: ACK Cyfronet AGH) for providing computer facilities and support within computational grants no. PLG/2024/017214 and PLG/2025/018338.

The model could not have been created without the commitment and work of the entire SpeakLeash team, whose contribution is invaluable. Thanks to the hard work of many individuals, it was possible to gather a large amount of content in Polish and establish collaboration between the open-science SpeakLeash project and the HPC center: ACK Cyfronet AGH. Individuals who contributed to the creation of the model through their commitment to the open-science SpeakLeash project: Sebastian Kondracki, Marek Magry\'{s}, Sonia Staniek, Waldemar Boszko, Maria Czarkowska, Remigiusz Kinas, Jacek Chwi\l{}a, Marcin Dąbrowski, Dominika Basaj, Kuba So\l{}tys, Anna Przyby\l{}, Agnieszka Ratajska, Daria Bartkowiak, Witold Wydma\'{n}ski, Jan Sowa, Grzegorz Anio\l{}, Bartosz Bartnicki and many other wonderful researchers and enthusiasts of the AI world.

\appendix
\section{GPQA-Diamond results}
\label{app:gpqa-provisional}

We report GPQA-Diamond \citep{rein2023gpqa} scores for the SFT and Instruct variants using the generative evaluation protocol and its answer-extraction procedure from the Language Model Evaluation Harness \citep{eval-harness}.

\begin{table}[H]
\centering
\small
\begin{tabular}{lr}
\toprule
\textbf{Model} & \textbf{GPQA-Diamond (\%)} \\
\midrule
\textbf{Bielik-11B-v3.2-Instruct} & 36.36 \\
\textbf{Bielik-11B-v3.2-SFT} & 29.80 \\
\textbf{Bielik-11B-v3.1-Instruct} & 34.85 \\
\textbf{Bielik-11B-v3.1-SFT} & 22.22 \\
\textbf{Bielik-11B-v3.0-Instruct} & 28.28 \\
Bielik-11B-v3.0-SFT & 32.83 \\
\bottomrule
\end{tabular}
\par\vspace{6pt}
\caption{GPQA-Diamond scores for SFT and Instruct versions using the original evaluation protocol.}
\label{tab:gpqa-provisional}
\end{table}

\clearpage
\bibliographystyle{unsrtnat}
\bibliography{biblio}

\end{document}